\PassOptionsToPackage{table}{xcolor}
\documentclass{article} 
\usepackage{iclr2027_conference,times}

\usepackage{amsmath,amsfonts,bm}
\newcommand{\figleft}{{\em (Left)}}
\newcommand{\figcenter}{{\em (Center)}}
\newcommand{\figright}{{\em (Right)}}
\def\eqref#1{equation~\ref{#1}}
\def\plaineqref#1{\ref{#1}}
\newcommand{\R}{\mathbb{R}}
\newcommand{\cossim}[2]{\left\langle #1,\, #2\right\rangle}  
\newcommand{\proj}{\bm{P}}          
\newcommand{\W}{\bm{W}}             
\newcommand{\X}{\bm{X}}             
\newcommand{\U}{\bm{U}}
\newcommand{\V}{\bm{V}}
\newcommand{\Sig}{\bm{\Sigma}}
\newcommand{\tn}{\bm{t}_{\mathrm{n}}}
\newcommand{\ta}{\bm{t}_{\mathrm{a}}}

\usepackage[utf8]{inputenc}
\usepackage[T1]{fontenc}
\usepackage{xcolor}
\usepackage{multirow}
\usepackage{makecell}
\usepackage{booktabs}
\usepackage{subcaption}
\usepackage{graphicx}
\usepackage{wrapfig}
\usepackage{needspace}
\usepackage{algorithm}
\usepackage{listings}
\usepackage{fontawesome5}
\usepackage{twemojis}
\usepackage{hyperref}
\usepackage{url}

\title{0-CLIP: Training-free Anomaly Detection\\Hidden in CLIP's Projection}

\author{%
\begin{minipage}{\dimexpr\textwidth-2\tabcolsep\relax}\raggedright
\vspace{0.7em}
\bfseries
Chenxu Wu$^{1,2,}$\thanks{Equal contribution.},
Zihao Wan$^{1,2,}$\footnotemark[1],
Wenxin Ma$^{5}$,
Xu Zhang$^{1,2}$,
Yupei Li$^{6}$,\\[0.25em]
Fenghe Tang$^{1,2}$,
Fengyuan Liu$^{7}$,
Zihang Jiang$^{1,2,}$\thanks{Corresponding authors} \&
S.~Kevin Zhou$^{1,2,3,4,}$\footnotemark[2]\\[0.5em]
\normalfont\small
$^{1}$School of Biomedical Engineering, USTC\quad
$^{2}$MIRACLE Center, USTC\\
$^{3}$State Key Lab.\ of Precision and Intelligent Chemistry, USTC\\
$^{4}$Key Lab.\ of Intelligent Information Processing of CAS, ICT, CAS\\
$^{5}$University of Texas at Austin\quad
$^{6}$Imperial College London\quad
$^{7}$CUHK-Shenzhen\\[0.3em]
\texttt{wuchenxu@mail.ustc.edu.cn, \{jzh0103,s.kevin.zhou\}@gmail.com}
\end{minipage}%
}

\hypersetup{
  pdftitle={0-CLIP: Training-free Anomaly Detection Hidden in CLIP's Projection},
  pdfauthor={Chenxu Wu, Zihao Wan, Wenxin Ma, Xu Zhang, Yupei Li, Fenghe Tang, Fengyuan Liu, Zihang Jiang, S. Kevin Zhou},
  pdfsubject={Training-free zero-shot anomaly detection},
  pdfkeywords={CLIP, anomaly detection, zero-shot learning, computer vision}
}

\iclrfinalcopy
\begin{document}

\maketitle

\begin{abstract}
CLIP-based zero-shot anomaly detection commonly improves dense discriminability
through prompts or adapters trained on auxiliary data. However, reliable transfer
to unseen domains remains a practical challenge.
This motivates a closer examination of how much anomaly information is already
present in CLIP itself. Our preliminary experiments
show that CLIP's frozen visual projector $\proj$ contains useful dense anomaly
structure, but its patch-level scores tend to rank normal and anomalous regions in
the wrong order. Based on this observation, we introduce \textbf{0-CLIP}, a
training-free method that converts $\proj$ into a patch-to-text anomaly operator.
The construction reverses the normal--abnormal score polarity, forms a compact
operator from the principal singular directions of $\proj$, and selectively
recovers lower-energy directions using a separation criterion
computed on the first unlabeled test image of each category. Without any labeled data, the resulting operator yields both pixel-level anomaly maps and
image-level anomaly scores. Across industrial and medical benchmarks, 0-CLIP
achieves performance competitive with training-based methods, and ablation studies
show the effectiveness of the proposed method. These results
suggest that substantial dense anomaly discriminability is already latent in
CLIP's frozen visual projector and can be exposed without training.
\end{abstract}

\section{Introduction}
\label{Introduction}

Anomaly detection (AD) aims to identify samples or regions that deviate from
normal patterns \citep{pang2021deep,ruff2021unifying}, and is critical in
industrial inspection \citep{bergmann2019mvtec,zou2022visa,qu2023investigating}
and medical imaging \citep{huang2024adapting,bao2024bmadbenchmarksmedicalanomaly}.
Conventional AD methods learn target-specific normality through reconstruction
and generative modeling
\citep{zavrtanik2021draem,he2023diad}, teacher--student
feature distillation \citep{bergmann2020uninformed,deng2022anomaly,zhang2023destseg},
explicit distribution modeling \citep{rudolph2022fully,gudovskiy2022cflow},
feature matching
\citep{cohen2020spade,defard2021padim,roth2022patchcore}, and self-supervised
learning with synthetic anomalies
\citep{li2021cutpaste,zavrtanik2021draem,chen2024unified}.
Labeled data in the target domain are often scarce or unavailable, motivating
interest in zero-shot AD (ZSAD) \citep{zhou2024anomalyclip,chen2025cops}. However, recognizing and localizing previously unseen anomalies without
target-domain supervision remains challenging.

Vision--language models such as CLIP \citep{radford2021clip} offer a natural
foundation for ZSAD: their shared image--text space makes it possible to compare
visual features directly with semantic prototypes such as ``normal'' and ``abnormal''
\citep{jeong2023winclip}. Yet CLIP is pretrained for global image--text retrieval,
whereas anomaly detection demands fine-grained sensitivity to subtle local
deviations. Early training-free methods bridge this gap by re-encoding multi-scale
sliding windows \citep{jeong2023winclip}, at the cost of heavy inference overhead, or by modifying the encoder's attention \citep{chen2023clipad}.

Recent methods turn to auxiliary labeled datasets to establish dense
patch-level alignment, proposing various designs to enhance domain generalization, such
as object-agnostic prompts \citep{zhou2024anomalyclip,cao2024adaclip}, controlled visual
adaptation \citep{ma2025aaclip}, foreground--background disentanglement \citep{hu2026fbclip},
and retrieval from a feature-label memory bank \citep{mrad2026}.
Methods based on vision foundation models instead train lightweight tokens,
adapters or projectors without a text encoder
\citep{visualad2026,anomalyvfm2026,zhai2026foundad}.
Despite these efforts, even the latest detectors still struggle with cross-domain
generalization, suggesting that models trained on specific source datasets can
inherit strong source-domain biases.
Indeed, our cross-source comparisons confirm that switching the training domain causes
noticeable performance instability on unseen targets (Table~\ref{tab:source_pairs} in
Appendix~\ref{app:training_source}).
This persistent source bias, along with the heavy annotation burden, motivates a
training-free path and raises a fundamental question:
\textbf{how much dense anomaly discriminability is already encoded by frozen
CLIP itself?}

We answer this question at the level of CLIP's visual projector. CLIP
contains a fixed linear map $\proj\in\R^{d_t\times d_v}$ that projects its global
visual token into the shared image--text space. When this map is reused for patch
tokens, however, its anomaly scores tend to rank normal and anomalous regions in
the wrong order. Rather than learning a replacement, we derive a patch-to-text
anomaly operator directly from $\proj$. The resulting method, \textbf{0-CLIP},
is training-free and requires neither parameter optimization nor any labeled
data. Its construction progressively adapts the retrieval projector to dense AD
(Figures~\ref{fig:step1}--\ref{fig:step3}). First, negating $\proj$ reverses its
cosine similarities to the text prototypes, correcting the normal--abnormal score
polarity. Second, we keep only the leading singular directions of $\proj$, obtained by a
thin SVD, to form a compact operator. Third, we examine nearby
lower-energy directions and retain only those that improve separation on the
first unlabeled test image. This selection is performed separately for each feature
layer, producing layer-specific operators whose scores are combined for pixel- and
image-level detection.

\begin{figure}[t]
\centering
\vspace{-1.5mm}
\includegraphics[width=0.33\textwidth]{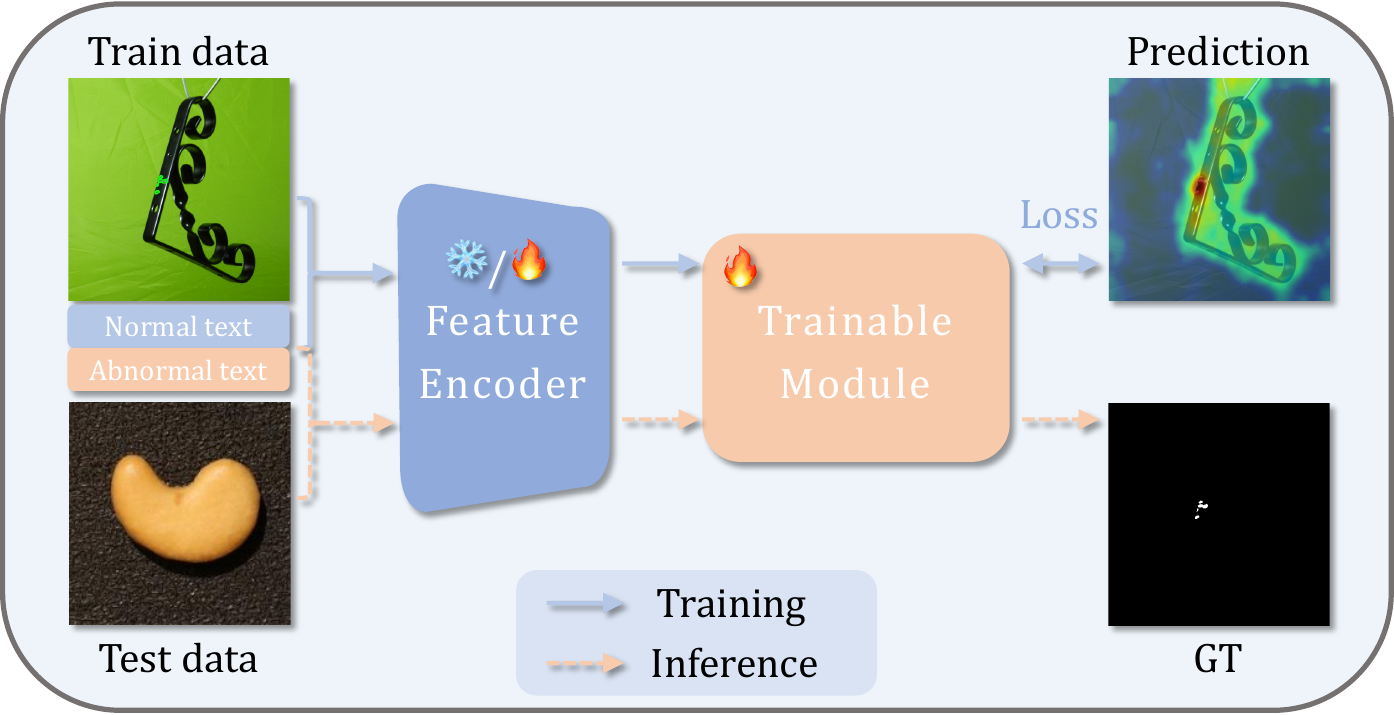}\hfill
\includegraphics[width=0.33\textwidth]{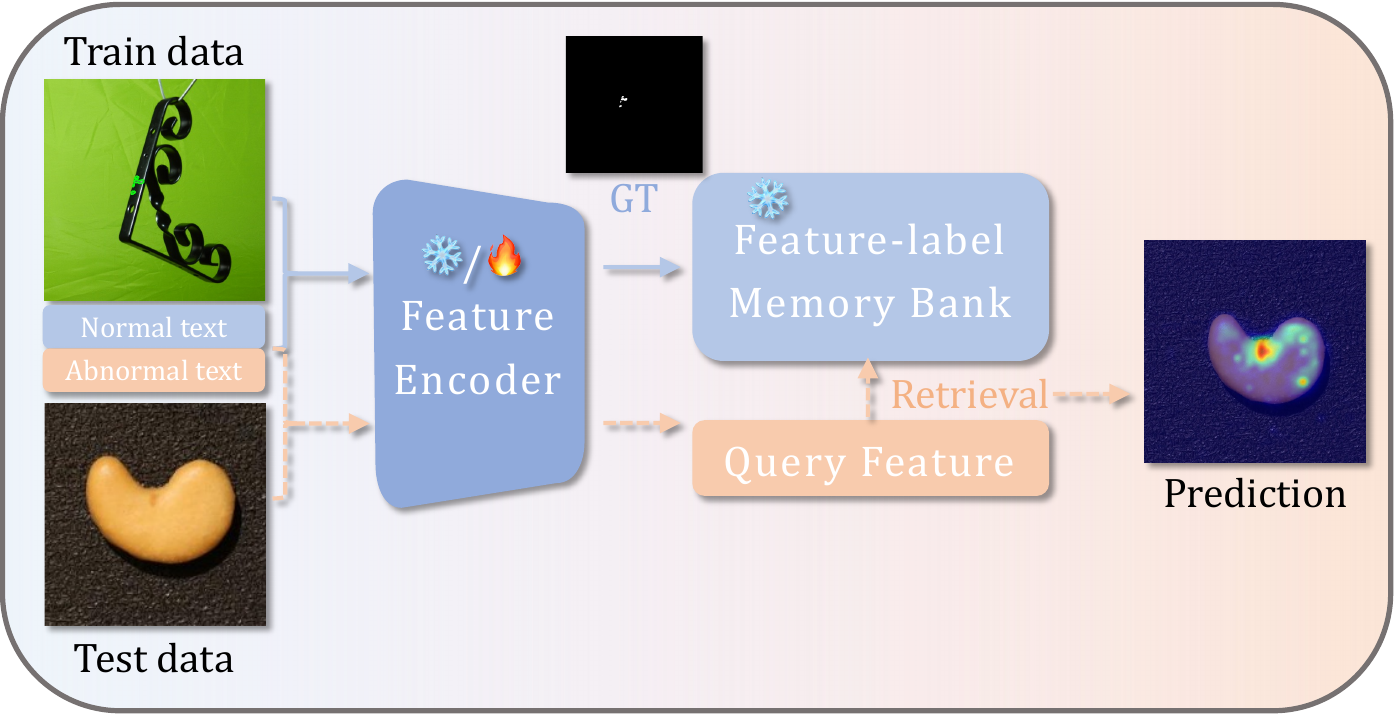}\hfill
\includegraphics[width=0.33\textwidth]{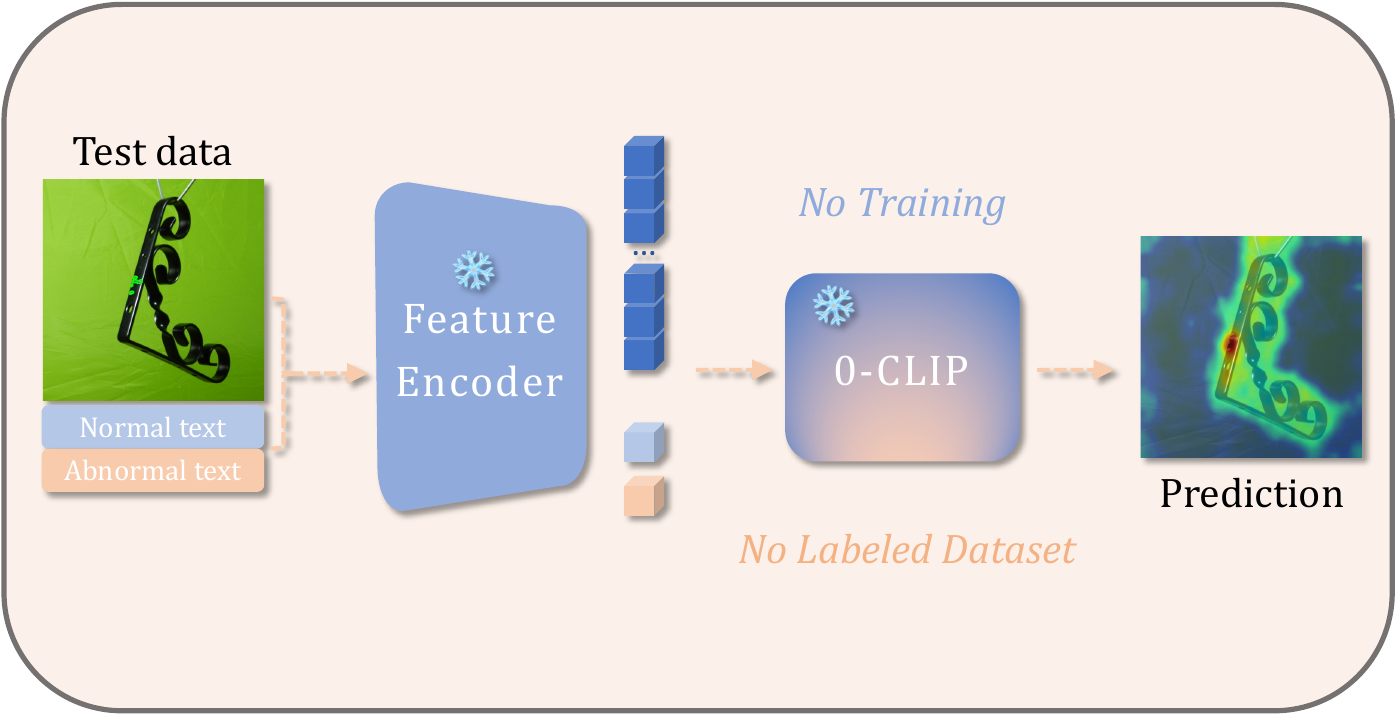}%
\vspace{-1.5mm}
\caption{\textbf{Patch-to-text anomaly modeling with CLIP.}
\figleft\ CLIP-based AD methods learn patch-to-text alignment with prompts or
adapters using auxiliary data.
\figcenter\ MRAD~\citep{mrad2026} models anomalies by retrieving reference features from
its feature-label memory bank, which is built from a separate labeled auxiliary dataset.
\figright\ 0-CLIP keeps the whole pipeline frozen and predicts directly from the
test data, requiring neither training nor a labeled auxiliary dataset.}
\vspace{-4mm}
\label{fig:paradigm}
\end{figure}

In summary, our contributions are:
\begin{itemize}
    \item We show empirically that CLIP's frozen visual projector already carries
    dense anomaly information: its patch-level scores are consistently
    polarity-reversed, and its singular directions can be reweighted and
    reselected into an operator suited to dense AD.
    \item Building on this, we propose \textbf{0-CLIP}, a training-free method that
    constructs layer-specific patch-to-text operators for AD: it reverses the
    projector's score polarity, forms a compact operator from the principal
    singular directions, and selectively recovers lower-energy directions
    using a label-free separation criterion on the first test image.
    \item Through extensive experiments on industrial and medical benchmarks, we
    show that \textbf{0-CLIP} achieves performance comparable to training-based
    methods in both offline and online settings, without training in either.
    Ablation studies further validate the effectiveness
    of each component in our construction.
\end{itemize}

\section{Related Work}
\label{Related Work}

\subsection{CLIP-based Anomaly Detection}
\label{sec:related_clip_ad}

Large vision--language models~\citep{radford2021clip,jia2024evaclip,bai2024siglip}
enable zero-shot AD by matching image regions with normal and abnormal text in a
shared embedding space, as pioneered by WinCLIP~\citep{jeong2023winclip}. The core difficulty is that CLIP is
trained for image-level retrieval, so its patch tokens carry weak anomaly
semantics. WinCLIP sidesteps this by re-encoding multi-scale windows as
standalone images, keeping the model frozen but paying for it in
stride-limited resolution and inference cost. CLIP Surgery~\citep{li2025clipsurgery}
and CLIP-AD~\citep{chen2023clipad} observe reversed patch--text
similarities and correct the patch features with value--value attention, leaving
the projector unchanged. APRIL-GAN instead trains linear
projectors that map patch tokens into the text
space~\citep{chen2023aprilgan}. Most subsequent work follows this
route of scoring patch tokens directly, closing the alignment gap with
components trained on auxiliary annotations: learned
prompts~\citep{zhou2024anomalyclip,cao2024adaclip,qu2024vcp,zhu2024fine,qu2025bayespfl,dlvpclip2026},
lightweight adapters over frozen
features~\citep{ma2025aaclip,fang2025afclip,gao2025adaptclip},
patch-specialized experts~\citep{park2026moeclip}, and foreground--background
disentanglement~\citep{hu2026fbclip}. MRAD retrieves labeled reference features
from its feature-label memory bank, built from a separate labeled auxiliary
dataset~\citep{mrad2026}.
These approaches depend on auxiliary labeled data to establish patch-level
alignment. In contrast, 0-CLIP derives the
patch-to-text operator in closed form from CLIP's frozen projector.

\subsection{Online Zero-Shot Anomaly Detection}
\label{sec:related_online_ad}

Normal-reference AD is distinct from both zero-shot protocols considered here.
PatchCore~\citep{roth2022patchcore} constructs a memory bank from target-domain
normal images and keeps it fixed at inference, as do few-shot
variants~\citep{zhu2024inctrl}. Offline
zero-shot AD scores images independently after initialization. Batch methods,
including ACR~\citep{li2023acr} and MuSc~\citep{li2024musc,li2025muscv2}, exploit
cross-image rarity but need test samples in advance. In online zero-shot AD,
RareCLIP~\citep{he2025rareclip} estimates rarity using previously observed
unlabeled images, without a pre-collected normal support set. 0-CLIP supports offline
and online zero-shot inference without retraining.

\section{Method}
\label{Method}

\begin{figure}[t]
\centering
\vspace{-4mm}
\includegraphics[width=\textwidth]{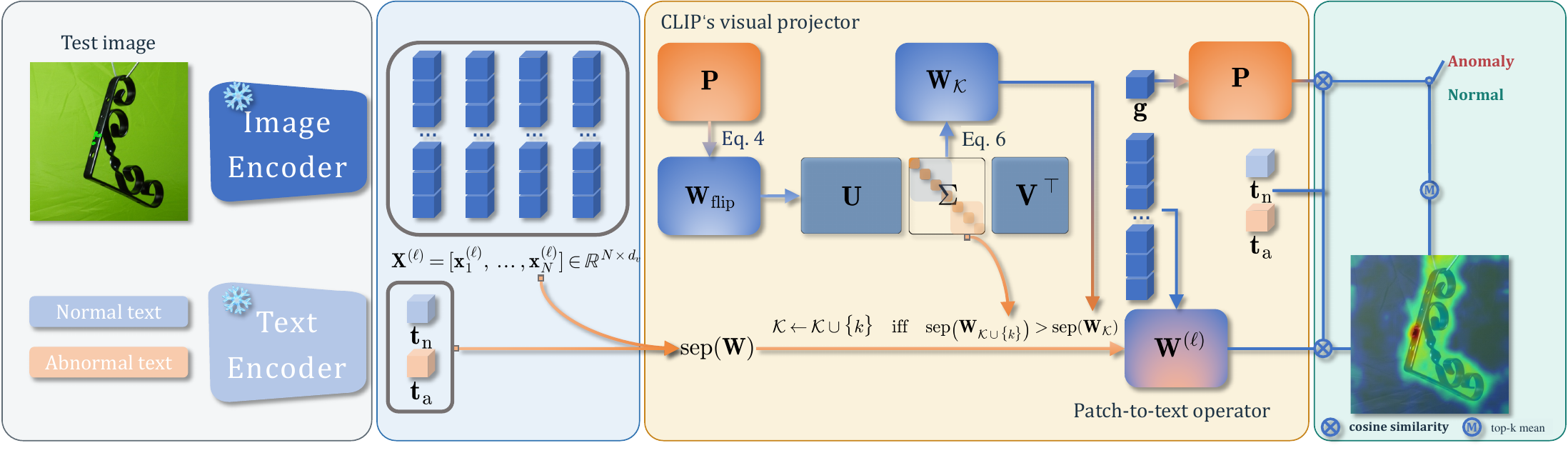}%
\vspace{-3mm}
\caption{\textbf{Overview of 0-CLIP.} Three closed-form corrections turn CLIP's
frozen visual projector into an anomaly operator, flipping the
polarity (Sec.~\ref{sec:negate}), truncating to the inverse-weighted principal
directions (Sec.~\ref{sec:denoise}), and recovering a few weak directions
selected without labels (Sec.~\ref{sec:recover}). Scoring patch tokens against the text
prototypes then gives the anomaly map and the image score.}
\vspace{-4mm}
\label{fig:method}
\end{figure}

\subsection{Preliminaries}

Given an image, CLIP's visual encoder produces a global token
$\bm{g}\in\R^{d_v}$ and patch tokens,
\begin{equation}
\X^{(\ell)} = [\bm{x}^{(\ell)}_1,\dots,\bm{x}^{(\ell)}_N]^{\!\top} \in \R^{N\times d_v},
\qquad \ell \in \mathcal{L},
\label{eq:multilayer-feat}
\end{equation}
where $\mathcal{L}$ denotes the selected backbone layers. CLIP's visual
projector is a linear map
$\proj\in\R^{d_t\times d_v}$ that sends the global token into the
shared image--text space, $\proj\bm{g}\in\R^{d_t}$. This space also contains
two prompt-ensemble prototypes, $\tn,\ta\in\R^{d_t}$, representing ``normal''
and ``abnormal''.
Because CLIP provides no layer-specific projector for patch tokens, each layer
requires a patch-to-text map $\W^{(\ell)}\in\R^{d_t\times d_v}$. We score each
patch by contrasting its similarity to the two prototypes with a
temperature-$\tau$ softmax, then average across layers:
\begin{equation}
s_i
\;=\;
\frac{1}{|\mathcal{L}|}\sum_{\ell\in\mathcal{L}}
\frac{\exp(\cossim{\W^{(\ell)}\bm{x}^{(\ell)}_i}{\ta}/\tau)}
{\exp(\cossim{\W^{(\ell)}\bm{x}^{(\ell)}_i}{\tn}/\tau)+
 \exp(\cossim{\W^{(\ell)}\bm{x}^{(\ell)}_i}{\ta}/\tau)}
\;\in\;[0,1],
\label{eq:patch-cosine}
\end{equation}
where $\cossim{\cdot}{\cdot}$ denotes cosine similarity. The resulting field
$\{s_i\}$ forms the pixel-level anomaly map.
Most CLIP-based methods learn each map
$\W^{(\ell)}=\W^{(\ell)}_\theta$ as a linear layer using
pixel-level labels from an auxiliary dataset.
For image-level detection, the global cue $s_{\mathrm{g}}$ is computed with the
same softmax using $\proj\bm{g}$. It is commonly combined with the strongest
localized cue:
\begin{equation}
S_{\mathrm{cls}}
\;=\;
\lambda\,s_{\mathrm{g}} + (1-\lambda)\max_i s_i.
\label{eq:cls-fuse}
\end{equation}

0-CLIP constructs these maps for each layer in a training-free manner.
Sections~\ref{sec:negate}, \ref{sec:denoise}, and \ref{sec:recover} describe the
construction (Figure~\ref{fig:method}), and Section~\ref{sec:pipeline} presents the
inference procedure for AD. The diagnostic figures accompanying these three steps
follow the protocols in Appendix~\ref{app:figure_protocols}.

\subsection{Flip the polarity}
\label{sec:negate}

\begin{wrapfigure}{r}{0.50\textwidth}
\centering
\vspace{-5mm}
\includegraphics[width=0.50\textwidth]{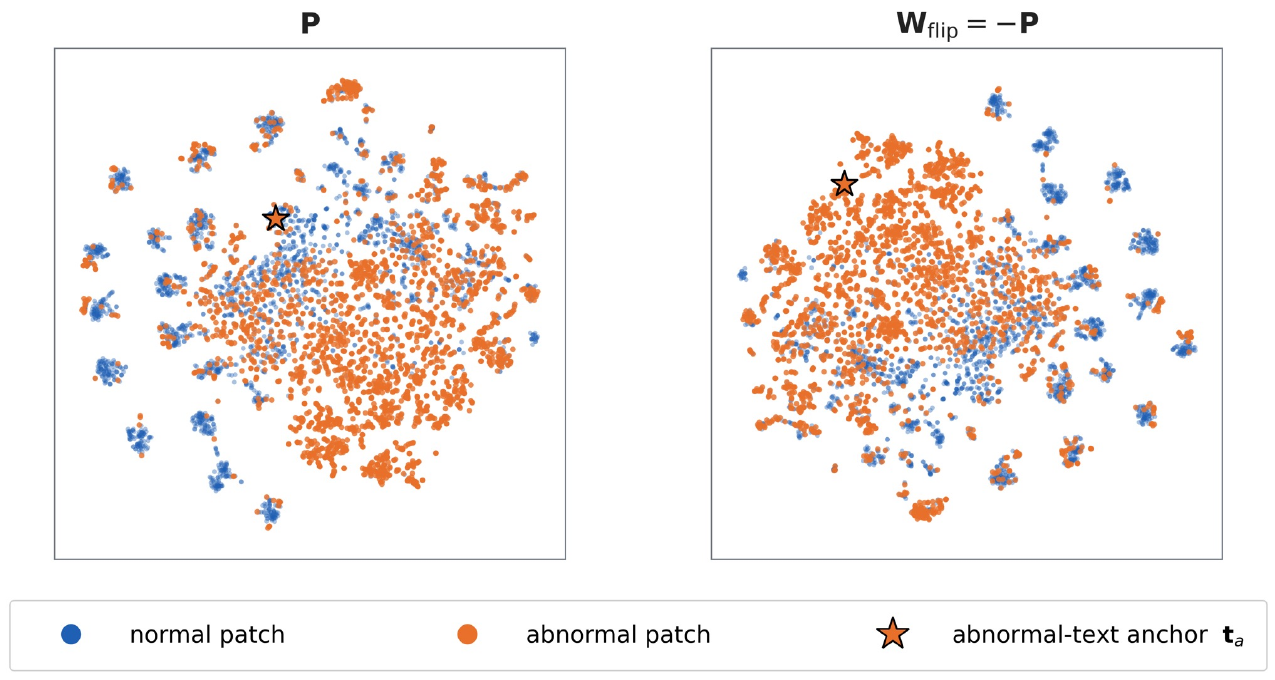}%
\vspace{-2mm}
\caption{\textbf{Flip the polarity.} Negating $\proj$ reverses patch alignment
with the abnormal-text anchor $\ta$, the averaged CLIP text embedding of
\mbox{``abnormal''} prompts, placing abnormal patches closer.}
\label{fig:step1}
\vspace{1mm}
\end{wrapfigure}
\textbf{CLIP's visual projector induces the wrong score polarity for AD, so we reverse it by negating the projector.} CLIP's visual projector $\proj$
was trained to map a global image feature near its matching caption in the
shared embedding space. When it is reused at the patch level, we observe that
anomalous patches tend to score below normal ones, as also shown in prior
work~\citep{li2025clipsurgery,chen2023clipad}. Thus, we initialize
$\W_{\mathrm{flip}}$ by negating $\proj$,
\begin{equation}
\W_{\mathrm{flip}} \;=\; -\,\proj.
\label{eq:negate}
\end{equation}
Negating a projected patch reverses its cosine similarity to both text prototypes.
Writing $p_i(\W)$ for the single-layer anomaly probability under the binary
normal--abnormal softmax in \eqref{eq:patch-cosine}, negation gives
$p_i(-\W)=1-p_i(\W)$ for every patch, so patches that the forward map scores as
most normal become the most anomalous, without learned parameters
(Figure~\ref{fig:step1}). In our ablations, this sign flip provides the largest
individual improvement, suggesting that $\proj$ already contains useful
discriminative structure but with a polarity poorly matched to anomaly detection.
This polarity reversal persists across layers and classes on both MVTec-AD and
VisA (Appendix Figures~\ref{fig:layers_mvtec}--\ref{fig:classes_visa}).

\subsection{Reduce to the principal directions}
\label{sec:denoise}

\begin{wrapfigure}{r}{0.50\textwidth}
\centering
\vspace{-5mm}
\includegraphics[width=0.50\textwidth]{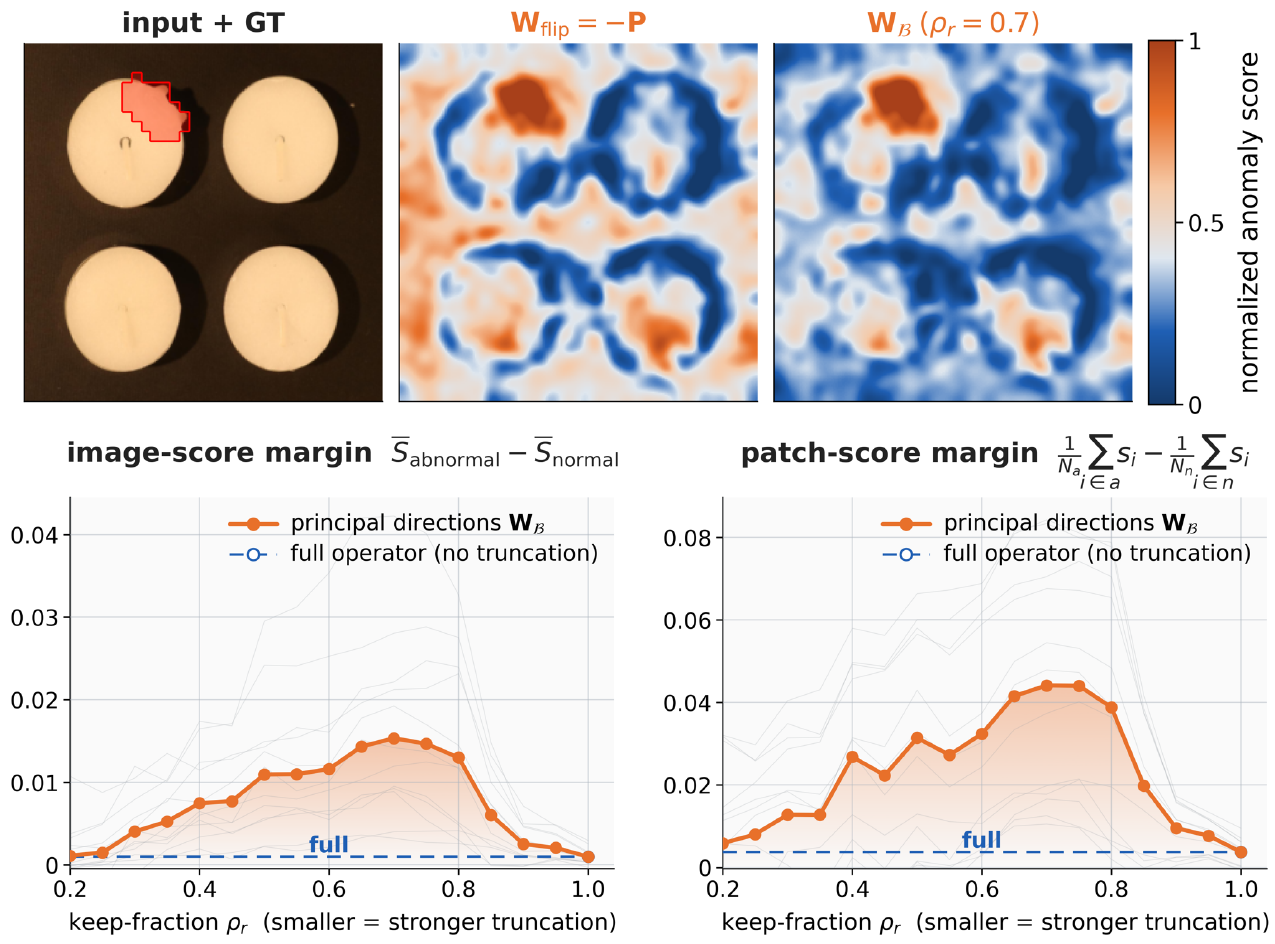}%
\vspace{-2mm}
\caption{\textbf{Reduce to the principal directions.}
Retaining the leading components suppresses
diffuse background responses and widens patch- and image-score gaps.}
\label{fig:step2}
\end{wrapfigure}
\textbf{We retain a compact set of rebalanced principal directions.} Negation
changes only the sign of $\proj$: every direction of the retrieval map survives,
carrying the same weight it had for retrieval. Those weights are highly uneven, so
a few directions drive most of each patch score, while the many weak ones
contribute unstable, task-irrelevant variation. We expose this spectral
structure through the thin SVD
\begin{equation}
\proj=\U\Sig\V^{\!\top},
\quad \Sig=\mathrm{diag}(\sigma_1,\dots,\sigma_r),
\label{eq:svd}
\end{equation}
where $\sigma_1\ge\cdots\ge\sigma_r>0$. For any retained index set
$\mathcal{K}$, we construct the rank-selective visual-to-text operator
\begin{equation}
\W_{\mathcal{K}}
\;=\; -\!\sum_{k\in\mathcal{K}} \frac{1}{\sigma_k}\,\bm{u}_k\bm{v}_k^{\!\top},
\label{eq:Wk}
\end{equation}
where $\bm{u}_k$ and $\bm{v}_k$ are the $k$-th columns of $\U$ and $\V$,
respectively, and $\sigma_k$ is the corresponding singular-value gain.
This operator has two knobs. The index set $\mathcal{K}$ selects which singular
directions survive; we initialize it with the leading block
$\mathcal{B}=\{1,\dots,n_r\}$, where $n_r=\lfloor\rho_r\,r\rfloor$, and
write $\W_{\mathcal{B}}$ for the operator it induces. The reciprocal
weights $1/\sigma_k$ then rebalance the survivors, reversing the original gain
ordering so that the largest retrieval components no longer dominate the retained
subspace. If all directions are retained, $\W_{\mathcal{K}}$ is the negated
transpose of the pseudoinverse $\proj^\dagger=\V\Sig^{-1}\U^{\!\top}$. Unlike
$\proj^\dagger$, which maps text back to the visual space, $\W_{\mathcal{K}}$ keeps
the visual-to-text direction of $\proj$ and only replaces each $\sigma_k$ by
$1/\sigma_k$. The resulting compact operator markedly suppresses the diffuse
background responses of $\W_{\mathrm{flip}}$ and concentrates high scores on the
defective regions (Figure~\ref{fig:step2}). These cleaner maps reflect a wider
score gap: over a broad range of retention ratios, anomalous patches and images
score farther above their normal counterparts than under the full operator,
confirming the benefit of selecting and reweighting principal directions for
localized AD.

\subsection{Recover lower-energy directions}
\label{sec:recover}

\begin{figure}[t]
\vspace{-3mm}
\centering
\includegraphics[width=\textwidth]{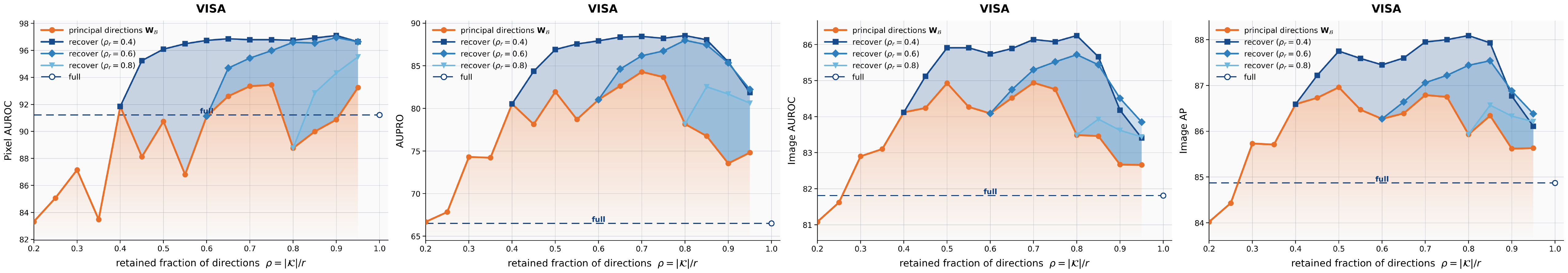}%
\vspace{-2mm}
\caption{\textbf{Recover lower-energy directions on VisA.}
Orange uses the principal block of Section~\ref{sec:denoise} alone.
The three blue curves recover directions that improve separation on the first
unlabeled test image, starting from base ratios $\rho_r$ of $0.4$, $0.6$ or $0.8$.
Shaded regions show the recovery gains. The dashed line marks the
full inverse-weighted operator $-(\proj^\dagger)^{\!\top}$.}
\label{fig:step3}
\vspace{-3.5mm}
\end{figure}

\textbf{We recover low-energy directions that improve separation.}
Truncating at $n_r$ is convenient but blunt: $\sigma_k$ ranks
directions by their role in CLIP's retrieval geometry, and this ordering need not
match their usefulness for AD. Some directions just beyond the retained block
may still help AD despite low retrieval energy.
To evaluate these candidates, we calibrate each class on the first unlabeled image of
its test stream. This image is not selected by label and may be normal or anomalous.
Since each evaluation seed reshuffles the stream, the calibration image varies
randomly across seeds. Let
$\{\bm{x}_i\}_{i=1}^{N_{\rm cal}}$ collect the patches pooled across six views
of this image (Appendix~\ref{app:implementation_details}).
For $\W$, we define separation as
\begin{equation}
\mathrm{Sep}(\W)
\;=\;
\frac{1}{N_{\rm cal}}\sum_{i=1}^{N_{\rm cal}}
\Big(
\cossim{\W\bm{x}_i}{\ta}
-
\cossim{\W\bm{x}_i}{\tn}
\Big),
\label{eq:prototype-separation}
\end{equation}
where the two terms are the cosine similarities to the abnormal and normal
text prototypes, respectively. As the patches are unlabeled and may contain no
defect, $\mathrm{Sep}$ measures the average prototype contrast that the score
uses.

Starting from $\mathcal{K}=\mathcal{B}$, we scan the next
$n_e=\lfloor\rho_e\, r\rfloor$ candidates in descending singular-value order and
retain $k$ iff its inclusion improves separation:
\begin{equation}
\mathcal{K}\leftarrow\mathcal{K}\cup\{k\}
\quad\text{iff}\quad
\mathrm{Sep}\!\big(\W_{\mathcal{K}\cup\{k\}}\big)
>
\mathrm{Sep}\!\big(\W_{\mathcal{K}}\big),
\qquad
k=n_r{+}1,\dots,n_r{+}n_e.
\label{eq:greedy}
\end{equation}
The final 0-CLIP construction gives
$\W=\W_{\mathcal{K}}$, where $\mathcal{K}$ contains the base indices and the
accepted candidate directions. Thus, 0-CLIP first forms a compact principal
operator whose inverse singular-value weights prevent dominant retrieval components
from overwhelming the retained subspace, then augments it with lower-energy
directions only when they improve separation.
Figure~\ref{fig:step3} verifies this selection
empirically: across all four metrics, the blue selection curves lie above the
orange principal-direction baseline over most retention ratios, while the blue
shaded regions mark the improvement produced by the selected weak components.
These gains build on the principal block rather than replace it, since recovering
from the leading direction alone saturates early (Figure~\ref{fig:need_denoise}).

\subsection{Inference implementation}
\label{sec:pipeline}

\textbf{Anomaly score.}
The basis of $\proj$ and the leading block $\mathcal{B}$ are shared across
layers, but $\mathrm{Sep}$ is evaluated on the calibration patches of each layer, so
\eqref{eq:greedy} can produce a distinct index set $\mathcal{K}^{(\ell)}$ and
operator $\W^{(\ell)}$. Averaging their anomaly probabilities with uniform
weights as in \eqref{eq:patch-cosine} gives one text-branch score
$s_i\in[0,1]$ per patch. For localization these scores are
reshaped to the $\sqrt{N}\times\sqrt{N}$ patch grid, bilinearly upsampled and
Gaussian smoothed to obtain a map $\bm{A}\in\R^{H\times W}$. For
classification we combine the global-token score $s_{\mathrm{g}}$ with the
mean of the top-$k$ pixels of $\bm{A}$,
\begin{equation}
S
\;=\;
\lambda\,s_{\mathrm{g}}
\;+\;
(1-\lambda)\,\frac{1}{k}\sum_{u\in\mathrm{top\text{-}}k(\bm{A})} \bm{A}_u ,
\label{eq:imagescore}
\end{equation}
so that a cluster of confidently anomalous pixels suffices, while isolated
outliers are suppressed.

\definecolor{clscmt}{RGB}{0,124,124}
\definecolor{clsfun}{RGB}{219,38,124}
\definecolor{clskey}{RGB}{110,60,180}
\definecolor{clsop}{RGB}{40,60,210}
\providecommand{\eqn}[1]{{\color{clscmt}Eq.~(\plaineqref{#1})}}

\lstdefinestyle{zeroclip}{
  language=Python,
  basicstyle=\footnotesize\linespread{1.06}\fontfamily{zi4}\selectfont,
  commentstyle=\color{clscmt},
  keywordstyle=\color{clskey}\bfseries,
  emph={svd,floor,encode,sep,mean,prob,smooth,upsample,topk,op,range,len},
  emphstyle=\color{clsfun},
  morekeywords={for,in,if,def,return},
  showstringspaces=false,
  columns=fullflexible,
  keepspaces=true,
  xleftmargin=1.5em,
  aboveskip=0.4em,
  belowskip=0.2em,
  escapeinside={(*}{*)},
  literate=
    {=}{{{\color{clsop}=}}}1
    {+}{{{\color{clsop}+}}}1
    {*}{{{\color{clsop}*}}}1
    {>}{{{\color{clsop}>}}}1
    {@}{{{\color{clsop}@}}}1
    {-}{{{\color{clsop}-}}}1,
}

\makeatletter
\def\fs@ruled{%
  \def\@fs@cfont{\bfseries}\let\@fs@capt\floatc@ruled
  \def\@fs@pre{\vspace{-4mm}\hrule height.8pt depth0pt \kern2pt}%
  \def\@fs@post{\kern2pt\hrule\relax\vspace{-4mm}}%
  \def\@fs@mid{\kern2pt\hrule\kern2pt}%
  \let\@fs@iftopcapt\iftrue}
\makeatother
\begin{algorithm}[t]
\caption{\textbf{0-CLIP.} Calibration and offline scoring for one class.}
\label{alg:0clip}
\lstset{style=zeroclip}
\begin{lstlisting}
# P: frozen CLIP projector; t_n, t_a: normal / abnormal text prototypes
# layers: selected layers; rho_r, rho_e: retention / recovery ratios
U, sig, Vt = svd(P); r = len(sig)                 # (*\eqn{eq:svd}*)
n_r, n_e = floor(rho_r * r), floor(rho_e * r)
def op(K): return -(U[:, K] / sig[K]) @ Vt[K]     # (*\eqn{eq:Wk}*)

x0 = pooled_patches(six_views(stream[0]))  # first unlabeled image
W = {}
for l in layers:
    W[l] = op(range(n_r))       # principal directions
    for k in range(n_r, n_r + n_e):
        W_try = W[l] + op([k])
        if sep(W_try, x0[l]) > sep(W[l], x0[l]): W[l] = W_try  # (*\eqn{eq:greedy}*)

for img in stream:
    g, x = encode(img)
    x = blend_neighbors(x)  # 0.6 token + 0.4 local mean
    s = mean([prob(W[l] @ x[l].T, t_n, t_a) for l in layers], axis=0)
    A, s_g = smooth(upsample(s)), prob(P @ g, t_n, t_a)
    score = lam * s_g + (1 - lam) * mean(topk(A))  # (*\eqn{eq:imagescore}*)
\end{lstlisting}
\end{algorithm}

\textbf{Offline and online inference.}
After calibration, $\{\W^{(\ell)}\}$ remains fixed for each class.
Offline inference scores each image independently. Online inference
combines our text scores with the unmodified rarity branch of
RareCLIP~\citep{he2025rareclip}, using only previously observed
unlabeled images of the same class. Appendix~\ref{app:implementation_details}
describes the reference updates and score fusion.

\section{Experiments}
\label{Experiments}

\subsection{Experimental Setup}
\label{sec:setup}

\textbf{Datasets.}
Following recent ZSAD work, we
evaluate on 15 industrial and medical benchmarks. For the industrial domain we use MVTec-AD
\citep{bergmann2019mvtec}, VisA \citep{zou2022visa}, BTAD
\citep{mishra2021vt}, MPDD \citep{mpddjezek2021deep}, DAGM
\citep{dagmwieler2007weakly}, DTD-Synthetic \citep{dtdaota2023zero}, SDD
\citep{sddtabernik2020segmentation}, KSDD2 \citep{ksdd2bovzivc2021mixed}, and
Real-IAD \citep{wang2024real}. For the medical domain we use four subsets from
BMAD \citep{bao2024bmadbenchmarksmedicalanomaly}: Brain MRI, Liver
CT, Retina RESC, and Retina OCT, together with the brain-tumour set Br35H
\citep{br35h} and TN3K (thyroid ultrasound) \citep{gong2021multi}. Datasets are
summarized in Table~\ref{tab:dataset_stats}.

\textbf{Evaluation metrics and baselines.}
We report pixel-level AUROC (P-AUROC) and per-region overlap
(PRO)~\citep{bergmann2020uninformed} for localization, and image-level AUROC
(I-AUROC) and average precision (I-AP) for classification, following prior
ZSAD work~\citep{zhou2024anomalyclip,jeong2023winclip}.
We compare 0-CLIP with seven CLIP-based ZSAD methods: the training-free
WinCLIP~\citep{jeong2023winclip}, and six methods that use labeled auxiliary data, namely
AdaCLIP~\citep{cao2024adaclip}, AnomalyCLIP~\citep{zhou2024anomalyclip},
AA-CLIP~\citep{ma2025aaclip}, RareCLIP~\citep{he2025rareclip},
MRAD~\citep{mrad2026} and FB-CLIP~\citep{hu2026fbclip}. Details are given in
Appendix~\ref{app:baselines}.

\textbf{Implementation details.}
Algorithm~\ref{alg:0clip} summarizes calibration and offline scoring.
We use a frozen OpenCLIP \texttt{ViT-L/14-336} backbone
\citep{radford2021clip} with $518\times518$ inputs. We uniformly average anomaly probabilities across layers
$\{12,16,20,24\}$. We set $\rho_r=0.6$, $\rho_e=0.1$, and
construct and freeze the class-specific weights using the first test image.
The global cue $s_{\mathrm{g}}$ uses CLIP's unmodified $\proj\bm{g}$.
The online setting$^{\dagger}$ follows the official rarity-aware protocol of RareCLIP
\citep{he2025rareclip}. We average the main results over five seeds (0--4), each randomly
shuffling the test stream within each class and using its first image for
calibration. All runs use a single NVIDIA RTX 4090 (24\,GB). Full implementation
details are provided in Appendix~\ref{app:implementation_details}.

\subsection{Main Results}
\label{sec:main_results}

\providecommand{\sd}[1]{\textsubscript{\textcolor{gray}{\tiny #1}}}
\providecommand{\ms}[2]{#1\sd{#2}}

\definecolor{rankBest}{HTML}{355C8A}
\definecolor{rankSecond}{HTML}{91ADD0}
\definecolor{rankThird}{HTML}{C2D6EA}
\providecommand{\rankbox}[3]{{\setlength{\fboxsep}{1.4pt}\colorbox{#1}{\color{#2}#3}}}
\providecommand{\pa}[1]{\rankbox{rankBest}{white}{#1}}
\providecommand{\pb}[1]{\rankbox{rankSecond}{black}{#1}}
\providecommand{\pc}[1]{\rankbox{rankThird}{black}{#1}}
\providecommand{\ia}[1]{\rankbox{rankBest}{white}{#1}}
\providecommand{\ib}[1]{\rankbox{rankSecond}{black}{#1}}
\providecommand{\ic}[1]{\rankbox{rankThird}{black}{#1}}
\providecommand{\ours}[1]{\multirow{2}{*}{\textbf{0-CLIP}#1}}

\begin{table}[t]
\vspace{-5mm}
\centering
\caption{\textbf{Pixel-level anomaly detection.} We report
\textbf{P-AUROC\,/\,PRO} (\%) on industrial (\texttwemoji{2699}) and medical
(\texttwemoji{1f3e5}) datasets, highlighting the \pa{best}, \pb{second} and
\pc{third} per metric. ``--'' marks unreported entries, excluded from averages.
0-CLIP: five-seed means, stds in
Table~\ref{tab:std}.}
\vspace{-3mm}
\label{tab:pixel}
\setlength{\tabcolsep}{3pt}
\renewcommand{\arraystretch}{1.46}
\resizebox{\textwidth}{!}{%
\begin{tabular}{l|c|c|c|c|c|c||c|c|c}
\hline
\multirow{3}{*}{Dataset}
& \multicolumn{6}{c||}{\textsc{Training-based}} & \multicolumn{3}{c}{\textsc{Training-free}} \\
\cline{2-10}
& AdaCLIP & AnomCLIP & AA-CLIP & RareCLIP$^{\dagger}$ & MRAD$^{\ddagger}$ & FB-CLIP
& WinCLIP & \ours{} & \ours{$^{\dagger}$} \\
& ECCV'24 & ICLR'24 & CVPR'25 & ICCV'25 & ICLR'26 & CVPR'26
& CVPR'23 & & \\
\hline
\texttwemoji{2699}~MVTec-AD & 86.8\,/\,33.8 & 91.1\,/\,81.4 & 91.9\,/\,84.6 & \pb{97.7}\,/\,\pb{93.5} & 93.0\,/\,86.8 & 91.9\,/\,85.7 & 85.1\,/\,64.6 & \pc{94.9}\,/\,\pc{87.3} & \pa{97.8}\,/\,\pa{94.0} \\
\texttwemoji{2699}~VisA & 95.1\,/\,71.3 & 95.5\,/\,87.0 & 95.5\,/\,83.0 & \pb{98.8}\,/\,\pb{93.5} & 95.9\,/\,88.0 & \pc{96.3}\,/\,\pc{91.4} & 79.6\,/\,56.8 & 95.3\,/\,86.2 & \pa{98.9}\,/\,\pa{93.7} \\
\texttwemoji{2699}~BTAD & 87.7\,/\,17.1 & 93.3\,/\,69.3 & 94.0\,/\,69.0 & \pb{97.5}\,/\,\pb{82.2} & 95.4\,/\,72.8 & 95.8\,/\,80.0 & 71.4\,/\,32.8 & \pc{96.5}\,/\,\pc{81.7} & \pa{98.0}\,/\,\pa{83.9} \\
\texttwemoji{2699}~MPDD & 95.2\,/\,10.8 & 96.2\,/\,79.7 & 96.7\,/\,88.4 & \pc{97.3}\,/\,\pb{93.3} & \pa{97.9}\,/\,90.6 & 96.9\,/\,\pc{91.1} & 71.2\,/\,48.9 & 96.2\,/\,\pc{91.1} & \pb{97.5}\,/\,\pa{93.5} \\
\texttwemoji{2699}~DTD-Syn & 94.1\,/\,24.9 & 97.6\,/\,88.3 & 96.4\,/\,85.9 & \pb{98.1}\,/\,\pb{94.8} & \pb{98.1}\,/\,89.8 & \pa{98.3}\,/\,92.6 & 78.4\,/\,51.0 & \pc{98.0}\,/\,\pc{94.0} & \pa{98.3}\,/\,\pa{95.2} \\
\texttwemoji{2699}~SDD & 79.5\,/\,4.9 & 90.1\,/\,62.9 & 86.8\,/\,53.1 & 89.1\,/\,71.4 & \pb{93.0}\,/\,\pc{72.0} & 90.4\,/\,64.0 & 55.9\,/\,14.7 & \pc{91.9}\,/\,\pa{78.0} & \pa{93.5}\,/\,\pb{77.8} \\
\texttwemoji{2699}~DAGM & 76.2\,/\,56.3 & 96.5\,/\,88.4 & 91.6\,/\,76.5 & 97.0\,/\,\pc{94.0} & \pb{97.4}\,/\,90.3 & \pc{97.3}\,/\,\pb{94.1} & 75.5\,/\,44.4 & 96.9\,/\,\pb{94.1} & \pa{98.2}\,/\,\pa{96.4} \\
\texttwemoji{2699}~KSDD2 & 85.8\,/\,72.9 & 97.9\,/\,94.9 & \pa{99.3}\,/\,96.1 & 98.5\,/\,\pb{96.3} & \pc{98.9}\,/\,95.6 & \pb{99.1}\,/\,\pa{97.6} & 75.4\,/\,69.2 & 97.3\,/\,94.8 & 98.5\,/\,\pc{96.2} \\
\texttwemoji{2699}~Real-IAD & --\,/\,-- & 93.9\,/\,72.0 & 93.1\,/\,70.9 & \pb{97.0}\,/\,86.3 & 94.5\,/\,78.6 & \pc{95.9}\,/\,\pb{88.2} & --\,/\,-- & 95.3\,/\,\pc{87.4} & \pa{97.4}\,/\,\pa{88.6} \\
\hline
\texttwemoji{1f3e5}~Liver CT & 94.5\,/\,-- & 94.0\,/\,73.4 & 96.8\,/\,\pa{92.9} & \pb{97.3}\,/\,\pc{91.7} & 96.2\,/\,83.6 & \pc{96.9}\,/\,88.2 & 96.2\,/\,-- & 95.9\,/\,90.9 & \pa{97.5}\,/\,\pb{92.0} \\
\texttwemoji{1f3e5}~Brain MRI & 93.9\,/\,-- & 96.2\,/\,72.6 & 95.9\,/\,79.2 & \pb{96.8}\,/\,\pa{82.7} & \pc{96.4}\,/\,78.8 & \pc{96.4}\,/\,\pb{82.1} & 86.0\,/\,-- & 93.7\,/\,76.3 & \pa{96.9}\,/\,\pc{81.2} \\
\texttwemoji{1f3e5}~Retina RESC & 88.5\,/\,-- & 92.5\,/\,70.5 & 94.3\,/\,76.6 & \pa{95.9}\,/\,\pa{84.1} & 93.5\,/\,73.9 & \pc{94.8}\,/\,\pc{76.9} & 80.6\,/\,-- & 87.4\,/\,59.0 & \pb{95.1}\,/\,\pb{81.7} \\
\texttwemoji{1f3e5}~TN3K & 77.2\,/\,-- & 81.5\,/\,50.4 & \pa{83.9}\,/\,\pc{52.7} & \pc{82.2}\,/\,51.1 & 78.0\,/\,49.6 & 79.0\,/\,46.8 & 70.7\,/\,39.8 & \pb{82.4}\,/\,\pb{53.0} & 80.0\,/\,\pa{57.9} \\
\hline
\textbf{Average} & 87.9\,/\,36.5 & 93.6\,/\,76.2 & 93.6\,/\,77.6 & \pb{95.6}\,/\,\pb{85.8} & \pc{94.5}\,/\,80.8 & \pc{94.5}\,/\,\pc{83.0} & 77.2\,/\,46.9 & 94.0\,/\,82.6 & \pa{96.0}\,/\,\pa{87.1} \\
\hline
\end{tabular}%
}
\par\vspace{2pt}
{\scriptsize\raggedright
$^{\dagger}$ Online inference using unlabeled test-stream observations.
$^{\ddagger}$ Feature-label memory bank built from a separate labeled auxiliary dataset.\par}
\end{table}

\begin{table}[t]
\vspace{-2mm}
\centering
\caption{\textbf{Image-level anomaly detection.} Cells report
\textbf{I-AUROC\,/\,I-AP} (\%) on industrial (\texttwemoji{2699}) and medical
(\texttwemoji{1f3e5}) datasets, highlighting the \ia{best}, \ib{second} and
\ic{third} per metric. ``--'' marks unreported entries, excluded from averages.
0-CLIP: five-seed means, stds in
Table~\ref{tab:std}.}
\vspace{-3mm}
\label{tab:image}
\setlength{\tabcolsep}{3pt}
\renewcommand{\arraystretch}{1.46}
\resizebox{\textwidth}{!}{%
\begin{tabular}{l|c|c|c|c|c|c||c|c|c}
\hline
\multirow{3}{*}{Dataset}
& \multicolumn{6}{c||}{\textsc{Training-based}} & \multicolumn{3}{c}{\textsc{Training-free}} \\
\cline{2-10}
& AdaCLIP & AnomCLIP & AA-CLIP & RareCLIP$^{\dagger}$ & MRAD$^{\ddagger}$ & FB-CLIP
& WinCLIP & \ours{} & \ours{$^{\dagger}$} \\
& ECCV'24 & ICLR'24 & CVPR'25 & ICCV'25 & ICLR'26 & CVPR'26
& CVPR'23 & & \\
\hline
\texttwemoji{2699}~MVTec-AD & 92.0\,/\,96.4 & 91.5\,/\,96.2 & 90.5\,/\,94.9 & \ia{98.2}\,/\,\ia{99.3} & \ic{94.0}\,/\,\ib{97.4} & 92.4\,/\,\ic{96.6} & 91.8\,/\,95.1 & \ib{94.4}\,/\,\ib{97.4} & \ia{98.2}\,/\,\ia{99.3} \\
\texttwemoji{2699}~VisA & 83.0\,/\,84.9 & 82.1\,/\,85.4 & 84.6\,/\,82.2 & \ia{94.4}\,/\,\ia{95.3} & 85.7\,/\,88.3 & \ic{89.5}\,/\,\ic{90.7} & 78.1\,/\,77.5 & 85.3\,/\,87.0 & \ib{92.9}\,/\,\ib{93.7} \\
\texttwemoji{2699}~BTAD & 91.6\,/\,92.4 & 89.1\,/\,91.1 & 93.8\,/\,\ib{97.9} & \ib{95.9}\,/\,\ia{98.8} & 92.8\,/\,94.2 & 93.2\,/\,\ic{96.4} & 83.3\,/\,84.1 & \ic{95.0}\,/\,94.6 & \ia{96.5}\,/\,\ib{97.9} \\
\texttwemoji{2699}~MPDD & 76.4\,/\,80.4 & 73.7\,/\,76.5 & 73.9\,/\,79.7 & 75.8\,/\,81.3 & \ia{81.8}\,/\,\ib{83.4} & \ib{79.1}\,/\,\ia{86.2} & 61.5\,/\,69.2 & \ic{76.8}\,/\,\ic{81.8} & 73.3\,/\,77.5 \\
\texttwemoji{2699}~DTD-Syn & 92.8\,/\,97.0 & 94.5\,/\,97.7 & 93.3\,/\,97.8 & \ia{98.1}\,/\,\ia{99.3} & 96.0\,/\,\ic{98.4} & \ic{97.9}\,/\,\ib{99.1} & 63.8\,/\,83.5 & \ib{98.0}\,/\,\ia{99.3} & \ib{98.0}\,/\,\ia{99.3} \\
\texttwemoji{2699}~SDD & 77.5\,/\,65.7 & 82.7\,/\,\ic{73.8} & 63.8\,/\,41.0 & 83.4\,/\,72.6 & \ic{83.9}\,/\,\ib{76.2} & 80.8\,/\,72.0 & 54.8\,/\,37.7 & \ib{84.5}\,/\,\ia{78.4} & \ia{85.6}\,/\,\ib{76.2} \\
\texttwemoji{2699}~DAGM & 77.6\,/\,72.7 & 98.0\,/\,\ic{97.7} & 93.9\,/\,84.5 & 98.8\,/\,93.6 & 98.4\,/\,\ia{98.6} & \ic{99.0}\,/\,96.5 & 58.5\,/\,59.1 & \ib{99.5}\,/\,\ib{98.3} & \ia{99.6}\,/\,96.7 \\
\texttwemoji{2699}~KSDD2 & 90.5\,/\,77.7 & 90.8\,/\,76.5 & 94.1\,/\,87.1 & 94.4\,/\,88.0 & 95.1\,/\,88.9 & \ia{97.3}\,/\,\ib{90.5} & 77.5\,/\,43.9 & \ic{95.5}\,/\,\ic{89.6} & \ib{96.4}\,/\,\ia{91.8} \\
\texttwemoji{2699}~Real-IAD & --\,/\,-- & 68.7\,/\,64.2 & 65.8\,/\,61.4 & \ic{76.7}\,/\,72.5 & 73.8\,/\,70.9 & \ib{80.6}\,/\,\ib{78.4} & --\,/\,-- & 76.3\,/\,\ic{74.2} & \ia{80.8}\,/\,\ia{79.0} \\
\hline
\texttwemoji{1f3e5}~Brain MRI & --\,/\,-- & 69.8\,/\,90.2 & \ic{75.0}\,/\,\ic{92.6} & 69.3\,/\,89.4 & \ia{84.6}\,/\,\ia{95.9} & 71.1\,/\,90.7 & --\,/\,-- & \ib{80.4}\,/\,\ib{94.7} & 74.0\,/\,91.1 \\
\texttwemoji{1f3e5}~Br35H & 95.7\,/\,95.7 & \ib{97.3}\,/\,\ic{96.1} & 89.4\,/\,91.0 & 91.6\,/\,88.0 & \ia{97.9}\,/\,\ia{97.6} & \ic{97.1}\,/\,\ib{97.4} & 80.5\,/\,82.2 & 96.1\,/\,94.6 & 89.5\,/\,83.8 \\
\texttwemoji{1f3e5}~Retina OCT & 82.7\,/\,-- & 63.5\,/\,86.4 & 79.5\,/\,93.5 & \ia{92.3}\,/\,\ia{97.3} & \ic{86.8}\,/\,\ic{95.3} & 84.2\,/\,94.7 & 42.5\,/\,-- & 79.3\,/\,92.0 & \ib{88.1}\,/\,\ib{95.9} \\
\hline
\textbf{Average} & 86.0\,/\,84.8 & 83.5\,/\,86.0 & 83.1\,/\,83.6 & \ic{89.1}\,/\,89.6 & \ib{89.2}\,/\,\ib{90.4} & 88.5\,/\,\ia{90.8} & 69.2\,/\,70.3 & 88.4\,/\,\ic{90.2} & \ia{89.4}\,/\,\ic{90.2} \\
\hline
\end{tabular}%
}
\par\vspace{2pt}
{\scriptsize\raggedright
$^{\dagger}$ Online inference using unlabeled test-stream observations.
$^{\ddagger}$ Feature-label memory bank built from a separate labeled auxiliary dataset.\par}
\vspace{-4mm}
\end{table}

Tables~\ref{tab:pixel} and~\ref{tab:image} report the performance of 0-CLIP
under offline and online$^{\dagger}$ inference settings. Pixel AUPR and F1-max
are reported in Appendix Table~\ref{tab:aupr_f1}.

\textbf{Competitive performance without auxiliary training.}
Without any auxiliary training data, 0-CLIP$^{\dagger}$ performs comparably to the
strongest training-based methods and obtains the highest average on three of the
four metrics. Against RareCLIP$^{\dagger}$, which shares its rarity branch but
trains its text branch on labeled auxiliary data, our training-free operator
slightly improves all four averages. Qualitative comparisons in Appendix
Figure~\ref{fig:qualitative} and Appendix~\ref{app:qualitative_gallery} show that
0-CLIP responds to the annotated defects, while the online
variant further suppresses spurious responses on normal backgrounds.
These results suggest that competitive ZSAD does not necessarily
require thousands of labeled anomaly samples.

\textbf{The offline operator alone is competitive.}
In the offline setting, 0-CLIP
outperforms established training-based detectors such as AnomalyCLIP and AA-CLIP
across all four average metrics. The gap to FB-CLIP is less than one
percentage point on each metric.
Among training-free methods (Appendix
Table~\ref{tab:training_free}), offline 0-CLIP leads WinCLIP, CLIP-AD
and MRAD-TF on all four average metrics.

\subsection{Method Ablations}
\label{sec:ablation}

\providecommand{\gs}[1]{\cellcolor{black!#1}}

\newsavebox{\ablOperatorBox}
\newsavebox{\ablWeightBox}
\newsavebox{\ablRecoveryBox}
\newsavebox{\ablLeftBox}
\newlength{\ablPanelGap}

\begin{table}[t]
\centering
\setlength{\parskip}{0pt}
\captionsetup[subtable]{skip=3pt}
\caption{\textbf{Ablation studies}.
(a) adds construction steps.
(b) compares weights $\sigma_k$, $1$, and $1/\sigma_k$
for fixed retained directions.
(c) compares recovery objectives; random recovery is count-matched to separation (MVTec / VisA).
Results use seed 0 in (a,b) and means over seeds 0--4 in (c).}
\label{tab:projection_ablations}
\renewcommand{\arraystretch}{1.30}
\sbox{\ablOperatorBox}{\begin{minipage}[t]{0.505\textwidth}
\begin{subtable}[t]{\linewidth}
\centering
\caption{\textbf{Operator construction}}
\label{tab:operator_construction}
\setlength{\tabcolsep}{2pt}
\scriptsize
\resizebox{\linewidth}{!}{%
\begin{tabular}{@{}llrrrr@{}}
\toprule
Data & Operator & P-AUROC & PRO & I-AUROC & I-AP \\
\midrule
\multirow{4}{*}{MVTec}
& CLIP projector & 14.35 & 1.22 & 90.52 & 95.73 \\
& \gs{6}Flipped polarity & \gs{6}85.65 & \gs{6}84.22 & \gs{6}92.66 & \gs{6}96.74 \\
& \gs{13}\quad+ principal block & \gs{13}92.48 & \gs{13}82.94 & \gs{13}94.07 & \gs{13}97.19 \\
& \gs{20}\quad+ recovered dir. & \gs{20}\textbf{95.16} & \gs{20}\textbf{87.78} & \gs{20}\textbf{94.59} & \gs{20}\textbf{97.22} \\
\midrule
\multirow{4}{*}{VisA}
& CLIP projector & 15.94 & 2.02 & 79.57 & 83.51 \\
& \gs{6}Flipped polarity & \gs{6}84.06 & \gs{6}79.25 & \gs{6}84.24 & \gs{6}86.67 \\
& \gs{13}\quad+ principal block & \gs{13}91.13 & \gs{13}81.02 & \gs{13}84.09 & \gs{13}86.27 \\
& \gs{20}\quad+ recovered dir. & \gs{20}\textbf{95.43} & \gs{20}\textbf{86.17} & \gs{20}\textbf{85.30} & \gs{20}\textbf{87.06} \\
\bottomrule
\end{tabular}%
}
\end{subtable}
\end{minipage}}%
\sbox{\ablWeightBox}{\begin{minipage}[t]{0.505\textwidth}%
\begin{subtable}[t]{\linewidth}
\centering
\caption{\textbf{Inverse singular-value reweighting}}
\label{tab:whitening}
\setlength{\tabcolsep}{3pt}
\renewcommand{\arraystretch}{1.0}
\scriptsize
\resizebox{\linewidth}{!}{%
\begin{tabular}{@{}lcccc@{}}
\toprule
Weight & P-AUROC & PRO & I-AUROC & I-AP \\
\midrule
$\sigma_k$ & 93.98\,/\,91.73 & 84.90\,/\,81.95 & 94.33\,/\,84.56 & 96.93\,/\,86.64 \\
$1$ & 94.80\,/\,93.92 & 87.13\,/\,84.37 & 94.50\,/\,84.67 & 97.17\,/\,86.75 \\
$1/\sigma_k$ & \textbf{95.16}\,/\,\textbf{95.43} & \textbf{87.78}\,/\,\textbf{86.17} & \textbf{94.59}\,/\,\textbf{85.30} & \textbf{97.22}\,/\,\textbf{87.06} \\
\bottomrule
\end{tabular}%
}
\end{subtable}
\end{minipage}}%
\sbox{\ablRecoveryBox}{\begin{minipage}[t]{0.475\textwidth}
\begin{subtable}[t]{\linewidth}
\centering
\caption{\textbf{Direction-recovery objective}}
\label{tab:selection_objective}
\setlength{\tabcolsep}{2pt}
\scriptsize
\resizebox{\linewidth}{!}{%
\begin{tabular}{@{}llrrrr@{}}
\toprule
Data & Objective & P-AUROC & PRO & I-AUROC & I-AP \\
\midrule
\multirow{7}{*}{MVTec}
& \textbf{Separation} & \textbf{94.91} & \textbf{87.30} & \textbf{94.44} & 97.35 \\
& Abnormal pull & 94.63 & 86.80 & 94.42 & \textbf{97.38} \\
& Normal push & 93.42 & 85.35 & 94.40 & 97.35 \\
& Cosine prox. & 94.46 & 86.49 & 94.29 & 97.33 \\
& Euclid. prox. & 94.64 & 86.81 & 94.33 & 97.31 \\
& Low entropy & 93.30 & 85.28 & 94.21 & 97.32 \\
& Random & 93.68 & 85.46 & 94.23 & 97.26 \\
\midrule
\multirow{7}{*}{VisA}
& \textbf{Separation} & \textbf{95.32} & \textbf{86.16} & \textbf{85.29} & \textbf{86.98} \\
& Abnormal pull & 94.39 & 85.18 & 84.99 & 86.79 \\
& Normal push & 91.44 & 81.91 & 84.62 & 86.63 \\
& Cosine prox. & 93.82 & 84.74 & 84.86 & 86.68 \\
& Euclid. prox. & 92.85 & 83.97 & 84.89 & 86.69 \\
& Low entropy & 81.43 & 73.57 & 83.75 & 86.09 \\
& Random & 93.07 & 83.40 & 84.68 & 86.57 \\
\bottomrule
\end{tabular}%
}
\end{subtable}
\end{minipage}}%
\setlength{\ablPanelGap}{\dimexpr\ht\ablRecoveryBox+\dp\ablRecoveryBox
  -\ht\ablOperatorBox-\dp\ablOperatorBox
  -\ht\ablWeightBox-\dp\ablWeightBox\relax}
\sbox{\ablLeftBox}{\vtop{\offinterlineskip
  \hbox{\usebox{\ablOperatorBox}}%
  \vskip\ablPanelGap
  \hbox{\usebox{\ablWeightBox}}}}%
\noindent
\usebox{\ablLeftBox}\hfill\usebox{\ablRecoveryBox}
\end{table}

\textbf{Operator construction.}
Table~\ref{tab:operator_construction} shows that flipping the polarity
(Sec.~\ref{sec:negate}) yields the largest gain, while retaining the principal
directions (Sec.~\ref{sec:denoise}) and recovering lower-energy directions
(Sec.~\ref{sec:recover}) each provide substantial further improvements.

\textbf{Inverse singular-value reweighting.}
Table~\ref{tab:whitening} fixes the retained directions and varies only their
weights. On both datasets, every metric improves monotonically from CLIP's
original gains $\sigma_k$ to equal weights and then to the inverse weights
$1/\sigma_k$ of Sec.~\ref{sec:denoise}. Equalizing the gains removes the dominance
of high-gain retrieval components, and inverting them lets retained lower-energy
directions contribute even more to anomaly discrimination. Appendix
Table~\ref{tab:directions} confirms that the leading directions with the largest
$\sigma_k$ are below chance on average when used alone. Thus, selecting useful
directions and adjusting their relative influence are both important.

\textbf{Direction-recovery objective.}
Table~\ref{tab:selection_objective} shows that the separation criterion
(Sec.~\ref{sec:recover}) delivers the strongest overall performance relative to
other criteria.
This supports using the difference between
cosine similarities to the abnormal and normal text prototypes, consistent
with the anomaly score. Dropping the sign and merely pulling patches towards
the text prototypes (cosine and Euclidean proximity) recovers part of the gain
but no alternative is consistent across both datasets. Random recovery already
improves localization over the
principal block, supporting a benefit from restored spectral capacity;
separation improves further at the same recovery count through direction selection.
Appendix~\ref{app:recovery_objectives} defines the alternative criteria, and
Appendix~\ref{app:calib_image} compares normal and anomalous calibration
images.

\Needspace{15\baselineskip}
\begin{wrapfigure}[13]{r}{0.485\textwidth}
\centering
\includegraphics[width=\linewidth]{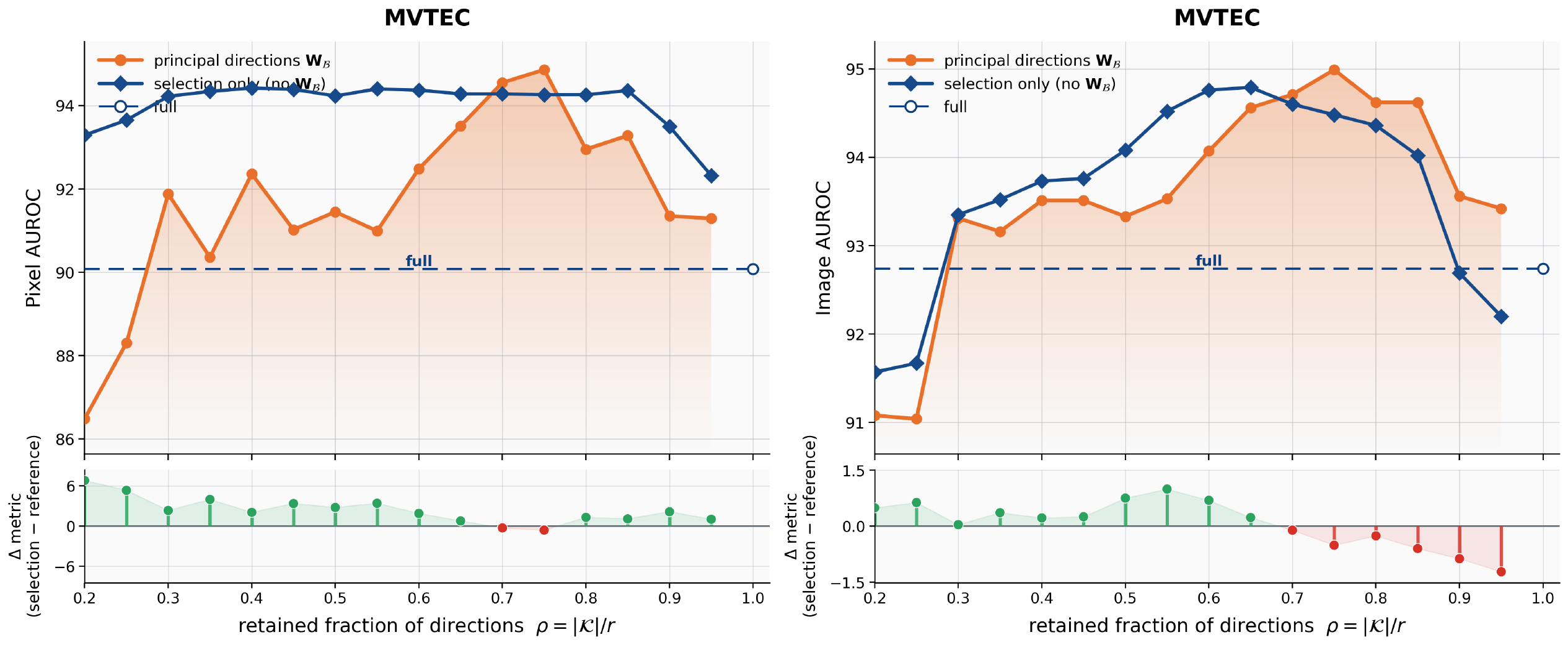}
\captionsetup{skip=4pt,justification=raggedright}
\caption{\textbf{Recovery on MVTec-AD.}
Orange: principal block (Sec.~\ref{sec:denoise}). Blue: recovery from the
leading direction alone (Sec.~\ref{sec:recover}). Lower panels show the
difference. Recovery is strong at small $\rho$ but saturates early.}
\label{fig:need_denoise}
\end{wrapfigure}
\textbf{Recovery without the principal block.}\\
Figure~\ref{fig:need_denoise} shows that recovery using the separation criterion
(Sec.~\ref{sec:recover}) from the leading direction alone yields strong initial
results but saturates early. Starting from the principal block
(Sec.~\ref{sec:denoise}) instead enables recovery to reach higher performance
(Figure~\ref{fig:step3}). The two mechanisms are therefore complementary:
the principal block provides a compact, rebalanced reference operator, while
recovery adds selected directions beyond the principal block.
Direction recovery benefits from this structured starting point and does not
replace it.

\subsection{Parameter Sensitivity}
\label{sec:parameter_sensitivity}

\textbf{Retention and recovery ratios.}
Figure~\ref{fig:step3} shows that recovering lower-energy directions
(Sec.~\ref{sec:recover}) from the candidate window controlled by $\rho_e$ improves
on the principal block (Sec.~\ref{sec:denoise}) at all three initial retention
ratios $\rho_r$, indicating that singular-value ordering alone does not capture the
usefulness of a direction for anomaly detection.
Appendix~\ref{app:parameter_sweep} details the sweep setup.

\subsection{Dependence on Auxiliary Training Data}
\label{sec:auxiliary_data}

\begin{figure}[htbp]
\centering
\includegraphics[width=\textwidth]{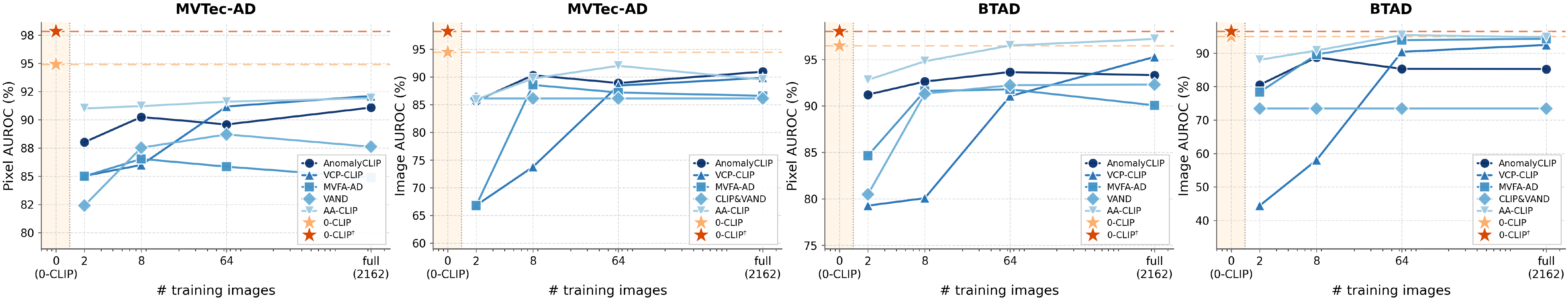}%
\captionsetup{skip=4pt}
\caption{\textbf{Training-free 0-CLIP versus training-based methods.}
Image- and pixel-level AUROC on MVTec-AD and BTAD as the auxiliary training set
grows from 2 labeled images to the full set of 2162. Stars and dashed lines mark
0-CLIP, which uses none.}
\label{fig:training_free_comparison}
\end{figure}

\textbf{Auxiliary training data scale.}
Figure~\ref{fig:training_free_comparison} plots detection performance on MVTec-AD
and BTAD as a function of the auxiliary training set size for leading CLIP detectors
\citep{chen2023aprilgan,zhou2024anomalyclip,qu2024vcp,huang2024adapting,ma2025aaclip}.
While training-based methods rely on hundreds or thousands of annotated images to
saturate, 0-CLIP matches or surpasses their fully-trained counterparts without
using any training data.

\textbf{Sensitivity to the training source.}
For FB-CLIP and MRAD-CLIP, switching between MVTec-AD- and VisA-trained checkpoints
causes marked performance swings across target datasets (Table~\ref{tab:source_pairs},
Appendix~\ref{app:training_source}), with neither source consistently superior.
This indicates that auxiliary-trained detectors can inherit source-domain
biases, which 0-CLIP avoids because it uses no source data.

\section{Discussion}
\label{Discussion}

By deriving anomaly operators directly from frozen CLIP and the first unlabeled
test image, 0-CLIP avoids both auxiliary data collection and source checkpoint
selection (Section~\ref{sec:auxiliary_data}). Its competitive performance with
auxiliary-trained detectors suggests that frozen CLIP already encodes substantial
dense anomaly discriminability, without requiring auxiliary supervision. The
construction also carries over to SigLIP~\citep{bai2024siglip}, which lacks a
dedicated visual projector, when the token-to-embedding map of its
attention-pooling head serves as $\proj$ (Appendix~\ref{app:siglip}), but not
to AdaCLIP's trained patch heads
(Appendix Table~\ref{tab:adaclip}).

To prioritize practical deployment, we maintain a single, fixed configuration
($\rho_r=0.6$, $\rho_e=0.1$) across all datasets, classes, and random seeds.
Developing fully unsupervised,
sample-adaptive mechanisms to dynamically calibrate these ratios, as well as designing
more defect-specific criteria for recovering lower-energy directions in
\eqref{eq:greedy}, are promising directions for future research.

Our online variant uses RareCLIP's rarity branch~\citep{he2025rareclip}
unmodified. Its per-image runtime is about 1.2 times the offline runtime, with
near-offline peak GPU memory. While effective overall, image-level performance
declines on MPDD, Brain MRI, and Br35H. The analysis in
Appendix~\ref{app:online_declines} calls for streaming references
that stay reliable when normal appearance varies more than defects.

\section{Conclusion}
\label{Conclusion}

In this paper, we investigate dense anomaly discriminability in CLIP's frozen
visual projector and find that it already contains useful anomaly structure,
but its patch-level scores tend to rank normal and anomalous regions in the
wrong order. Building on this finding, we propose \textbf{0-CLIP}, a training-free
method for ZSAD. It constructs
layer-specific patch-to-text operators through polarity reversal,
inverse-weighted principal-direction selection, and selective recovery of
lower-energy directions guided by the first unlabeled test image of each
class. Experiments across 15 industrial and medical benchmarks demonstrate
performance competitive with auxiliary-trained methods. Ablation studies
validate the effectiveness of each component. These results highlight
the anomaly information already present in CLIP's frozen projector and establish
0-CLIP as a practical alternative that requires neither auxiliary anomaly
annotations nor source-specific checkpoint selection.

\section*{AI use statement}
We used generative AI tools to assist with implementing a small portion of our methods, to create the code for data visualization, to assist with translation, and to draft and edit parts of the manuscript for readability. We did not use generative AI tools for designing or providing feedback on research methodology or experiments, developing theoretical models or conceptual frameworks, formulating mathematical claims, cleaning or reformatting datasets, supporting qualitative or thematic data analysis, proposing or refining hypotheses, or interpreting results. Generating synthetic datasets, providing critical ingredients for proving mathematical claims and assisting in the writing of proofs are not applicable to this work, and we did not use generative AI tools for any of these purposes. We have carefully reviewed all LLM-generated content: all LLM-assisted text was examined and revised in detail by the authors, and all LLM-assisted code was manually inspected and tested for correctness. We take full responsibility for the final content of this work, including all text, claims, and artifacts produced with the aid of generative AI.

\section*{Reproducibility Statement}
Algorithm~\ref{alg:0clip} describes calibration and offline scoring.
Appendices~\ref{app:implementation_details}, \ref{app:baselines}, and
\ref{app:std_tables} give implementation details, baseline protocols, and
results across seeds.

\bibliography{main}

\appendix

\section{Implementation Details}
\label{app:implementation_details}

This appendix collects the settings of the inference procedure summarized in
Section~\ref{sec:pipeline}.

\textbf{Backbone and visual projector.}
We load the original OpenAI CLIP weights for \texttt{ViT-L/14-336} through
OpenCLIP and keep the backbone frozen. We use its visual projector as
$\proj$.\footnote{In OpenCLIP, this map is the transpose of
the stored \texttt{visual.proj} matrix.} Each $518\times518$ input produces a
$37\times37$ grid of 1,369 patches. We extract features from layers
$\{12,16,20,24\}$ and average their anomaly probabilities uniformly. For each
layer, we retain the leading $\rho_r=0.6$ fraction of singular directions and
examine the next $\rho_e=0.1$ fraction using the class-specific
separation criterion in \eqref{eq:greedy}. From the calibration image
of each class, which is the first image of its test stream and is also scored
like any other test image, we use six views (the original image,
horizontal and vertical flips, and rotations by 90$^\circ$, 180$^\circ$, and
270$^\circ$) and pool their patches when evaluating $\mathrm{Sep}$, which makes
component selection less sensitive to a single view. Augmentation is used only
for this one-image calibration, and the constructed weights are frozen
thereafter.

\textbf{Text prototypes.}
For $\tn,\ta$ we reuse the prompt ensemble of RareCLIP~\citep{he2025rareclip}
unchanged: the templates of April-GAN~\citep{chen2023aprilgan} with the class
name replaced by the generic terms \texttt{object} and \texttt{texture}. No prompt is
learned or tuned.

\textbf{Patch scores.}
For scoring, each patch token is blended with the mean of its $3\times3$
neighbourhood (weights 0.6 and 0.4) before projection to suppress isolated noisy
patches.
Following \eqref{eq:patch-cosine}, the
projected tokens are $\ell_2$-normalized
before their cosine similarities to $\tn$ and $\ta$ are computed. The class token
is excluded, the softmax uses a logit scale of 20 (i.e.\ $\tau=1/20$), and the
per-layer probabilities are averaged with uniform weights to give $s_i$.

\textbf{Pixel map and image score.}
The anomaly map $\bm{A}$ in Section~\ref{sec:pipeline} is obtained by reshaping
$\{s_i\}$ to the patch grid, followed by bilinear upsampling and Gaussian smoothing
with standard deviation $4$ and kernel size 25. For the image score in
\eqref{eq:imagescore}, we set $\lambda=1/2$ and $k=100$, the top-$k$ is taken
over pixels of the upsampled map. Evaluation follows the official code of
RareCLIP~\citep{he2025rareclip}, which resizes predicted maps and ground-truth
masks to $256\times256$. PRO is computed as in
AnomalyCLIP~\citep{zhou2024anomalyclip} and April-GAN~\citep{chen2023aprilgan}.

\textbf{Online variant.}
We use the rarity branch of RareCLIP~\citep{he2025rareclip} with its default
settings and no normal reference images ($k=0$). We replace the patch map
from its trained text branch with $s_i$ and retain its map refinement,
patch- and image-level rarity estimates, score fusion, and image re-scoring.
The fused score $\tilde{s}_i$ replaces $s_i$ in both $\bm{A}$ and the image
score. The first image receives only the text score. The weight on rarity
increases over the next few images as the reference memory fills.

After scoring each image, all its patch features enter the update. Each
layer and scale has a fixed-capacity bank. When the bank overflows,
RareCLIP's Sequential Coreset Sampling retains the features least similar
to earlier entries. Patch-to-image similarities and image-level references
are kept for a fixed number of recent images. Offline inference stores no
references and uses $\tilde{s}_i=s_i$.

\textbf{Per-class reset.}
We reset the references, cumulative text map, stream position, and
$\{\W^{(\ell)}\}$ before each class. A seeded shuffle determines the order
within each class. The first image is used for calibration without reading
its label and is included in the evaluation.

\subsection{Direction-Recovery Objectives}
\label{app:recovery_objectives}

Table~\ref{tab:selection_objective} keeps the acceptance rule of
\eqref{eq:greedy} and changes only the quantity it maximizes. For one layer, write
$c^{(\mathrm{n})}_i=\cossim{\W\bm{x}_i}{\tn}$ and
$c^{(\mathrm{a})}_i=\cossim{\W\bm{x}_i}{\ta}$ for the two prototype cosines of a
calibration patch. Their margin $m_i$ and the single-layer anomaly probability
$p_i$ in \eqref{eq:patch-cosine} satisfy
\begin{equation}
m_i \;=\; c^{(\mathrm{a})}_i-c^{(\mathrm{n})}_i,
\qquad
p_i \;=\; \frac{1}{1+\exp(-m_i/\tau)}.
\label{eq:patch-margin}
\end{equation}
For $\tau>0$, the anomaly probability increases monotonically with this margin.
Separation in \eqref{eq:prototype-separation},
$\mathrm{Sep}=\frac{1}{N_{\rm cal}}\sum_i m_i$, therefore selects directions using the
same normal--abnormal prototype contrast that determines the anomaly score. The
five alternatives below replace that contrast with something weaker. None of
them reads a classification or a segmentation label. Because every criterion,
separation included, averages over unlabeled calibration patches, none of them
can single out directions that respond specifically to defects. The comparison
therefore asks which label-free proxy is most useful for recovery, not which one
identifies defect-sensitive directions.

Abnormal pull and normal push keep one of the two similarities and drop the
other,
\begin{equation}
\mathrm{Pull}=\frac{1}{N_{\rm cal}}\sum_i c^{(\mathrm{a})}_i,
\qquad
\mathrm{Push}=\frac{1}{N_{\rm cal}}\sum_i\big(1-c^{(\mathrm{n})}_i\big).
\label{eq:recovery-level}
\end{equation}
The first rewards a direction for moving calibration patches towards $\ta$ and
the second for moving them away from $\tn$, so comparing both with
$\mathrm{Sep}$ asks whether the useful signal is the contrast between the two
prototypes or the response to either one on its own.

Cosine and Euclidean proximity drop the normal--abnormal sign altogether and
reward a direction for placing the calibration patches close to the text
prototypes, regardless of which one denotes normality or abnormality. The first
averages both similarities and the second takes the distance to the nearer
prototype,
\begin{equation}
\mathrm{Prox}_{\cos}
=\frac{1}{2N_{\rm cal}}\sum_i\big(c^{(\mathrm{n})}_i+c^{(\mathrm{a})}_i\big),
\qquad
\mathrm{Prox}_{\mathrm{euc}}
=-\frac{1}{N_{\rm cal}}\sum_i\min_{\bm{t}\in\{\tn,\ta\}}
\big\|\hat{\bm{z}}_i-\hat{\bm{t}}\big\|_2,
\label{eq:recovery-proximity}
\end{equation}
where $\hat{\bm{z}}_i=\W\bm{x}_i/\|\W\bm{x}_i\|_2$ and $\hat{\bm{t}}$ are the
$\ell_2$-normalized patch and prototype. Both accept a direction when the
patches become better grounded in the text subspace, since raising both
similarities by the same amount improves them while leaving the margin $m_i$
unchanged. They therefore ask whether alignment with the text prototypes as a
whole is enough. The two differ in how they weight the patches.
$\mathrm{Prox}_{\cos}$ treats the two prototypes symmetrically, whereas the
concave map
$\|\hat{\bm{z}}_i-\hat{\bm{t}}\|_2=\sqrt{2-2\cossim{\hat{\bm{z}}_i}{\hat{\bm{t}}}}$
and the $\min$ make $\mathrm{Prox}_{\mathrm{euc}}$ follow whichever prototype a
patch is already nearer to.

Low entropy maximizes negative binary entropy,
\begin{equation}
\mathrm{Conf}
=\frac{1}{N_{\rm cal}}\sum_i\left[p_i\log p_i+(1-p_i)\log(1-p_i)\right],
\label{eq:recovery-confidence}
\end{equation}
using the same anomaly probabilities and temperature as
\eqref{eq:patch-margin}. It accepts a direction when the average prediction
entropy decreases, so probabilities near either zero or one are favored over
uncertain predictions near $1/2$ and confident normal and confident abnormal
predictions are rewarded equally. It thus asks whether greater confidence alone
is sufficient.

Random recovery samples the same candidate window uniformly using the run seed
and keeps the number of directions that separation accepts at each layer,
separating the benefit of recovering weak directions at all from the benefit of
choosing which ones. All non-random criteria share the candidate window,
acceptance rule of \eqref{eq:greedy}, calibration image and seed, and differ
only in the quantity being compared.

Separation gives the best localization on both datasets and no alternative
matches it on either. Abnormal pull is the closest competitor overall. The two
unsigned proximity criteria recover part of the gain on MVTec-AD but lose more
of it on VisA, where Euclidean proximity falls below random recovery on P-AUROC.
Normal push and low entropy localize worst, and low entropy is far behind on
VisA, so more confident predictions alone do not give better localization.
Image-level differences between the criteria are small throughout. Unsigned
grounding in the text subspace is therefore a usable but unreliable proxy,
helping where the prototypes already sit close to the patch distribution and
degrading where they do not, whereas the signed contrast transfers across both
datasets.

\section{Baselines and Reproduction Protocol}
\label{app:baselines}

\textbf{Baseline evaluation.}
We use published results when available. For additional evaluations, we use
the authors' implementations, checkpoints, and default settings, except for
WinCLIP~\citep{jeong2023winclip}, where we use a community implementation.
MRAD-CLIP~\citep{mrad2026} ($^{\ddagger}$) retrieves labeled features from
an auxiliary dataset at inference time. RareCLIP~\citep{he2025rareclip}
and online 0-CLIP ($^{\dagger}$) use unlabeled images seen earlier in the stream.

\textbf{Batch zero-shot methods.}
ACR~\citep{li2023acr} and MuSc~\citep{li2024musc,li2025muscv2} process
test images jointly. The main tables compare methods that score each image
as it arrives. For an online variant of MuSc, \citet{he2025rareclip} report
that increasing the memory from 50 to 1000 images raises per-image runtime
from 455\,ms to 4055\,ms and GPU memory usage from 4.7\,GB to 19.9\,GB.

\subsection{Sensitivity to the Auxiliary Training Source}
\label{app:training_source}

\textbf{Setup.}
For targets other than MVTec-AD and VisA, the main tables report FB-CLIP with an
MVTec-AD-trained checkpoint and MRAD with a VisA-trained checkpoint. We swap the
two sources, re-evaluating FB-CLIP with a VisA-trained checkpoint and MRAD with
an MVTec-AD-trained checkpoint, and leave every other component of each method
unchanged. MVTec-AD and VisA are excluded as evaluation targets so that neither
auxiliary source is also a test set. Table~\ref{tab:source_pairs} reports the
reference values (\textsc{Ref}, copied from Tables~\ref{tab:pixel}
and~\ref{tab:image}), the swapped-source values (\textsc{Alt}), and
$\Delta=\textsc{Alt}-\textsc{Ref}$ in percentage points.

\textbf{Results.}
Neither source is uniformly preferable. The sign of $\Delta$ flips across both
targets and metrics for both methods, and the largest shifts reach several
points in either direction. 0-CLIP requires no auxiliary checkpoint selection.

\definecolor{srcup}{HTML}{08519C}
\definecolor{srcdn}{HTML}{A50F15}
\newcommand{\dv}[1]{%
  \ifdim#1pt<0pt
    \cellcolor{srcdn!\fpeval{min(70,round(4*abs(#1)+24*sqrt(abs(#1))))}}%
  \else
    \cellcolor{srcup!\fpeval{min(70,round(4*abs(#1)+24*sqrt(abs(#1))))}}%
  \fi
  $#1$}

\begin{table}[t]
\centering
\caption{\textbf{Auxiliary-source checkpoint comparison} on industrial
(\texttwemoji{2699}) and medical (\texttwemoji{1f3e5}) datasets. Values are
percentages; $\Delta=\textsc{Alt}-\textsc{Ref}$ in percentage points, shaded
\textcolor{srcup}{blue} for a gain and \textcolor{srcdn}{red} for a loss with
intensity increasing in $|\Delta|$. \textsc{Ref}: FB-CLIP trained on MVTec-AD,
MRAD trained on VisA. \textsc{Alt}: FB-CLIP trained on VisA, MRAD trained on
MVTec-AD. ``--'' marks unreported comparisons; Brain MRI is
omitted because its main-table subset cannot be matched unambiguously to the
additional logs.}
\label{tab:source_pairs}
\setlength{\tabcolsep}{3.5pt}
\renewcommand{\arraystretch}{1.15}
\resizebox{\textwidth}{!}{%
\begin{tabular}{ll cc cc | cc cc}
\toprule
& & \multicolumn{2}{c}{P-AUROC} & \multicolumn{2}{c|}{PRO}
& \multicolumn{2}{c}{I-AUROC} & \multicolumn{2}{c}{I-AP} \\
\cmidrule(lr){3-4}\cmidrule(lr){5-6}\cmidrule(lr){7-8}\cmidrule(lr){9-10}
Method & Dataset & Ref\,$\to$\,Alt & $\Delta$ & Ref\,$\to$\,Alt & $\Delta$
& Ref\,$\to$\,Alt & $\Delta$ & Ref\,$\to$\,Alt & $\Delta$ \\
\midrule
FB-CLIP
& \texttwemoji{2699}~BTAD        & 95.8\,$\to$\,96.4 & \dv{+0.6} & 80.0\,$\to$\,77.5 & \dv{-2.5} & 93.2\,$\to$\,95.1 & \dv{+1.9} & 96.4\,$\to$\,97.9 & \dv{+1.5} \\
& \texttwemoji{2699}~MPDD        & 96.9\,$\to$\,97.0 & \dv{+0.1} & 91.1\,$\to$\,88.7 & \dv{-2.4} & 79.1\,$\to$\,75.3 & \dv{-3.8} & 86.2\,$\to$\,82.2 & \dv{-4.0} \\
& \texttwemoji{2699}~DTD-Syn     & 98.3\,$\to$\,97.8 & \dv{-0.5} & 92.6\,$\to$\,91.3 & \dv{-1.3} & 97.9\,$\to$\,95.8 & \dv{-2.1} & 99.1\,$\to$\,98.6 & \dv{-0.5} \\
& \texttwemoji{2699}~SDD         & 90.4\,$\to$\,89.4 & \dv{-1.0} & 64.0\,$\to$\,60.0 & \dv{-4.0} & 80.8\,$\to$\,82.0 & \dv{+1.2} & 72.0\,$\to$\,73.3 & \dv{+1.3} \\
& \texttwemoji{2699}~DAGM        & 97.3\,$\to$\,95.8 & \dv{-1.5} & 94.1\,$\to$\,91.9 & \dv{-2.2} & 99.0\,$\to$\,98.8 & \dv{-0.2} & 96.5\,$\to$\,96.5 & \dv{0.0} \\
& \texttwemoji{2699}~KSDD2       & 99.1\,$\to$\,98.5 & \dv{-0.6} & 97.6\,$\to$\,95.3 & \dv{-2.3} & 97.3\,$\to$\,95.9 & \dv{-1.4} & 90.5\,$\to$\,86.3 & \dv{-4.2} \\
& \texttwemoji{1f3e5}~Liver CT    & 96.9\,$\to$\,97.3 & \dv{+0.4} & 88.2\,$\to$\,85.4 & \dv{-2.8} & -- & -- & -- & -- \\
& \texttwemoji{1f3e5}~Retina RESC & 94.8\,$\to$\,95.2 & \dv{+0.4} & 76.9\,$\to$\,79.8 & \dv{+2.9} & -- & -- & -- & -- \\
& \texttwemoji{1f3e5}~TN3K        & 79.0\,$\to$\,75.0 & \dv{-4.0} & 46.8\,$\to$\,37.9 & \dv{-8.9} & -- & -- & -- & -- \\
& \texttwemoji{1f3e5}~Br35H       & -- & -- & -- & -- & 97.1\,$\to$\,96.2 & \dv{-0.9} & 97.4\,$\to$\,96.6 & \dv{-0.8} \\
& \texttwemoji{1f3e5}~Retina OCT  & -- & -- & -- & -- & 84.2\,$\to$\,86.1 & \dv{+1.9} & 94.7\,$\to$\,95.1 & \dv{+0.4} \\
\midrule
MRAD
& \texttwemoji{2699}~BTAD        & 95.4\,$\to$\,95.4 & \dv{0.0} & 72.8\,$\to$\,72.9 & \dv{+0.1} & 92.8\,$\to$\,92.2 & \dv{-0.6} & 94.2\,$\to$\,94.4 & \dv{+0.2} \\
& \texttwemoji{2699}~MPDD        & 97.9\,$\to$\,97.8 & \dv{-0.1} & 90.6\,$\to$\,90.1 & \dv{-0.5} & 81.8\,$\to$\,81.5 & \dv{-0.3} & 83.4\,$\to$\,83.0 & \dv{-0.4} \\
& \texttwemoji{2699}~DTD-Syn     & 98.1\,$\to$\,98.4 & \dv{+0.3} & 89.8\,$\to$\,89.7 & \dv{-0.1} & 96.0\,$\to$\,95.9 & \dv{-0.1} & 98.4\,$\to$\,98.6 & \dv{+0.2} \\
& \texttwemoji{2699}~SDD         & 93.0\,$\to$\,93.1 & \dv{+0.1} & 72.0\,$\to$\,72.2 & \dv{+0.2} & 83.9\,$\to$\,82.6 & \dv{-1.3} & 76.2\,$\to$\,72.7 & \dv{-3.5} \\
& \texttwemoji{2699}~DAGM        & 97.4\,$\to$\,97.7 & \dv{+0.3} & 90.3\,$\to$\,91.4 & \dv{+1.1} & 98.4\,$\to$\,98.2 & \dv{-0.2} & 98.6\,$\to$\,93.7 & \dv{-4.9} \\
& \texttwemoji{2699}~KSDD2       & 98.9\,$\to$\,98.9 & \dv{0.0} & 95.6\,$\to$\,95.6 & \dv{0.0} & 95.1\,$\to$\,93.0 & \dv{-2.1} & 88.9\,$\to$\,86.3 & \dv{-2.6} \\
& \texttwemoji{1f3e5}~Liver CT    & 96.2\,$\to$\,96.5 & \dv{+0.3} & 83.6\,$\to$\,83.4 & \dv{-0.2} & -- & -- & -- & -- \\
& \texttwemoji{1f3e5}~Retina RESC & 93.5\,$\to$\,93.3 & \dv{-0.2} & 73.9\,$\to$\,73.1 & \dv{-0.8} & -- & -- & -- & -- \\
& \texttwemoji{1f3e5}~TN3K        & 78.0\,$\to$\,82.6 & \dv{+4.6} & 49.6\,$\to$\,56.4 & \dv{+6.8} & -- & -- & -- & -- \\
& \texttwemoji{1f3e5}~Br35H       & -- & -- & -- & -- & 97.9\,$\to$\,97.9 & \dv{0.0} & 97.6\,$\to$\,97.7 & \dv{+0.1} \\
& \texttwemoji{1f3e5}~Retina OCT  & -- & -- & -- & -- & 86.8\,$\to$\,83.8 & \dv{-3.0} & 95.3\,$\to$\,94.2 & \dv{-1.1} \\
\bottomrule
\end{tabular}%
}
\end{table}

\section{Diagnostic Figure Protocols}
\label{app:figure_protocols}

Figures~\ref{fig:step1}--\ref{fig:need_denoise} use the text branch alone.
We pool the ground-truth mask onto the $37\times37$ grid and label a patch
as abnormal if it contains any abnormal pixel.

\textbf{Patch-feature embeddings (Figures~\ref{fig:step1}
and~\ref{fig:layers_mvtec}--\ref{fig:classes_visa}).}
Panels show a two-dimensional t-SNE embedding of the $\ell_2$-normalized
projected patch features, pooled over the classes of one dataset
(Figure~\ref{fig:step1}: MVTec-AD, deepest of the four layers) and subsampled
for legibility. Each operator is embedded independently, so the two
panels do not share a coordinate frame and only the relation of the patch cloud
to the text anchor is comparable between them, not the absolute positions. The
anchor is embedded jointly with the patches it is compared against. For the
pooled views we average the per-class abnormal prototypes and renormalize, which
yields one representative anchor.

\textbf{Score-margin diagnostics (Figure~\ref{fig:step2}).}
The upper row shows one automatically selected VisA example, chosen to have a
small defect and a large localization gain of $\W_{\mathcal{B}}$ over
$\W_{\mathrm{flip}}$. The maps are smoothed as in Section~\ref{sec:pipeline} and
then contrast-normalized per map. The lower row plots two margins against $\rho_r$ in
steps of $0.05$, as class averages with individual classes drawn faintly behind.
The dashed line is the $\rho_r=1$ end of the same curve, i.e.\ the untruncated
operator. Both panels use ground-truth labels. The right panel shows the mean patch
score $s_i$ on abnormal patches minus the mean on normal ones. The left panel
shows the analogous difference between anomalous and normal images. For this
diagnostic, the image score is the mean of the highest-scoring patches without
the global-token term of \eqref{eq:imagescore}.

\subsection{Retention and Recovery Sweeps}
\label{app:parameter_sweep}

Figure~\ref{fig:step3} reports offline class averages on VisA. The horizontal
axis gives the fraction of retained directions $\rho=|\mathcal{K}|/r$.
The orange curve uses only the principal block ($\rho=\rho_r$). Each blue
curve fixes $\rho_r$ at $0.4$, $0.6$, or $0.8$ and varies the recovery
window $\rho_e$. We plot each point at the fraction actually retained.
At $\rho=1$, the full operator is $-(\proj^{\dagger})^{\!\top}$.
Figure~\ref{fig:need_denoise} uses the same protocol on MVTec-AD and also
tests recovery from the leading direction alone.

Recovery improves on the initial principal block at all three retention
ratios. At high retention, P-AUROC plateaus while PRO and the image-level
metrics decline.

\section{Polarity Reversal}
\label{app:patch_feature_visualizations}

\begin{figure}[t]
\centering
\includegraphics[width=\textwidth]{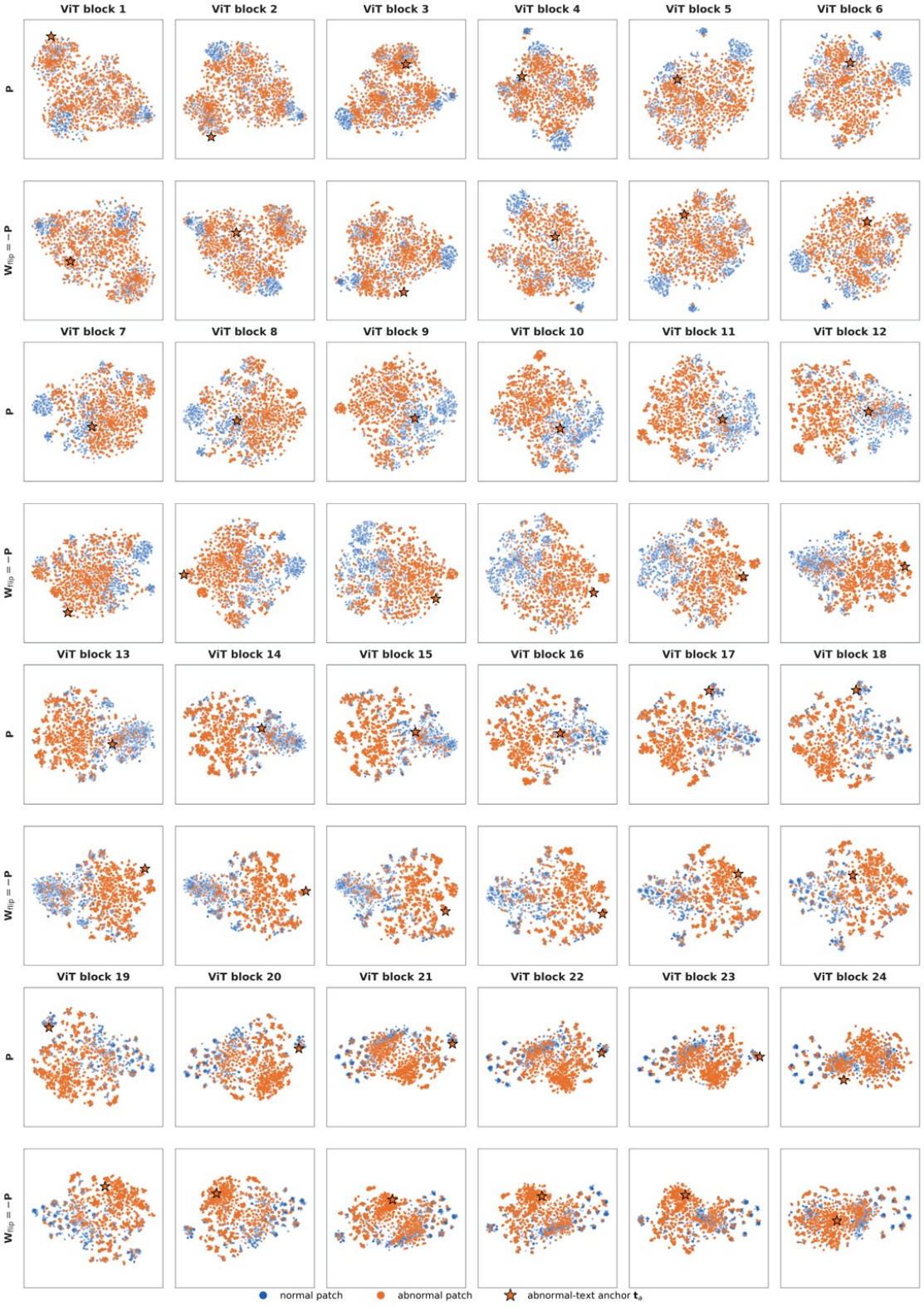}
\caption{\textbf{All-layer patch features on MVTec-AD.}
Panels cover ViT layers 1--24, with each pair of rows using $\proj$ and
$-\proj$. Blue and orange points are normal and abnormal patches, and the star
is $\ta$.}
\label{fig:layers_mvtec}
\end{figure}

\begin{figure}[t]
\centering
\includegraphics[width=\textwidth]{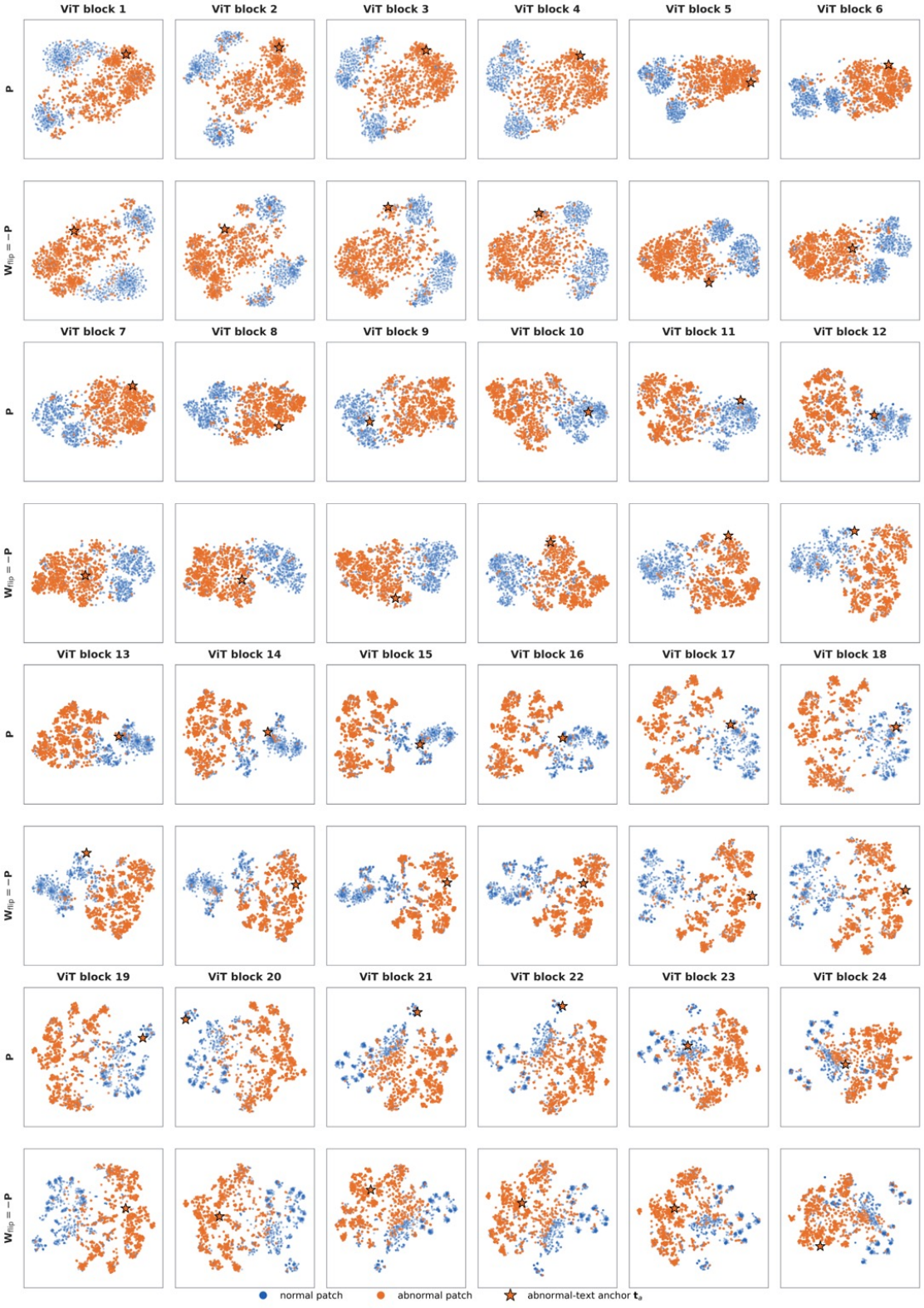}
\caption{\textbf{All-layer patch features on VisA.}
Setup as in Figure~\ref{fig:layers_mvtec}.}
\label{fig:layers_visa}
\end{figure}

\begin{figure}[p]
\centering
\includegraphics[width=\textwidth,height=0.84\textheight,keepaspectratio]{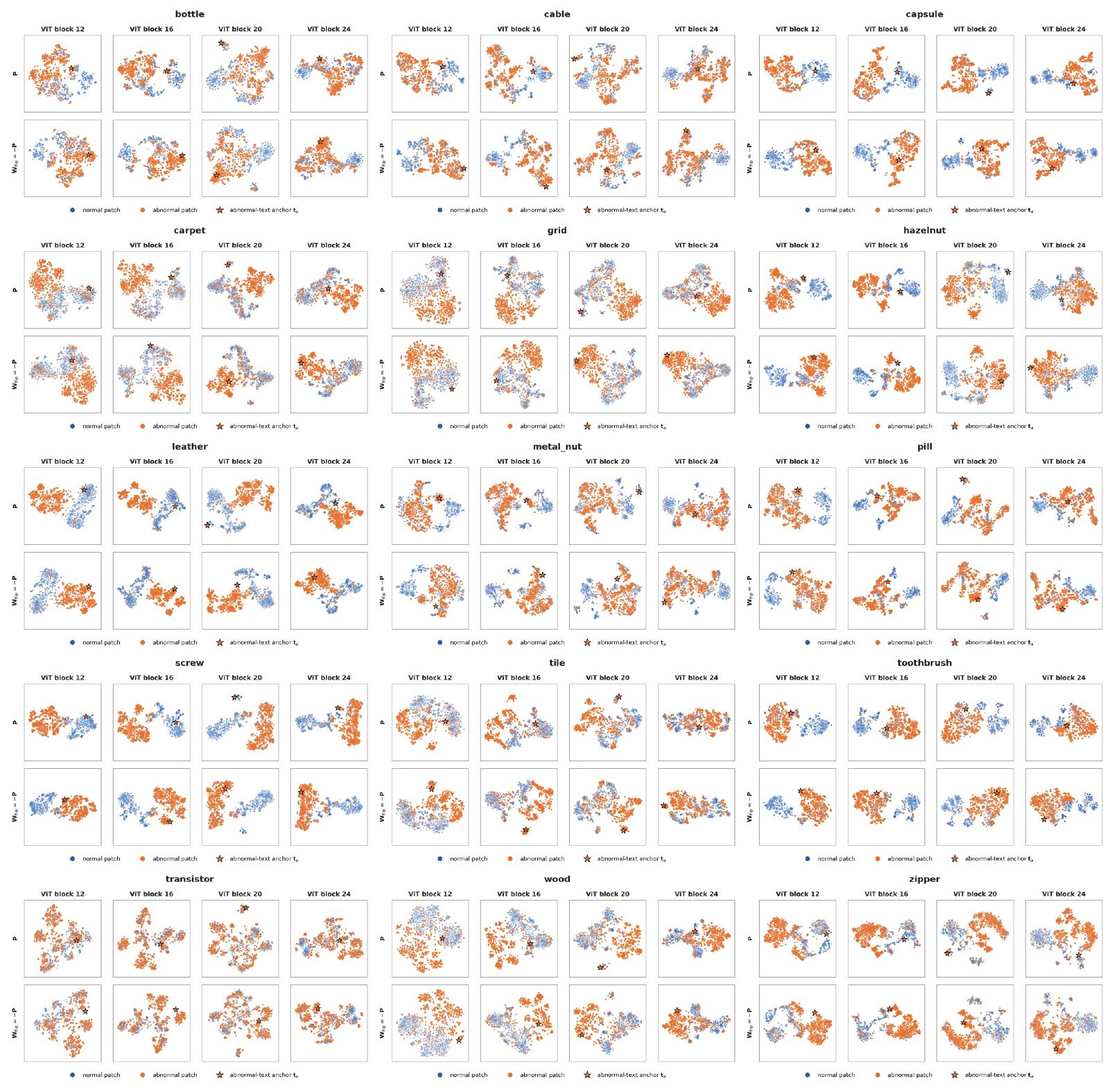}
\caption{\textbf{All-class patch features on MVTec-AD.}
Each class shows layers 12, 16, 20 and 24, with colors and symbols as in
Figure~\ref{fig:layers_mvtec}. The reversal repeats across all 15
object and texture classes.}
\label{fig:classes_mvtec}
\end{figure}

\begin{figure}[p]
\centering
\includegraphics[width=\textwidth,height=0.84\textheight,keepaspectratio]{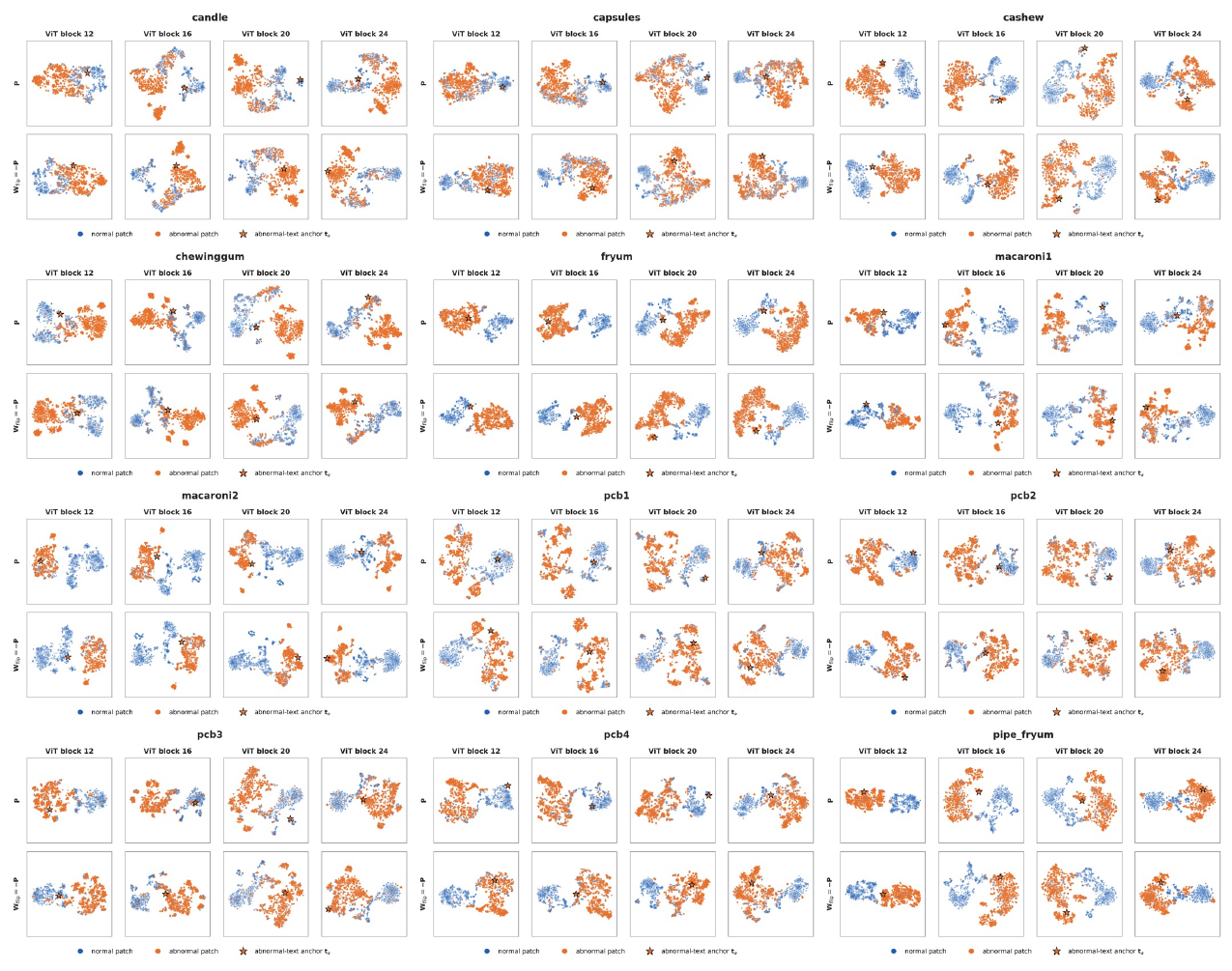}
\caption{\textbf{All-class patch features on VisA.}
Panels as in Figure~\ref{fig:classes_mvtec}, with the reversal repeating across
all 12 object classes.}
\label{fig:classes_visa}
\end{figure}

Figures~\ref{fig:layers_mvtec}--\ref{fig:classes_visa} visualize the projector's
polarity reversal across layers and classes on MVTec-AD and VisA, following the
embedding protocol of Appendix~\ref{app:figure_protocols}.
The all-layer views cover all 24 layers, while the per-class views show the four
layers used by 0-CLIP. The amount of normal--abnormal overlap varies across
classes and depths. Negation changes the patches' relation to the fixed text
anchor but does not remove this overlap. This supports polarity correction as
a starting point, with the further gains from spectral construction quantified
in Table~\ref{tab:operator_construction}.

\clearpage

\clearpage

\clearpage

Table~\ref{tab:polarity_margin} quantifies this reversal: under $\proj$,
anomalous patches have a lower mean margin $m_i$ of \eqref{eq:patch-margin} than
normal ones at all four layers when averaged over the 13 datasets.

\begin{table}[h]
\centering
\caption{\textbf{Mean margin $m_i$ under $\proj$} over the 13 datasets with
pixel masks.}
\label{tab:polarity_margin}
\small
\begin{tabular}{lcccc}
\toprule
Patches & Layer 12 & Layer 16 & Layer 20 & Layer 24 \\
\midrule
Normal & $-0.005$ & $-0.004$ & $-0.010$ & $-0.003$ \\
Anomalous & $-0.012$ & $-0.018$ & $-0.027$ & $-0.008$ \\
\bottomrule
\end{tabular}
\end{table}

\section{Additional Experimental Results}
\label{sec:appendix_additional_results}

\subsection{Comparison with Training-Free Methods}
\label{app:training_free}

In Table~\ref{tab:training_free}, WinCLIP and MRAD-TF results are taken directly
from Table~1 of \citet{mrad2026}. 0-CLIP
results are from
Tables~\ref{tab:pixel} and~\ref{tab:image}. For CLIP-AD~\citep{chen2023clipad},
we use its training-free version.

Offline 0-CLIP obtains the best average on all four metrics and the best result
on every dataset. These gains require neither online
test-stream references nor the labeled auxiliary memory bank used by MRAD-TF,
showing that the advantage is already present in the constructed operator.

\begin{table}[htbp]
\centering
\caption{\textbf{Training-free comparison on shared benchmarks.} Industrial
(\texttwemoji{2699}) and medical (\texttwemoji{1f3e5}) datasets;
\pa{best} and \pb{second} results are highlighted per metric.
Averages use the listed eight pixel-level and nine image-level datasets.}
\label{tab:training_free}
\setlength{\tabcolsep}{4pt}
\renewcommand{\arraystretch}{1.1}
\small
\begin{tabular*}{\textwidth}{@{\extracolsep{\fill}}lcccc@{}}
\toprule
\multicolumn{5}{l}{\textbf{Pixel level: P-AUROC\,/\,PRO}} \\
\midrule
Dataset & WinCLIP & CLIP-AD & MRAD-TF$^{\ddagger}$ & 0-CLIP \\
\midrule
\texttwemoji{2699}~MVTec-AD & 85.1\,/\,64.6 & \pb{87.5}\,/\,\pb{75.0} & 86.7\,/\,63.5 & \pa{94.9}\,/\,\pa{87.3} \\
\texttwemoji{2699}~VisA & 79.6\,/\,56.8 & 88.1\,/\,68.4 & \pb{91.0}\,/\,\pb{71.0} & \pa{95.3}\,/\,\pa{86.2} \\
\texttwemoji{2699}~BTAD & 71.4\,/\,32.8 & 72.4\,/\,35.7 & \pb{80.5}\,/\,\pb{36.3} & \pa{96.5}\,/\,\pa{81.7} \\
\texttwemoji{2699}~MPDD & 71.2\,/\,48.9 & 62.6\,/\,38.7 & \pb{92.7}\,/\,\pb{76.2} & \pa{96.2}\,/\,\pa{91.1} \\
\texttwemoji{2699}~DTD-Syn & 78.4\,/\,51.0 & \pb{92.5}\,/\,\pb{80.8} & 90.7\,/\,73.8 & \pa{98.0}\,/\,\pa{94.0} \\
\texttwemoji{2699}~SDD & 55.9\,/\,14.7 & 84.5\,/\,50.1 & \pb{85.0}\,/\,\pb{63.0} & \pa{91.9}\,/\,\pa{78.0} \\
\texttwemoji{2699}~DAGM & 75.5\,/\,44.4 & 84.8\,/\,65.1 & \pb{86.9}\,/\,\pb{66.1} & \pa{96.9}\,/\,\pa{94.1} \\
\texttwemoji{2699}~KSDD2 & 75.4\,/\,69.2 & \pb{97.1}\,/\,\pb{93.0} & 94.9\,/\,87.1 & \pa{97.3}\,/\,\pa{94.8} \\
\midrule
\textbf{Average} & 74.1\,/\,47.8 & 83.7\,/\,63.4 & \pb{88.5}\,/\,\pb{67.1} & \pa{95.9}\,/\,\pa{88.4} \\
\bottomrule
\addlinespace[6pt]
\toprule
\multicolumn{5}{l}{\textbf{Image level: I-AUROC\,/\,I-AP}} \\
\midrule
Dataset & WinCLIP & CLIP-AD & MRAD-TF$^{\ddagger}$ & 0-CLIP \\
\midrule
\texttwemoji{2699}~MVTec-AD & \ib{91.8}\,/\,95.1 & 90.5\,/\,\ib{95.6} & 79.0\,/\,90.0 & \ia{94.4}\,/\,\ia{97.4} \\
\texttwemoji{2699}~VisA & 78.1\,/\,77.5 & \ib{78.7}\,/\,\ib{81.5} & 75.0\,/\,79.1 & \ia{85.3}\,/\,\ia{87.0} \\
\texttwemoji{2699}~BTAD & 83.3\,/\,84.1 & 78.3\,/\,82.3 & \ib{86.3}\,/\,\ib{90.3} & \ia{95.0}\,/\,\ia{94.6} \\
\texttwemoji{2699}~MPDD & 61.5\,/\,69.2 & 61.5\,/\,69.4 & \ib{67.9}\,/\,\ib{73.8} & \ia{76.8}\,/\,\ia{81.8} \\
\texttwemoji{2699}~DTD-Syn & 63.8\,/\,83.5 & \ib{94.3}\,/\,\ib{97.5} & 79.1\,/\,89.6 & \ia{98.0}\,/\,\ia{99.3} \\
\texttwemoji{2699}~SDD & 54.8\,/\,37.7 & \ib{81.6}\,/\,\ib{72.2} & 80.0\,/\,66.3 & \ia{84.5}\,/\,\ia{78.4} \\
\texttwemoji{2699}~DAGM & 58.5\,/\,59.1 & \ib{85.7}\,/\,65.5 & 78.7\,/\,\ib{80.6} & \ia{99.5}\,/\,\ia{98.3} \\
\texttwemoji{2699}~KSDD2 & 77.5\,/\,43.9 & \ib{94.5}\,/\,80.3 & 90.4\,/\,\ib{82.6} & \ia{95.5}\,/\,\ia{89.6} \\
\midrule
\texttwemoji{1f3e5}~Br35H & 80.5\,/\,82.2 & 85.2\,/\,86.8 & \ib{91.0}\,/\,\ib{92.1} & \ia{96.1}\,/\,\ia{94.6} \\
\midrule
\textbf{Average} & 72.2\,/\,70.3 & \ib{83.4}\,/\,81.3 & 80.8\,/\,\ib{82.7} & \ia{91.7}\,/\,\ia{91.2} \\
\bottomrule
\end{tabular*}
\par\vspace{2pt}
{\scriptsize\raggedright
$^{\ddagger}$ Uses a labeled auxiliary memory bank.\par}
\end{table}

\subsection{Pixel AUPR and F1-max}
\label{app:aupr_f1}

Table~\ref{tab:aupr_f1} reports pixel AUPR and F1-max. 0-CLIP$^{\dagger}$
obtains the highest averages, while offline 0-CLIP far exceeds WinCLIP but
trails the methods trained on auxiliary pixel masks.

\begin{table}[htbp]
\centering
\caption{\textbf{Pixel AUPR\,/\,F1-max} (\%) on industrial
(\texttwemoji{2699}) and medical (\texttwemoji{1f3e5}) datasets, highlighting the
\pa{best}, \pb{second} and \pc{third} per metric.}
\label{tab:aupr_f1}
\setlength{\tabcolsep}{3pt}
\renewcommand{\arraystretch}{1.3}
\resizebox{\textwidth}{!}{%
\begin{tabular}{l|c|c|c|c|c||c|c|c}
\hline
\multirow{2}{*}{Dataset}
& \multicolumn{5}{c||}{\textsc{Training-based}} & \multicolumn{3}{c}{\textsc{Training-free}} \\
\cline{2-9}
& AnomCLIP & AA-CLIP & RareCLIP$^{\dagger}$ & MRAD$^{\ddagger}$ & FB-CLIP
& WinCLIP & \textbf{0-CLIP} & \textbf{0-CLIP}$^{\dagger}$ \\
\hline
\texttwemoji{2699}~MVTec-AD & 34.5\,/\,39.1 & \pc{46.9}\,/\,\pc{47.9} & \pa{66.6}\,/\,\pa{64.6} & 43.3\,/\,45.3 & 44.6\,/\,46.0 & 18.1\,/\,24.9 & 41.8\,/\,47.1 & \pb{65.7}\,/\,\pb{64.0} \\
\texttwemoji{2699}~VisA & 21.3\,/\,28.3 & 23.9\,/\,29.0 & \pa{47.4}\,/\,\pa{51.0} & 25.6\,/\,32.1 & \pc{28.4}\,/\,\pc{35.4} & 5.4\,/\,9.1 & 23.6\,/\,30.4 & \pb{47.0}\,/\,\pb{50.7} \\
\texttwemoji{2699}~BTAD & 45.5\,/\,49.7 & \pc{52.5}\,/\,\pc{54.8} & \pb{63.2}\,/\,\pb{61.5} & 43.7\,/\,47.7 & 46.5\,/\,50.8 & 8.4\,/\,12.7 & 47.9\,/\,52.6 & \pa{63.7}\,/\,\pa{62.1} \\
\texttwemoji{2699}~MPDD & 28.9\,/\,34.2 & 26.4\,/\,28.5 & \pa{36.1}\,/\,\pb{38.0} & \pb{34.8}\,/\,\pa{39.3} & 30.5\,/\,33.9 & 13.4\,/\,15.0 & 27.4\,/\,34.0 & \pc{34.0}\,/\,\pc{36.0} \\
\texttwemoji{2699}~DTD-Syn & \pc{63.8}\,/\,\pc{63.1} & 62.5\,/\,61.0 & \pa{79.8}\,/\,\pa{74.6} & 62.3\,/\,61.7 & \pc{63.8}\,/\,60.8 & 15.9\,/\,23.5 & 56.0\,/\,56.9 & \pb{78.8}\,/\,\pb{73.7} \\
\texttwemoji{2699}~SDD & \pc{41.0}\,/\,\pc{42.5} & 17.6\,/\,33.8 & 28.4\,/\,35.5 & 38.6\,/\,42.4 & 31.8\,/\,38.1 & 8.6\,/\,14.6 & \pa{42.3}\,/\,\pb{44.6} & \pb{41.8}\,/\,\pa{46.0} \\
\texttwemoji{2699}~DAGM & 56.5\,/\,58.9 & 55.2\,/\,56.9 & \pc{59.9}\,/\,\pc{60.5} & 53.7\,/\,55.8 & 55.0\,/\,55.7 & 8.3\,/\,15.0 & \pb{60.7}\,/\,\pb{62.0} & \pa{68.6}\,/\,\pa{67.6} \\
\texttwemoji{2699}~KSDD2 & 57.0\,/\,59.8 & 63.8\,/\,63.1 & \pa{68.1}\,/\,\pa{66.4} & 60.8\,/\,60.8 & \pc{66.3}\,/\,\pc{65.3} & 15.5\,/\,23.6 & 44.9\,/\,52.8 & \pb{67.0}\,/\,\pb{66.0} \\
\texttwemoji{2699}~Real-IAD & 28.0\,/\,35.3 & \pc{29.8}\,/\,\pc{35.4} & \pb{33.0}\,/\,\pb{39.3} & 26.5\,/\,33.8 & 28.3\,/\,34.3 & 3.5\,/\,8.1 & 26.0\,/\,33.7 & \pa{33.7}\,/\,\pa{40.3} \\
\hline
\texttwemoji{1f3e5}~Liver CT & 3.6\,/\,6.9 & \pa{11.1}\,/\,\pa{20.3} & 6.9\,/\,13.2 & 5.7\,/\,10.5 & \pb{7.4}\,/\,\pc{13.6} & 6.1\,/\,12.8 & 4.5\,/\,8.8 & \pc{7.0}\,/\,\pb{13.7} \\
\texttwemoji{1f3e5}~Brain MRI & \pa{57.1}\,/\,\pa{53.1} & 41.9\,/\,43.2 & 43.1\,/\,\pb{52.0} & \pb{53.5}\,/\,50.7 & \pc{51.4}\,/\,49.6 & 11.9\,/\,20.3 & 31.1\,/\,36.7 & 41.6\,/\,\pc{51.8} \\
\texttwemoji{1f3e5}~Retina RESC & 48.4\,/\,47.1 & \pa{64.6}\,/\,\pa{58.4} & \pb{59.9}\,/\,\pb{55.7} & 46.2\,/\,44.6 & 51.8\,/\,48.7 & 17.1\,/\,24.5 & 22.5\,/\,28.3 & \pc{54.7}\,/\,\pc{52.7} \\
\texttwemoji{1f3e5}~TN3K & \pa{45.7}\,/\,\pa{47.8} & 36.5\,/\,41.5 & \pc{40.0}\,/\,\pb{45.4} & \pb{42.3}\,/\,\pc{43.7} & 39.0\,/\,42.2 & 22.8\,/\,32.0 & 36.4\,/\,42.6 & 34.9\,/\,41.5 \\
\hline
\textbf{Average} & 40.9\,/\,43.5 & 41.0\,/\,44.1 & \pb{48.6}\,/\,\pb{50.6} & 41.3\,/\,43.7 & \pc{41.9}\,/\,\pc{44.2} & 11.9\,/\,18.1 & 35.8\,/\,40.8 & \pa{49.1}\,/\,\pa{51.2} \\
\hline
\end{tabular}%
}
\par\vspace{2pt}
{\scriptsize\raggedright
$^{\dagger}$ Online inference using unlabeled test-stream observations.
$^{\ddagger}$ Feature-label memory bank built from a separate labeled auxiliary dataset.\par}
\end{table}

\subsection{Comparison with ReMem}
\label{app:remem}

Table~\ref{tab:remem} compares 0-CLIP$^{\dagger}$ with ReMem~\citep{yi2026remem},
which uses a DINOv2 backbone and sees the whole test set in advance. ReMem is
stronger on MVTec-AD and VisA, while 0-CLIP$^{\dagger}$ is higher on most other
datasets and on average.

\begin{table}[htbp]
\centering
\caption{\textbf{Comparison with ReMem} (\%) on industrial (\texttwemoji{2699})
and medical (\texttwemoji{1f3e5}) datasets. The higher value of each metric is
in bold, and ``--'' marks unreported entries.}
\label{tab:remem}
\setlength{\tabcolsep}{6pt}
\small
\begin{tabular}{lcccc}
\toprule
& \multicolumn{2}{c}{P-AUROC\,/\,PRO} & \multicolumn{2}{c}{I-AUROC\,/\,I-AP} \\
\cmidrule(lr){2-3}\cmidrule(lr){4-5}
Dataset & ReMem & 0-CLIP$^{\dagger}$ & ReMem & 0-CLIP$^{\dagger}$ \\
\midrule
\texttwemoji{2699}~MVTec-AD & \textbf{98.4}\,/\,\textbf{95.5} & 97.8\,/\,94.0 & \textbf{98.7}\,/\,\textbf{99.5} & 98.2\,/\,99.3 \\
\texttwemoji{2699}~VisA & 98.2\,/\,\textbf{94.7} & \textbf{98.9}\,/\,93.7 & \textbf{94.3}\,/\,\textbf{94.5} & 92.9\,/\,93.7 \\
\texttwemoji{2699}~BTAD & 97.1\,/\,74.3 & \textbf{98.0}\,/\,\textbf{83.9} & 93.6\,/\,97.3 & \textbf{96.5}\,/\,\textbf{97.9} \\
\texttwemoji{2699}~MPDD & 85.0\,/\,79.4 & \textbf{97.5}\,/\,\textbf{93.5} & 71.1\,/\,74.6 & \textbf{73.3}\,/\,\textbf{77.5} \\
\texttwemoji{2699}~DTD-Syn & \textbf{98.3}\,/\,\textbf{95.4} & \textbf{98.3}\,/\,95.2 & 97.6\,/\,99.2 & \textbf{98.0}\,/\,\textbf{99.3} \\
\texttwemoji{2699}~SDD & 91.3\,/\,66.0 & \textbf{93.5}\,/\,\textbf{77.8} & 68.2\,/\,41.2 & \textbf{85.6}\,/\,\textbf{76.2} \\
\texttwemoji{2699}~DAGM & 96.4\,/\,91.0 & \textbf{98.2}\,/\,\textbf{96.4} & 99.4\,/\,\textbf{97.4} & \textbf{99.6}\,/\,96.7 \\
\texttwemoji{2699}~KSDD2 & 98.3\,/\,93.3 & \textbf{98.5}\,/\,\textbf{96.2} & 89.0\,/\,74.8 & \textbf{96.4}\,/\,\textbf{91.8} \\
\texttwemoji{2699}~Real-IAD & 91.5\,/\,69.3 & \textbf{97.4}\,/\,\textbf{88.6} & 63.3\,/\,57.2 & \textbf{80.8}\,/\,\textbf{79.0} \\
\midrule
\texttwemoji{1f3e5}~Brain MRI & 89.7\,/\,64.2 & \textbf{96.9}\,/\,\textbf{81.2} & 60.9\,/\,85.3 & \textbf{74.0}\,/\,\textbf{91.1} \\
\texttwemoji{1f3e5}~Liver CT & 96.3\,/\,82.0 & \textbf{97.5}\,/\,\textbf{92.0} & --\,/\,-- & --\,/\,-- \\
\texttwemoji{1f3e5}~Retina RESC & 93.3\,/\,75.7 & \textbf{95.1}\,/\,\textbf{81.7} & --\,/\,-- & --\,/\,-- \\
\texttwemoji{1f3e5}~TN3K & 71.7\,/\,36.7 & \textbf{80.0}\,/\,\textbf{57.9} & --\,/\,-- & --\,/\,-- \\
\texttwemoji{1f3e5}~Br35H & --\,/\,-- & --\,/\,-- & \textbf{93.7}\,/\,\textbf{88.7} & 89.5\,/\,83.8 \\
\texttwemoji{1f3e5}~Retina OCT & --\,/\,-- & --\,/\,-- & 64.6\,/\,85.8 & \textbf{88.1}\,/\,\textbf{95.9} \\
\midrule
\textbf{Average} & 92.7\,/\,78.3 & \textbf{96.0}\,/\,\textbf{87.1} & 82.9\,/\,83.0 & \textbf{89.4}\,/\,\textbf{90.2} \\
\bottomrule
\end{tabular}
\end{table}

\subsection{Analysis of Singular Directions}
\label{app:directions}

Table~\ref{tab:directions} scores patches with single singular directions of
$\proj$ and with combined operators. The leading 5\% of directions have the
largest $\sigma_k$ but are below chance on average, and $1/\sigma_k$ matches the
gain of dropping them without needing labels to choose a cutoff. Recovered
directions are much stronger than rejected ones.

\begin{table}[htbp]
\centering
\caption{\textbf{Singular directions of $\proj$} (\%, offline setting, seed 0).}
\label{tab:directions}
\begin{subtable}[t]{\linewidth}
\centering
\caption{Single directions on the 13 datasets with pixel masks: patch AUROC of
each direction used alone.}
\label{tab:direction_singles}
\small
\begin{tabular}{llcccc}
\toprule
Role in 0-CLIP & Directions & Count & $\sigma_k$ range & Mean AUROC & AUROC $>50$ \\
\midrule
\multirow{2}{*}{Retained (top 5\%)} & 1--8 & 8 & 1.24--0.65 & 48.8 & 46\% \\
& 9--38 & 30 & 0.64--0.60 & 48.9 & 48\% \\
\multirow{3}{*}{Retained (rest)} & 39--76 & 38 & 0.60--0.58 & 51.3 & 52\% \\
& 77--230 & 154 & 0.58--0.53 & 51.4 & 53\% \\
& 231--460 & 230 & 0.53--0.47 & 51.5 & 53\% \\
Candidate pool & 461--536 & 76 & 0.46--0.44 & 54.1 & 59\% \\
\quad Recovered & from 461--536 & $\sim$42 & 0.46--0.44 & \textbf{59.5} & \textbf{71\%} \\
\quad Rejected & from 461--536 & $\sim$34 & 0.46--0.44 & 47.5 & 44\% \\
Unused tail & 537--768 & 232 & 0.44--0.00 & 51.8 & 53\% \\
\bottomrule
\end{tabular}
\end{subtable}

\vspace{6pt}
\begin{subtable}[t]{\linewidth}
\centering
\caption{Combined operators on MVTec-AD and VisA (P-AUROC\,/\,PRO).}
\label{tab:direction_combined}
\small
\begin{tabular}{lllcc}
\toprule
Ablation & Direction set & Weights & MVTec-AD & VisA \\
\midrule
\multirow{3}{*}{Weighting} & Retained + recovered & $\sigma_k$ & 94.0\,/\,84.9 & 91.7\,/\,82.0 \\
& Retained + recovered & $1$ & 94.8\,/\,87.1 & 93.9\,/\,84.4 \\
& Retained + recovered (0-CLIP) & $1/\sigma_k$ & 95.2\,/\,87.8 & 95.4\,/\,86.2 \\
\midrule
\multirow{2}{*}{Top 5\%} & Retained + recovered, w/o top 5\% & $\sigma_k$ & 95.1\,/\,87.4 & 94.1\,/\,84.0 \\
& Retained + recovered, w/o top 5\% & $1/\sigma_k$ & 95.4\,/\,88.0 & 96.3\,/\,86.9 \\
\midrule
\multirow{3}{*}{Recovery} & Retained only & $1/\sigma_k$ & 92.5\,/\,82.9 & 91.1\,/\,81.0 \\
& Retained + random (count-matched) & $1/\sigma_k$ & 93.6\,/\,85.6 & 92.6\,/\,83.0 \\
& Retained + rejected & $1/\sigma_k$ & 89.2\,/\,79.8 & 83.1\,/\,75.5 \\
\bottomrule
\end{tabular}
\end{subtable}
\end{table}

\subsection{Transfer to SigLIP}
\label{app:siglip}

Using the
\texttt{google/siglip-large-patch16-384} checkpoint, we also apply 0-CLIP to SigLIP ViT-L/16~\citep{bai2024siglip}. Unlike CLIP, SigLIP has neither a class token
nor a separate visual projector. Its image embedding is produced by a multi-head
attention-pooling (MAP) head on the layer-normalized final tokens,
$\bm{e}=\bm{h}+\mathrm{MLP}(\mathrm{LN}(\bm{h}))$, where $\bm{h}$ is the output
of multi-head attention with a learned query. Each head aggregates the value
projections of the tokens with its own attention weights, and the output
projection $\W_o$ maps the concatenated heads to the embedding. If all heads
assigned a token $\bm{x}$ the same weight $a$, its contribution to $\bm{h}$ would
be $a\,\W_o\W_v\bm{x}$ up to bias terms, where $\W_v$ stacks the value
projections of all heads. We use this token-to-embedding map, $\proj=\W_o\W_v$,
as the substitute projector. The MLP acts on the aggregated vector rather than on
individual tokens and is not included. The rest of the construction is
unchanged. The output of the MAP head serves as the global
embedding for $s_{\mathrm{g}}$, and the text prototypes are computed with
SigLIP's text encoder and the same prompt ensemble.

Table~\ref{tab:siglip} compares both backbones on VisA in the offline setting. SigLIP reaches a similar P-AUROC and higher image-level scores. The construction thus carries over to a backbone without a
dedicated visual projector once the token-to-embedding map of its pooling head
takes the place of $\proj$.

\begin{table}[htbp]
\centering
\caption{\textbf{0-CLIP with CLIP and SigLIP backbones} on VisA (\%, offline
setting, seed 0).}
\label{tab:siglip}
\small
\begin{tabular}{lcccc}
\toprule
Backbone & P-AUROC & PRO & I-AUROC & I-AP \\
\midrule
CLIP ViT-L/14-336 & \textbf{95.43} & \textbf{86.17} & 85.30 & 87.06 \\
SigLIP ViT-L/16 & 95.10 & 77.05 & \textbf{86.57} & \textbf{87.82} \\
\bottomrule
\end{tabular}
\end{table}

\subsection{Construction on Trained Patch Heads}
\label{app:adaclip}

Table~\ref{tab:adaclip} applies our construction to the trained patch heads of
AdaCLIP~\citep{cao2024adaclip} instead of $\proj$. Unlike the frozen CLIP projector, these heads were trained on labeled anomaly data. Applying the same transformation reduces all four metrics on both datasets.

\begin{table}[htbp]
\centering
\caption{\textbf{Our construction on AdaCLIP's trained patch heads} (\%, seed 0).
The original row repeats Tables~\ref{tab:pixel} and~\ref{tab:image}.}
\label{tab:adaclip}
\setlength{\tabcolsep}{4pt}
\small
\begin{tabular}{lcccc@{\hskip 12pt}cccc}
\toprule
& \multicolumn{4}{c@{\hskip 12pt}}{MVTec-AD} & \multicolumn{4}{c}{VisA} \\
\cmidrule(r{12pt}){2-5}\cmidrule{6-9}
Patch heads & P-AUROC & PRO & I-AUROC & I-AP & P-AUROC & PRO & I-AUROC & I-AP \\
\midrule
Original & \textbf{86.8} & \textbf{33.8} & \textbf{92.0} & \textbf{96.4} & \textbf{95.1} & \textbf{71.3} & \textbf{83.0} & \textbf{84.9} \\
Our construction & 43.9 & 12.8 & 76.8 & 88.2 & 57.3 & 32.1 & 62.9 & 68.9 \\
\bottomrule
\end{tabular}
\end{table}

\subsection{Standard Deviations}
\label{app:std_tables}

Table~\ref{tab:std} reports the five-seed means and standard deviations of 0-CLIP
behind Tables~\ref{tab:pixel} and~\ref{tab:image}, computed from the
class-averaged metrics of each seed. Each seed fixes the shuffle of
every class stream, and the first image of that shuffle, normal or anomalous,
calibrates $\W$ (Appendix~\ref{app:implementation_details}). Offline, the seed
therefore changes only the calibration image. Online, it also changes the order
in which the rarity branch accumulates its references.
Offline standard deviations stay within about one point, so the operator hardly
depends on which image calibrates it. Online, pixel-level metrics remain equally
stable, while image-level metrics vary more on a few datasets, by up to about
two points on MPDD. For a given seed both settings calibrate the same operator,
so the extra spread comes from the stream order seen by the rarity branch, in
line with the stream dependence analyzed in Appendix~\ref{app:online_declines}.

\providecommand{\msd}[2]{#1\textsubscript{\textcolor{black!45}{\tiny$\pm$#2}}}
\providecommand{\nosup}{\textcolor{black!35}{--}}

\begin{table}[htbp]
\centering
\caption{\textbf{0-CLIP over five seeds} (\%) on industrial
(\texttwemoji{2699}) and medical (\texttwemoji{1f3e5}) datasets. Cells report the
mean with its standard deviation as a grey subscript
(\msd{97.83}{0.25} reads as $97.83\pm0.25$), and ``\nosup'' marks unreported
results. Means match Tables~\ref{tab:pixel}
and~\ref{tab:image} rounded to one decimal.}
\label{tab:std}
\setlength{\tabcolsep}{3pt}
\renewcommand{\arraystretch}{1.25}
\footnotesize
\resizebox{\textwidth}{!}{%
\begin{tabular}{l@{\hskip 10pt}cccc@{\hskip 12pt}cccc}
\toprule
& \multicolumn{4}{c@{\hskip 12pt}}{\textbf{0-CLIP}$^{\dagger}$}
& \multicolumn{4}{c}{\textbf{0-CLIP}} \\
\cmidrule(r{12pt}){2-5}\cmidrule{6-9}
& \multicolumn{2}{c}{Pixel level} & \multicolumn{2}{c@{\hskip 12pt}}{Image level}
& \multicolumn{2}{c}{Pixel level} & \multicolumn{2}{c}{Image level} \\
\cmidrule(r){2-3}\cmidrule(r{12pt}){4-5}\cmidrule(r){6-7}\cmidrule{8-9}
\raisebox{1.6ex}[0pt][0pt]{Dataset}
& P-AUROC & PRO & I-AUROC & I-AP
& P-AUROC & PRO & I-AUROC & I-AP \\
\midrule
\texttwemoji{2699}~MVTec-AD & \msd{97.83}{0.25} & \msd{93.95}{0.21} & \msd{98.22}{0.12} & \msd{99.34}{0.07} & \msd{94.91}{0.20} & \msd{87.30}{0.47} & \msd{94.44}{0.32} & \msd{97.35}{0.21} \\
\texttwemoji{2699}~VisA & \msd{98.90}{0.03} & \msd{93.73}{0.23} & \msd{92.92}{0.31} & \msd{93.73}{0.23} & \msd{95.32}{0.10} & \msd{86.16}{0.04} & \msd{85.29}{0.16} & \msd{86.98}{0.11} \\
\texttwemoji{2699}~BTAD & \msd{98.03}{0.03} & \msd{83.89}{0.78} & \msd{96.54}{0.36} & \msd{97.90}{0.30} & \msd{96.48}{0.23} & \msd{81.74}{0.57} & \msd{94.98}{0.64} & \msd{94.59}{0.35} \\
\texttwemoji{2699}~MPDD & \msd{97.47}{0.36} & \msd{93.54}{0.68} & \msd{73.27}{2.12} & \msd{77.48}{1.60} & \msd{96.17}{0.07} & \msd{91.10}{0.19} & \msd{76.79}{0.26} & \msd{81.84}{0.13} \\
\texttwemoji{2699}~DTD-Syn & \msd{98.33}{0.01} & \msd{95.19}{0.10} & \msd{98.03}{0.14} & \msd{99.25}{0.03} & \msd{97.99}{0.05} & \msd{93.99}{0.17} & \msd{98.01}{0.05} & \msd{99.28}{0.01} \\
\texttwemoji{2699}~SDD & \msd{93.51}{0.27} & \msd{77.84}{0.64} & \msd{85.56}{0.89} & \msd{76.24}{1.98} & \msd{91.88}{0.24} & \msd{77.97}{0.26} & \msd{84.52}{0.16} & \msd{78.41}{0.29} \\
\texttwemoji{2699}~DAGM & \msd{98.19}{0.03} & \msd{96.38}{0.07} & \msd{99.56}{0.08} & \msd{96.72}{0.23} & \msd{96.91}{0.05} & \msd{94.08}{0.12} & \msd{99.53}{0.02} & \msd{98.30}{0.12} \\
\texttwemoji{2699}~KSDD2 & \msd{98.52}{0.29} & \msd{96.17}{0.32} & \msd{96.42}{0.18} & \msd{91.78}{0.23} & \msd{97.28}{0.30} & \msd{94.81}{0.25} & \msd{95.48}{0.09} & \msd{89.57}{0.15} \\
\texttwemoji{2699}~Real-IAD & \msd{97.38}{0.05} & \msd{88.59}{0.24} & \msd{80.84}{0.06} & \msd{78.99}{0.11} & \msd{95.34}{0.05} & \msd{87.37}{0.08} & \msd{76.29}{0.12} & \msd{74.23}{0.11} \\
\midrule
\texttwemoji{1f3e5}~Liver CT & \msd{97.53}{0.13} & \msd{92.01}{0.54} & \nosup & \nosup & \msd{95.85}{0.07} & \msd{90.87}{0.17} & \nosup & \nosup \\
\texttwemoji{1f3e5}~Brain MRI & \msd{96.88}{0.06} & \msd{81.16}{0.36} & \msd{73.96}{0.71} & \msd{91.13}{0.14} & \msd{93.74}{0.06} & \msd{76.28}{0.18} & \msd{80.42}{0.21} & \msd{94.72}{0.05} \\
\texttwemoji{1f3e5}~Retina RESC & \msd{95.11}{0.24} & \msd{81.66}{0.80} & \nosup & \nosup & \msd{87.36}{0.14} & \msd{59.01}{0.63} & \nosup & \nosup \\
\texttwemoji{1f3e5}~TN3K & \msd{80.01}{0.45} & \msd{57.87}{0.34} & \nosup & \nosup & \msd{82.44}{0.18} & \msd{52.99}{1.04} & \nosup & \nosup \\
\texttwemoji{1f3e5}~Br35H & \nosup & \nosup & \msd{89.49}{0.73} & \msd{83.75}{0.79} & \nosup & \nosup & \msd{96.06}{0.05} & \msd{94.59}{0.05} \\
\texttwemoji{1f3e5}~Retina OCT & \nosup & \nosup & \msd{88.07}{1.32} & \msd{95.92}{0.45} & \nosup & \nosup & \msd{79.29}{0.16} & \msd{91.99}{0.06} \\
\bottomrule
\end{tabular}%
}
\par\vspace{2pt}
{\scriptsize\raggedright
$^{\dagger}$ Online inference using unlabeled test-stream observations.\par}
\end{table}

\subsection{Normal versus Anomalous Calibration Image}
\label{app:calib_image}

By default, each class is calibrated on the first image of its shuffled test
stream, which may be normal or anomalous (Section~\ref{sec:recover}).
Table~\ref{tab:calib_image} instead calibrates every class on the first normal
or the first anomalous image of the same stream and scores the whole stream as
usual. All metrics stay within 0.15 points of the default.

\begin{table}[htbp]
\centering
\caption{\textbf{Normal versus anomalous calibration image} (\%, offline
setting, five seeds).}
\label{tab:calib_image}
\small
\begin{tabular}{llcccc}
\toprule
Dataset & Calibration image & P-AUROC & PRO & I-AUROC & I-AP \\
\midrule
\multirow{3}{*}{MVTec-AD} & First (default) & \msd{94.91}{0.20} & \msd{87.30}{0.47} & \msd{94.44}{0.32} & \msd{97.35}{0.21} \\
& First normal & \msd{94.92}{0.14} & \msd{87.41}{0.28} & \msd{94.40}{0.33} & \msd{97.34}{0.23} \\
& First anomalous & \msd{94.91}{0.20} & \msd{87.28}{0.47} & \msd{94.41}{0.33} & \msd{97.33}{0.22} \\
\midrule
\multirow{3}{*}{VisA} & First (default) & \msd{95.32}{0.10} & \msd{86.16}{0.04} & \msd{85.29}{0.16} & \msd{86.98}{0.11} \\
& First normal & \msd{95.25}{0.11} & \msd{86.08}{0.09} & \msd{85.25}{0.20} & \msd{86.96}{0.14} \\
& First anomalous & \msd{95.33}{0.11} & \msd{86.19}{0.09} & \msd{85.31}{0.16} & \msd{87.00}{0.10} \\
\bottomrule
\end{tabular}
\end{table}

\subsection{Per-Category Quantitative Results}
\label{app:per_category}

Tables~\ref{tab:mvtec_per_category} and~\ref{tab:visa_per_category} report the
per-category results of 0-CLIP over five seeds on MVTec-AD and VisA.

\begin{table}[htbp]
\centering
\caption{\textbf{Per-category results on MVTec-AD} (\%, five seeds; notation as
in Table~\ref{tab:std}).}
\label{tab:mvtec_per_category}
\setlength{\tabcolsep}{3pt}
\renewcommand{\arraystretch}{1.22}
\footnotesize
\resizebox{\textwidth}{!}{%
\begin{tabular}{l@{\hskip 10pt}cccc@{\hskip 12pt}cccc}
\toprule
& \multicolumn{4}{c@{\hskip 12pt}}{\textbf{0-CLIP}$^{\dagger}$}
& \multicolumn{4}{c}{\textbf{0-CLIP}} \\
\cmidrule(r{12pt}){2-5}\cmidrule{6-9}
& \multicolumn{2}{c}{Pixel level} & \multicolumn{2}{c@{\hskip 12pt}}{Image level}
& \multicolumn{2}{c}{Pixel level} & \multicolumn{2}{c}{Image level} \\
\cmidrule(r){2-3}\cmidrule(r{12pt}){4-5}\cmidrule(r){6-7}\cmidrule{8-9}
\raisebox{1.6ex}[0pt][0pt]{Category}
& P-AUROC & PRO & I-AUROC & I-AP
& P-AUROC & PRO & I-AUROC & I-AP \\
\midrule
bottle & \msd{98.35}{0.33} & \msd{95.69}{0.36} & \msd{99.68}{0.22} & \msd{99.90}{0.07} & \msd{95.62}{1.05} & \msd{88.95}{0.88} & \msd{95.89}{0.24} & \msd{98.69}{0.06} \\
cable & \msd{97.13}{0.72} & \msd{90.18}{0.80} & \msd{98.67}{0.28} & \msd{99.35}{0.12} & \msd{90.04}{0.43} & \msd{77.95}{0.81} & \msd{94.57}{0.76} & \msd{96.56}{0.46} \\
capsule & \msd{98.56}{0.09} & \msd{96.15}{0.23} & \msd{96.89}{1.43} & \msd{99.35}{0.31} & \msd{96.78}{0.06} & \msd{91.90}{0.14} & \msd{95.98}{0.19} & \msd{99.18}{0.03} \\
carpet & \msd{99.58}{0.03} & \msd{98.39}{0.11} & \msd{100.00}{0.00} & \msd{100.00}{0.00} & \msd{99.26}{0.02} & \msd{97.68}{0.10} & \msd{100.00}{0.00} & \msd{100.00}{0.00} \\
grid & \msd{98.62}{0.33} & \msd{94.70}{0.46} & \msd{98.38}{0.81} & \msd{99.48}{0.26} & \msd{96.57}{0.17} & \msd{86.47}{0.92} & \msd{96.88}{1.00} & \msd{98.79}{0.55} \\
hazelnut & \msd{99.16}{0.75} & \msd{95.95}{1.08} & \msd{98.96}{0.81} & \msd{99.53}{0.35} & \msd{97.69}{0.33} & \msd{91.31}{0.73} & \msd{96.16}{0.31} & \msd{98.16}{0.17} \\
leather & \msd{99.74}{0.01} & \msd{98.95}{0.14} & \msd{100.00}{0.00} & \msd{100.00}{0.00} & \msd{99.00}{0.01} & \msd{96.95}{0.11} & \msd{100.00}{0.00} & \msd{100.00}{0.00} \\
metal nut & \msd{92.41}{3.27} & \msd{92.22}{1.68} & \msd{98.01}{1.37} & \msd{99.56}{0.31} & \msd{88.04}{1.78} & \msd{85.84}{0.90} & \msd{89.59}{2.71} & \msd{97.10}{1.44} \\
pill & \msd{98.58}{0.15} & \msd{97.78}{0.10} & \msd{98.06}{0.23} & \msd{99.65}{0.04} & \msd{96.46}{0.11} & \msd{89.77}{0.19} & \msd{93.49}{0.29} & \msd{98.83}{0.05} \\
screw & \msd{98.94}{0.04} & \msd{95.11}{0.32} & \msd{90.61}{1.47} & \msd{95.81}{1.32} & \msd{97.63}{0.04} & \msd{89.98}{0.17} & \msd{87.75}{1.71} & \msd{94.63}{1.22} \\
tile & \msd{98.36}{0.15} & \msd{95.76}{0.32} & \msd{99.99}{0.02} & \msd{100.00}{0.00} & \msd{91.56}{0.71} & \msd{84.45}{0.55} & \msd{99.71}{0.28} & \msd{99.88}{0.12} \\
toothbrush & \msd{99.26}{0.12} & \msd{93.63}{1.13} & \msd{98.67}{1.32} & \msd{99.44}{0.57} & \msd{92.58}{0.56} & \msd{79.75}{0.94} & \msd{81.72}{2.22} & \msd{90.41}{2.42} \\
transistor & \msd{92.80}{0.55} & \msd{74.45}{1.19} & \msd{99.46}{0.18} & \msd{99.22}{0.27} & \msd{91.71}{0.23} & \msd{72.02}{0.84} & \msd{91.98}{0.19} & \msd{89.94}{0.55} \\
wood & \msd{97.60}{0.32} & \msd{95.78}{0.34} & \msd{98.67}{0.42} & \msd{99.55}{0.15} & \msd{92.93}{1.55} & \msd{84.84}{2.24} & \msd{99.30}{0.11} & \msd{99.77}{0.03} \\
zipper & \msd{98.27}{0.06} & \msd{94.57}{0.23} & \msd{97.23}{0.38} & \msd{99.25}{0.12} & \msd{97.72}{0.08} & \msd{91.65}{0.33} & \msd{93.53}{0.38} & \msd{98.27}{0.10} \\
\midrule
\textbf{Mean} & \msd{97.83}{0.25} & \msd{93.95}{0.21} & \msd{98.22}{0.12} & \msd{99.34}{0.07} & \msd{94.91}{0.20} & \msd{87.30}{0.47} & \msd{94.44}{0.32} & \msd{97.35}{0.21} \\
\bottomrule
\end{tabular}%
}
\par\vspace{2pt}
{\scriptsize\raggedright
$^{\dagger}$ Online inference using unlabeled test-stream observations.\par}
\end{table}

\newpage

\begin{table}[!ht]
\centering
\caption{\textbf{Per-category results on VisA} (\%, five seeds; notation as in
Table~\ref{tab:std}).}
\label{tab:visa_per_category}
\setlength{\tabcolsep}{3pt}
\renewcommand{\arraystretch}{1.22}
\footnotesize
\resizebox{\textwidth}{!}{%
\begin{tabular}{l@{\hskip 10pt}cccc@{\hskip 12pt}cccc}
\toprule
& \multicolumn{4}{c@{\hskip 12pt}}{\textbf{0-CLIP}$^{\dagger}$}
& \multicolumn{4}{c}{\textbf{0-CLIP}} \\
\cmidrule(r{12pt}){2-5}\cmidrule{6-9}
& \multicolumn{2}{c}{Pixel level} & \multicolumn{2}{c@{\hskip 12pt}}{Image level}
& \multicolumn{2}{c}{Pixel level} & \multicolumn{2}{c}{Image level} \\
\cmidrule(r){2-3}\cmidrule(r{12pt}){4-5}\cmidrule(r){6-7}\cmidrule{8-9}
\raisebox{1.6ex}[0pt][0pt]{Category}
& P-AUROC & PRO & I-AUROC & I-AP
& P-AUROC & PRO & I-AUROC & I-AP \\
\midrule
candle & \msd{99.46}{0.02} & \msd{96.71}{0.16} & \msd{95.50}{0.39} & \msd{95.70}{0.39} & \msd{99.17}{0.02} & \msd{95.48}{0.10} & \msd{93.63}{0.13} & \msd{94.72}{0.15} \\
capsules & \msd{98.70}{0.13} & \msd{95.68}{0.79} & \msd{92.62}{1.04} & \msd{96.05}{0.46} & \msd{92.88}{0.39} & \msd{89.74}{0.20} & \msd{90.85}{0.59} & \msd{94.87}{0.29} \\
cashew & \msd{99.59}{0.02} & \msd{94.46}{0.39} & \msd{95.63}{0.44} & \msd{97.80}{0.28} & \msd{96.73}{0.10} & \msd{87.67}{0.30} & \msd{88.66}{0.55} & \msd{95.12}{0.21} \\
chewinggum & \msd{99.64}{0.03} & \msd{95.03}{0.30} & \msd{98.19}{0.23} & \msd{99.24}{0.09} & \msd{99.31}{0.02} & \msd{94.04}{0.11} & \msd{99.04}{0.10} & \msd{99.58}{0.04} \\
fryum & \msd{97.28}{0.05} & \msd{93.92}{0.21} & \msd{97.55}{0.43} & \msd{98.96}{0.16} & \msd{94.32}{0.16} & \msd{91.86}{0.25} & \msd{96.48}{0.22} & \msd{98.43}{0.10} \\
macaroni1 & \msd{99.66}{0.03} & \msd{97.19}{0.32} & \msd{92.00}{0.31} & \msd{91.73}{0.20} & \msd{98.43}{0.04} & \msd{89.30}{0.32} & \msd{71.90}{0.30} & \msd{74.49}{0.23} \\
macaroni2 & \msd{98.55}{0.10} & \msd{88.82}{0.68} & \msd{72.54}{1.36} & \msd{73.68}{1.12} & \msd{96.37}{0.08} & \msd{76.99}{0.61} & \msd{62.52}{0.43} & \msd{60.00}{0.48} \\
pcb1 & \msd{99.64}{0.04} & \msd{95.28}{0.75} & \msd{91.01}{1.77} & \msd{90.10}{1.67} & \msd{85.89}{0.95} & \msd{83.11}{0.39} & \msd{84.35}{0.48} & \msd{86.60}{0.52} \\
pcb2 & \msd{97.86}{0.25} & \msd{85.92}{0.64} & \msd{91.46}{0.45} & \msd{91.63}{0.93} & \msd{92.66}{0.21} & \msd{73.54}{0.21} & \msd{77.59}{0.44} & \msd{78.89}{0.63} \\
pcb3 & \msd{98.14}{0.20} & \msd{91.19}{0.56} & \msd{93.52}{0.63} & \msd{94.31}{0.66} & \msd{93.30}{0.10} & \msd{69.85}{0.31} & \msd{65.32}{0.28} & \msd{66.94}{0.21} \\
pcb4 & \msd{98.75}{0.03} & \msd{92.60}{0.73} & \msd{96.02}{0.86} & \msd{96.10}{0.90} & \msd{96.60}{0.12} & \msd{84.98}{0.17} & \msd{96.32}{0.33} & \msd{95.72}{0.32} \\
pipe fryum & \msd{99.47}{0.02} & \msd{97.95}{0.09} & \msd{98.97}{0.19} & \msd{99.43}{0.09} & \msd{98.13}{0.06} & \msd{97.39}{0.10} & \msd{96.83}{0.12} & \msd{98.45}{0.06} \\
\midrule
\textbf{Mean} & \msd{98.90}{0.03} & \msd{93.73}{0.23} & \msd{92.92}{0.31} & \msd{93.73}{0.23} & \msd{95.32}{0.10} & \msd{86.16}{0.04} & \msd{85.29}{0.16} & \msd{86.98}{0.11} \\
\bottomrule
\end{tabular}%
}
\par\vspace{2pt}
{\scriptsize\raggedright
$^{\dagger}$ Online inference using unlabeled test-stream observations.\par}
\end{table}

\subsection{Qualitative Comparison}
\label{app:qualitative}

\begin{figure}[t]
\centering
\includegraphics[width=\textwidth]{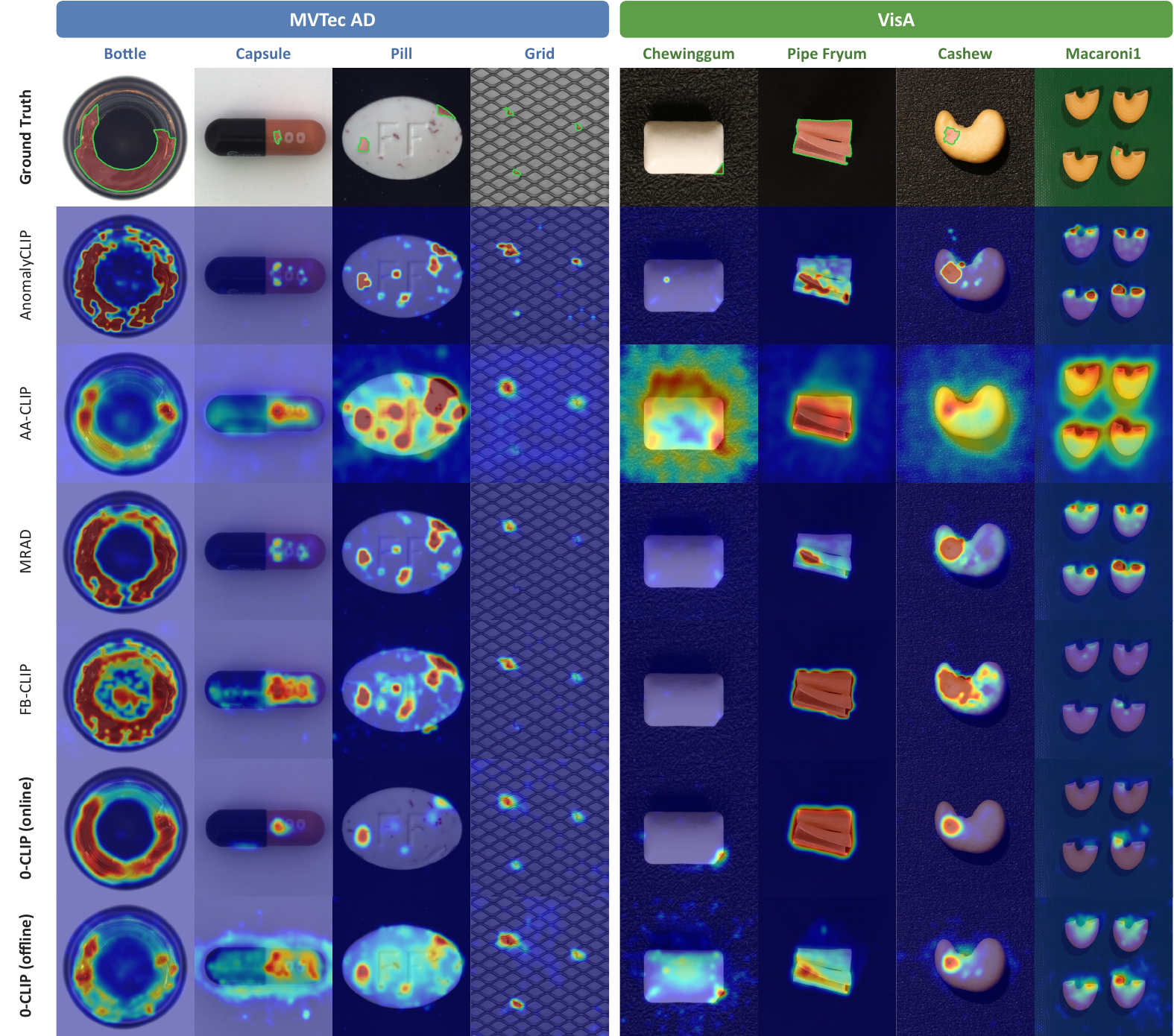}
\caption{\textbf{Qualitative comparison on MVTec-AD and VisA.} Each column is one
test image and the top row draws the ground-truth mask in green over it. The
remaining rows are the anomaly maps of AnomalyCLIP, AA-CLIP, MRAD, FB-CLIP,
0-CLIP$^{\dagger}$ (online) and 0-CLIP (offline). The online variant suppresses
normal-region responses more effectively than the offline variant on Capsule
and Pill, while both highlight the small defects on Grid and Cashew.}
\label{fig:qualitative}
\end{figure}

Figure~\ref{fig:qualitative} shows the anomaly maps behind the numbers of
Tables~\ref{tab:pixel} and~\ref{tab:image} on four MVTec-AD and four VisA
classes. Appendix~\ref{app:qualitative_gallery} extends the coverage of our own
maps to 37 categories from twelve datasets.
The online variant concentrates its responses near the annotated defects on
Capsule, Pill, Chewinggum and Cashew, while suppressing much of the activation
on normal regions. Offline 0-CLIP also highlights the defects but retains more
diffuse responses on Capsule and Pill.

\subsection{Per-Category Qualitative Results}
\label{app:qualitative_gallery}

Figures~\ref{fig:qual_mvtec_visa}--\ref{fig:qual_medical} show offline
0-CLIP results for 37 categories across twelve datasets. Each panel shows
five test images with ground-truth masks in green above the corresponding
anomaly maps.

\newcommand{\qualpanel}[2]{%
  \begin{subfigure}[t]{0.48\textwidth}
    \centering
    \includegraphics[width=\linewidth]{pic/#1}%
    \caption{#2}
  \end{subfigure}%
}

\begin{figure}[p]
\centering
\captionsetup[subfigure]{font=small,skip=2pt}
\qualpanel{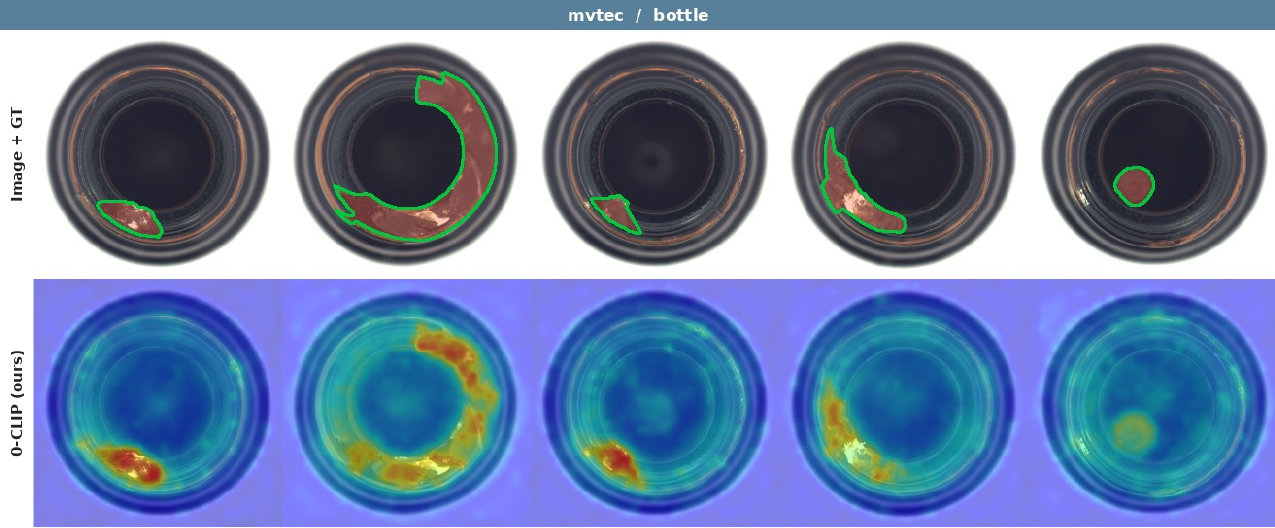}{MVTec-AD / Bottle}\hfill
\qualpanel{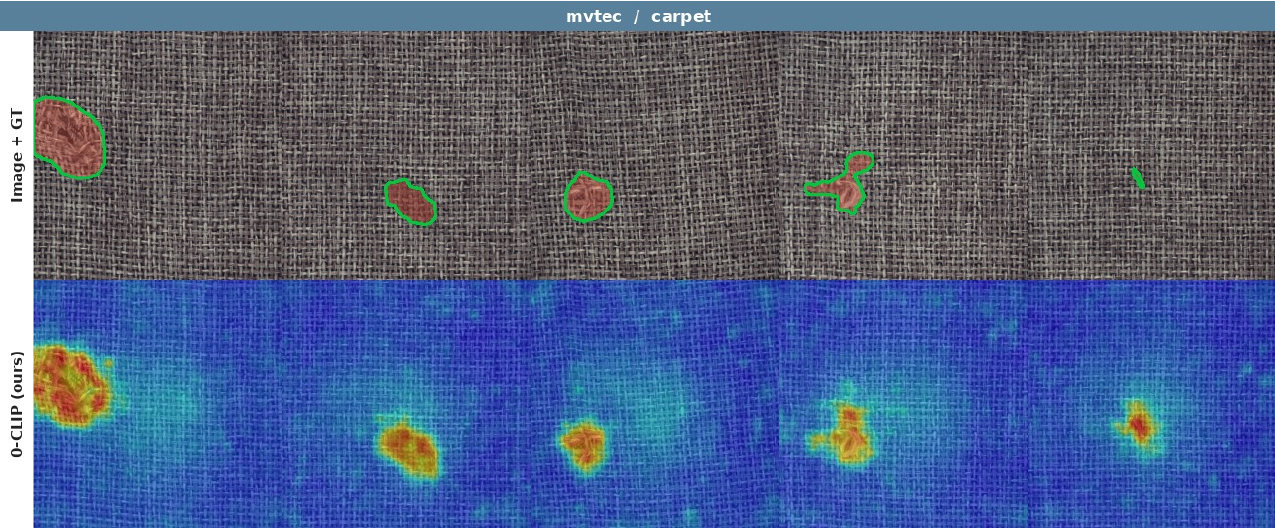}{MVTec-AD / Carpet}\\[3pt]
\qualpanel{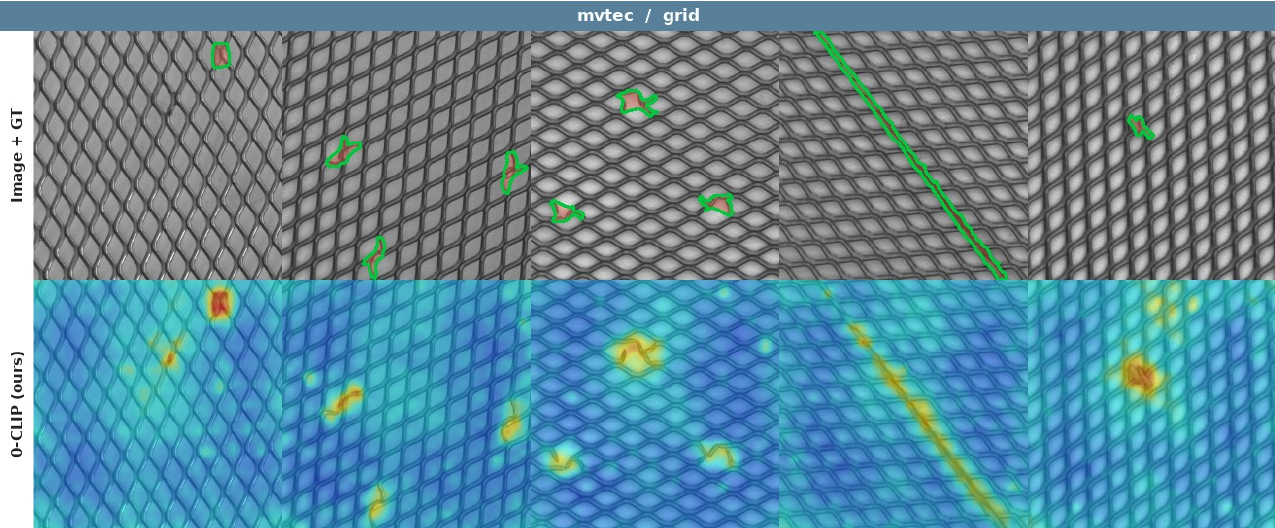}{MVTec-AD / Grid}\hfill
\qualpanel{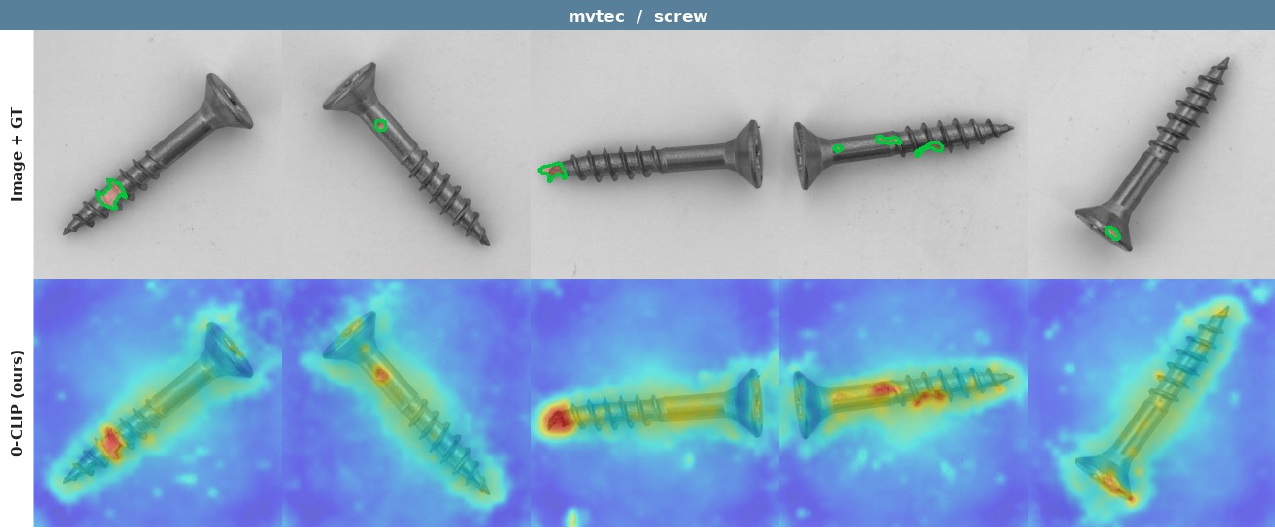}{MVTec-AD / Screw}\\[3pt]
\qualpanel{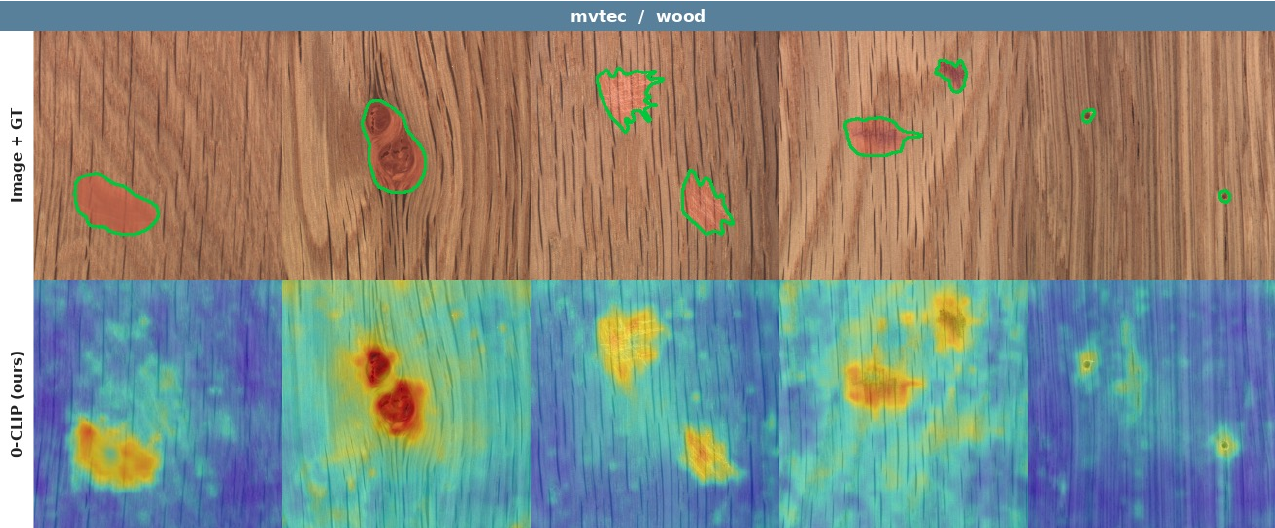}{MVTec-AD / Wood}\hfill
\qualpanel{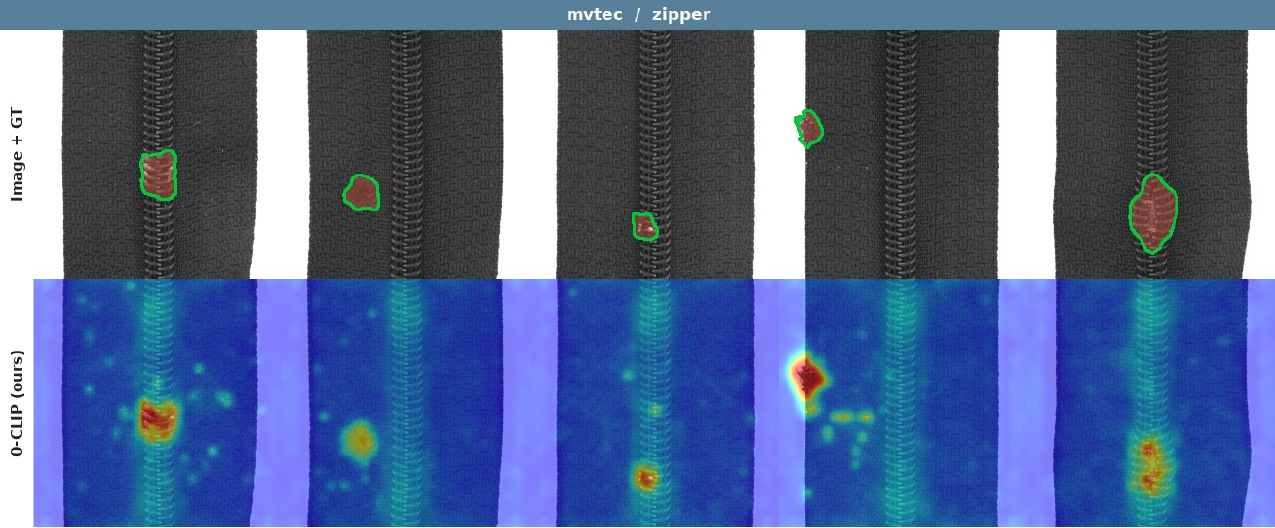}{MVTec-AD / Zipper}\\[3pt]
\qualpanel{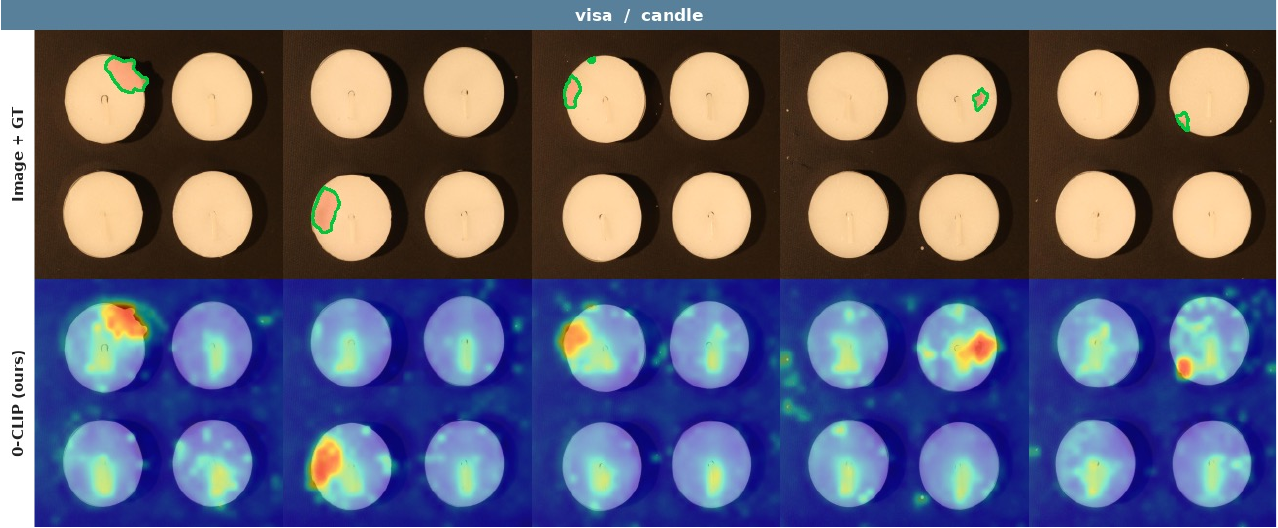}{VisA / Candle}\hfill
\qualpanel{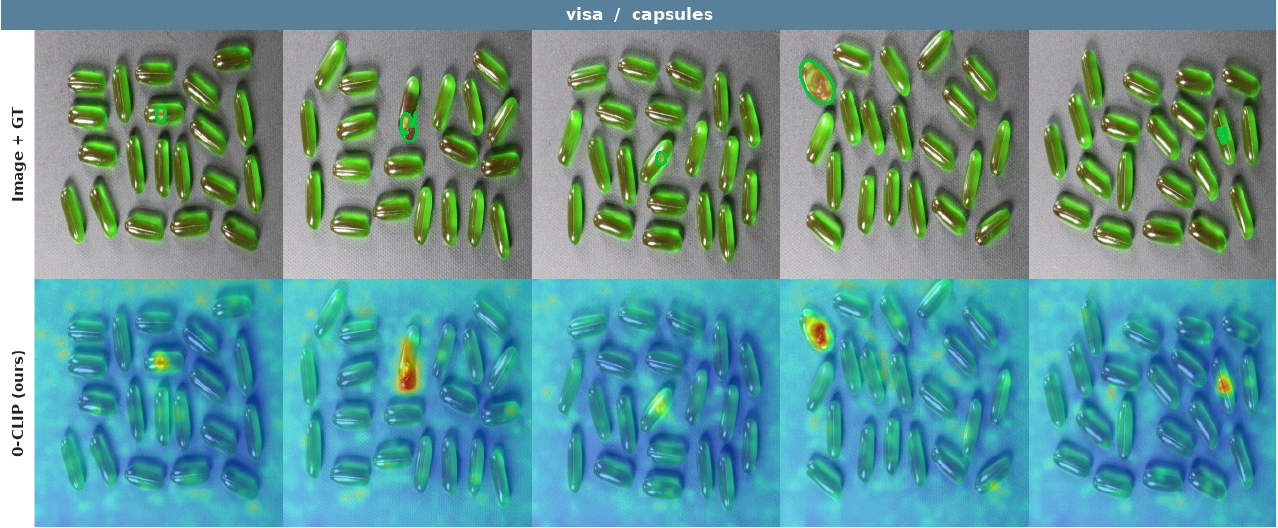}{VisA / Capsules}\\[3pt]
\qualpanel{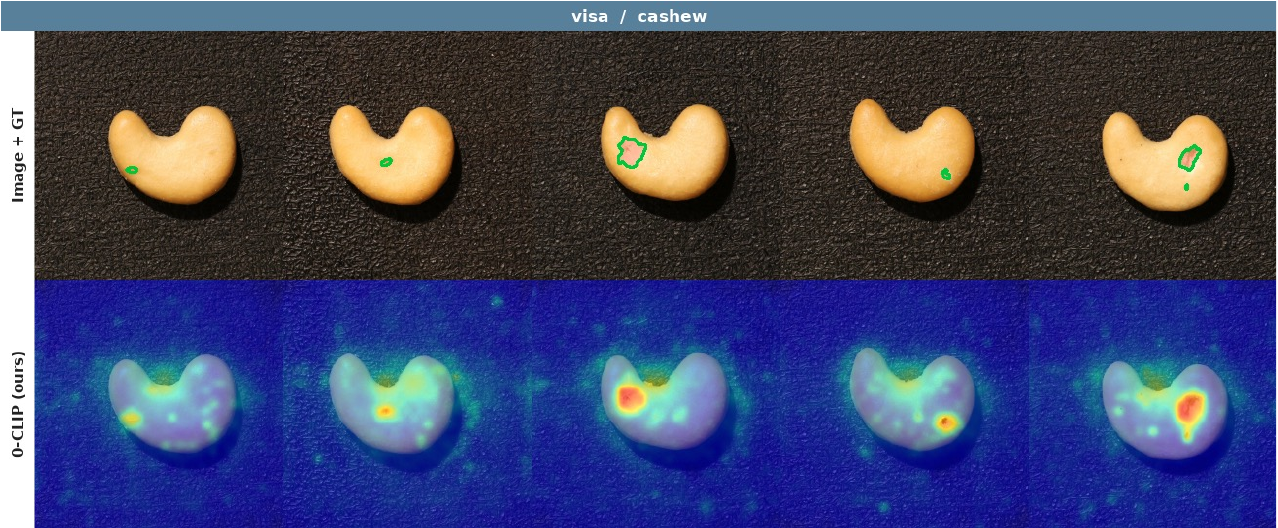}{VisA / Cashew}\hfill
\qualpanel{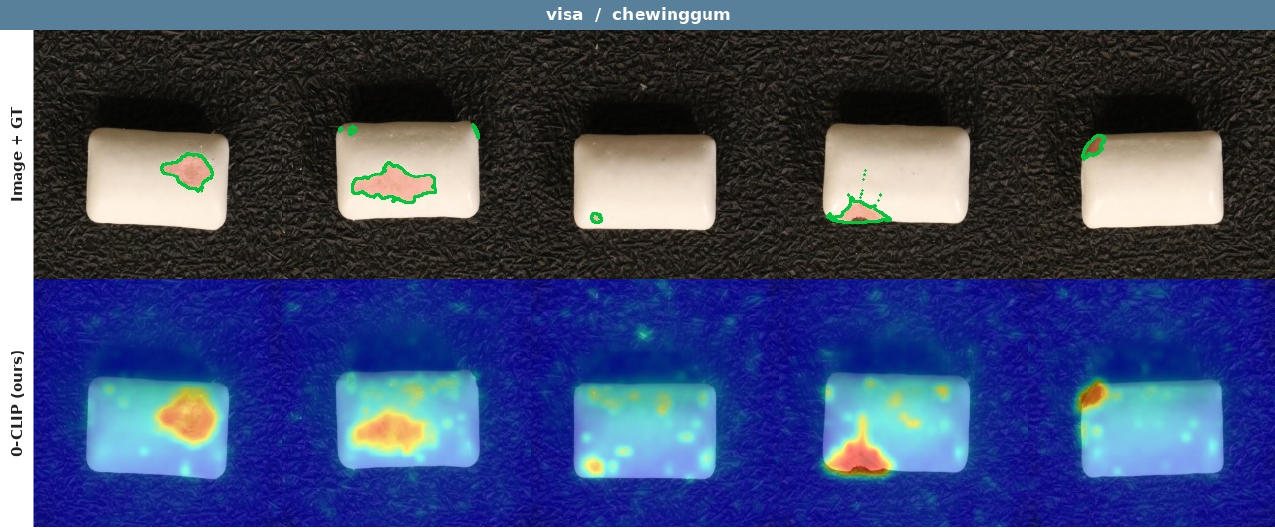}{VisA / Chewinggum}\\[3pt]
\qualpanel{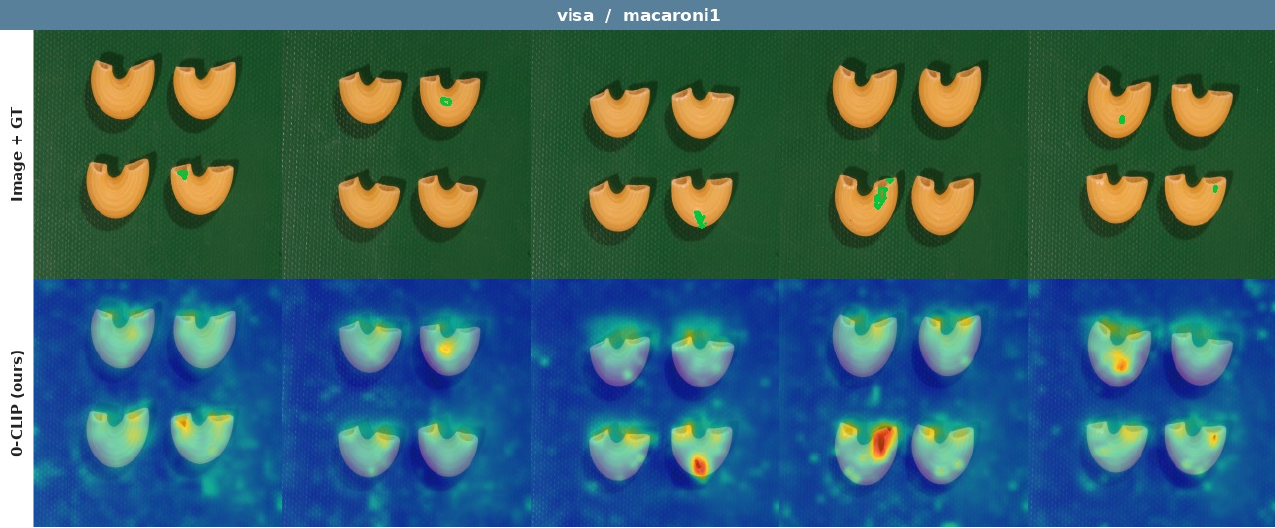}{VisA / Macaroni1}\hfill
\qualpanel{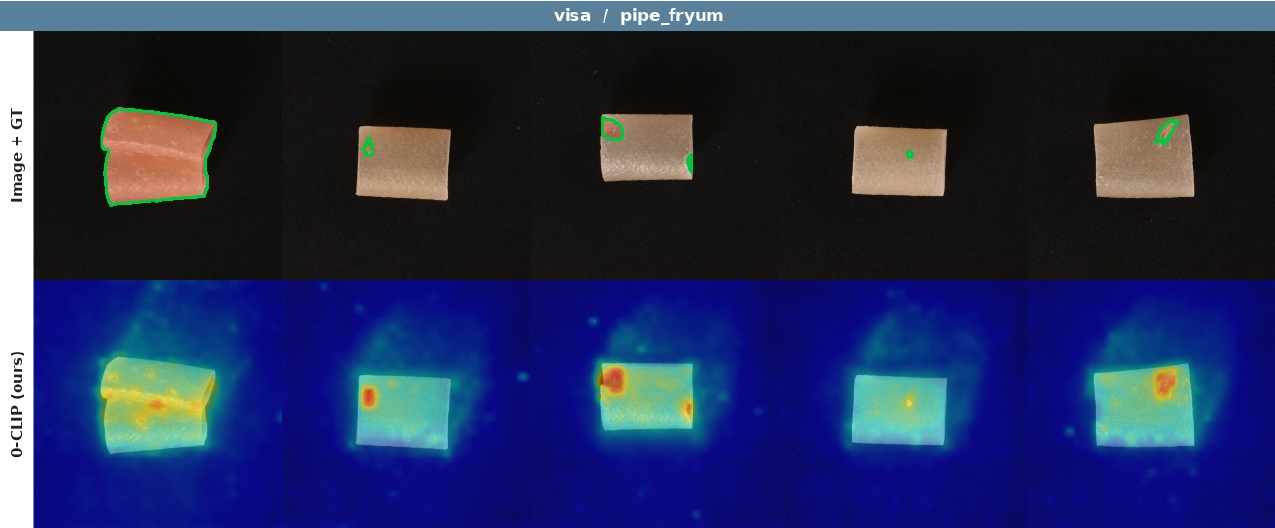}{VisA / Pipe\_fryum}
\caption{\textbf{Per-category anomaly maps on MVTec-AD and VisA.}
Each panel covers one category: the upper row draws the ground-truth mask in
green over five test images and the lower row is the offline 0-CLIP map for the
same images. Maps are not normalized across panels.}
\label{fig:qual_mvtec_visa}
\end{figure}

\begin{figure}[p]
\centering
\captionsetup[subfigure]{font=small,skip=2pt}
\qualpanel{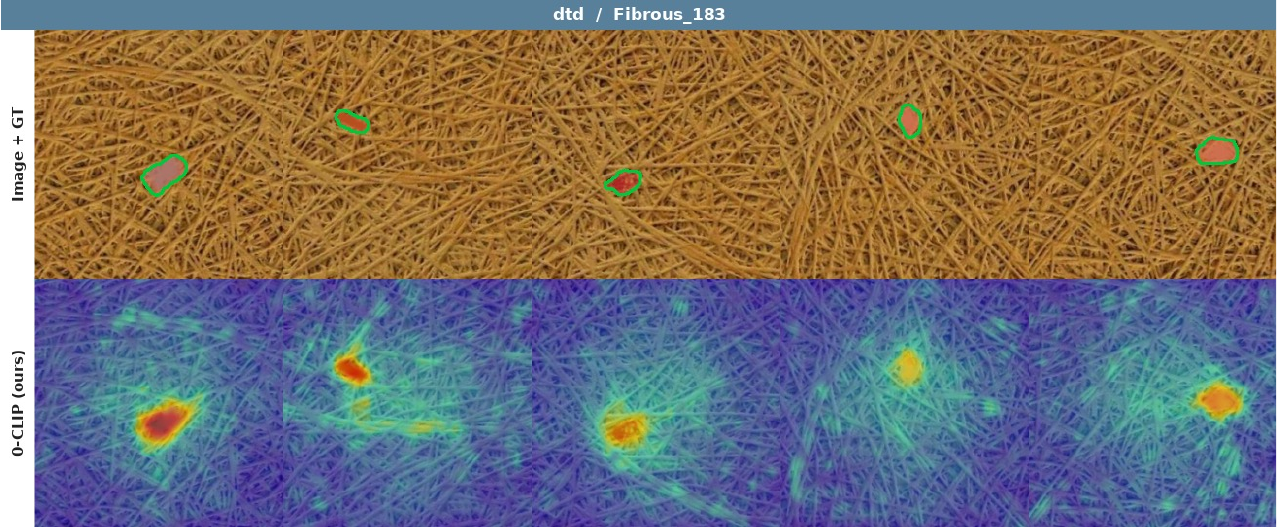}{DTD-Syn / Fibrous\_183}\hfill
\qualpanel{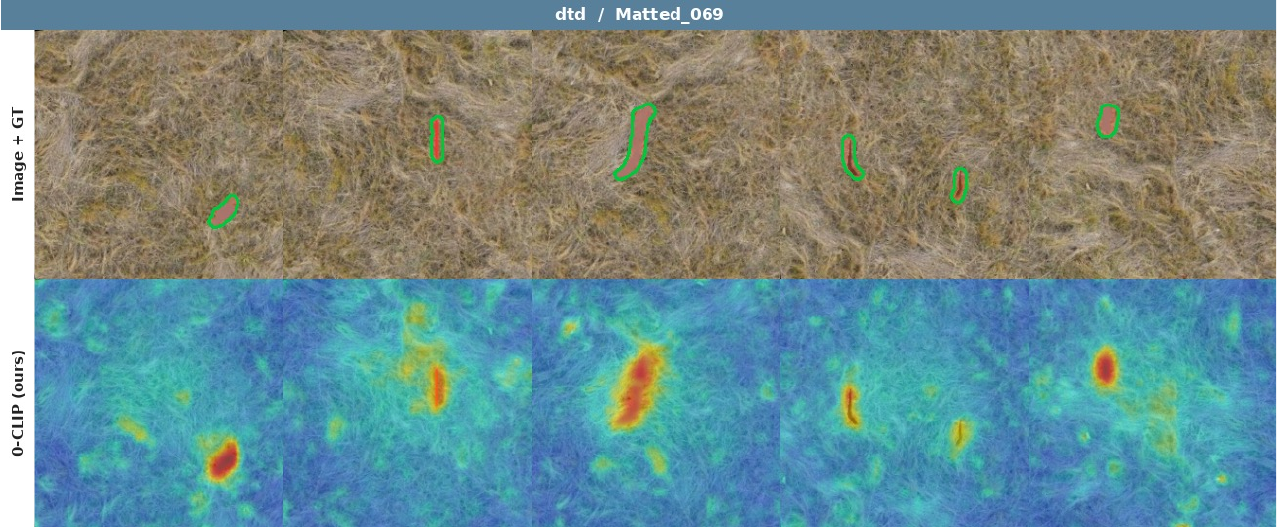}{DTD-Syn / Matted\_069}\\[3pt]
\qualpanel{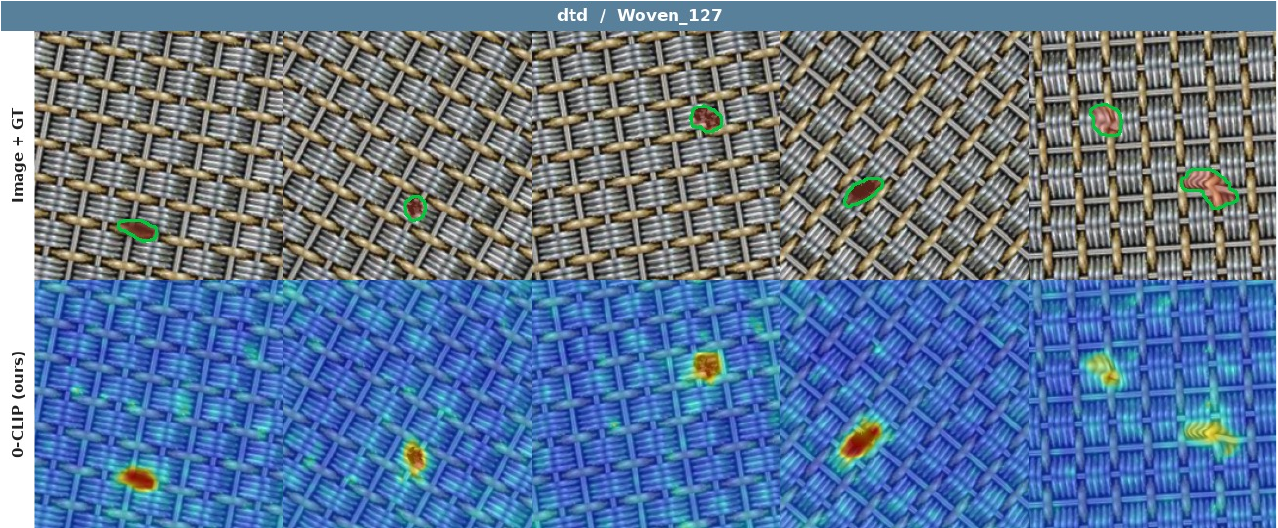}{DTD-Syn / Woven\_127}\hfill
\qualpanel{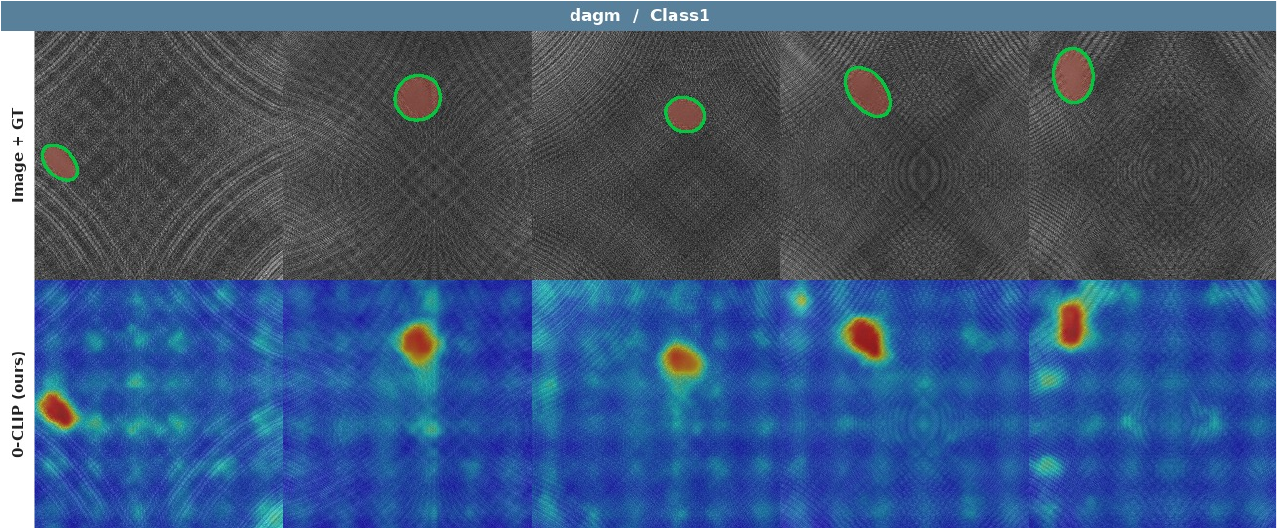}{DAGM / Class1}\\[3pt]
\qualpanel{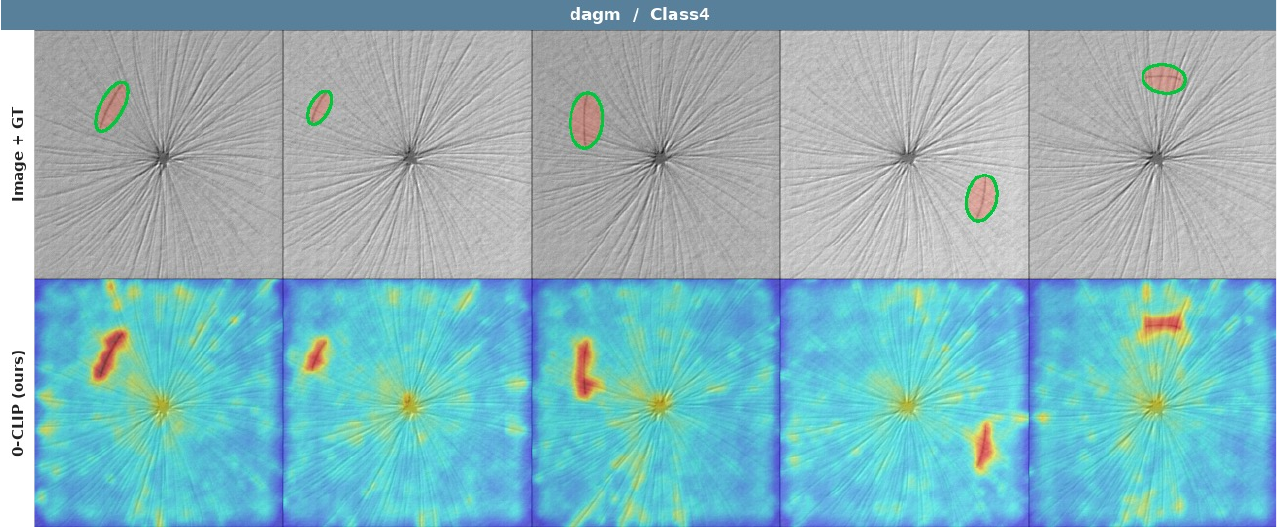}{DAGM / Class4}\hfill
\qualpanel{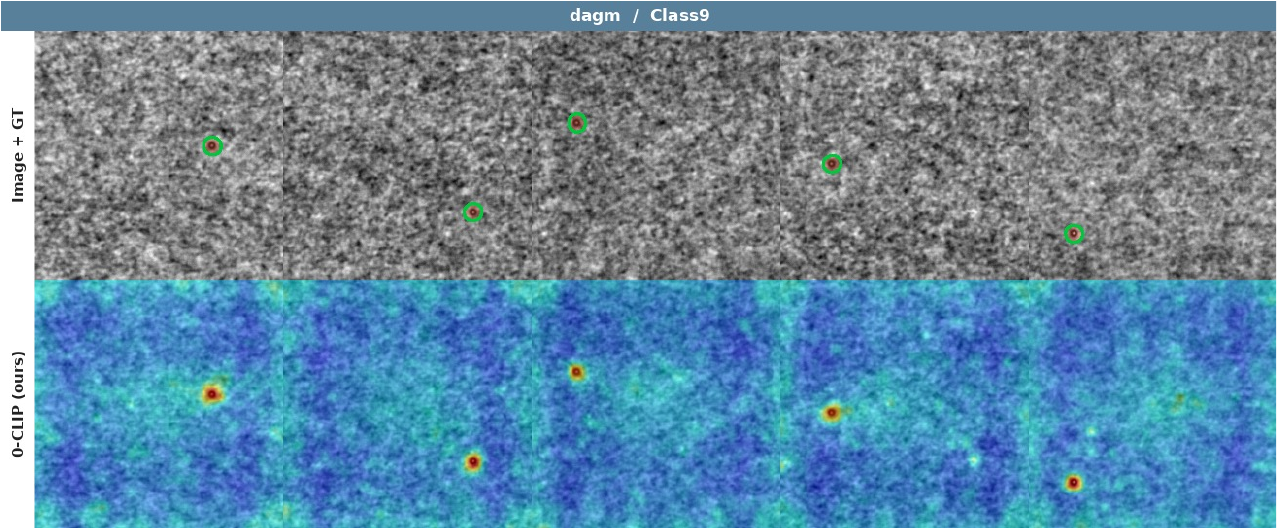}{DAGM / Class9}\\[3pt]
\qualpanel{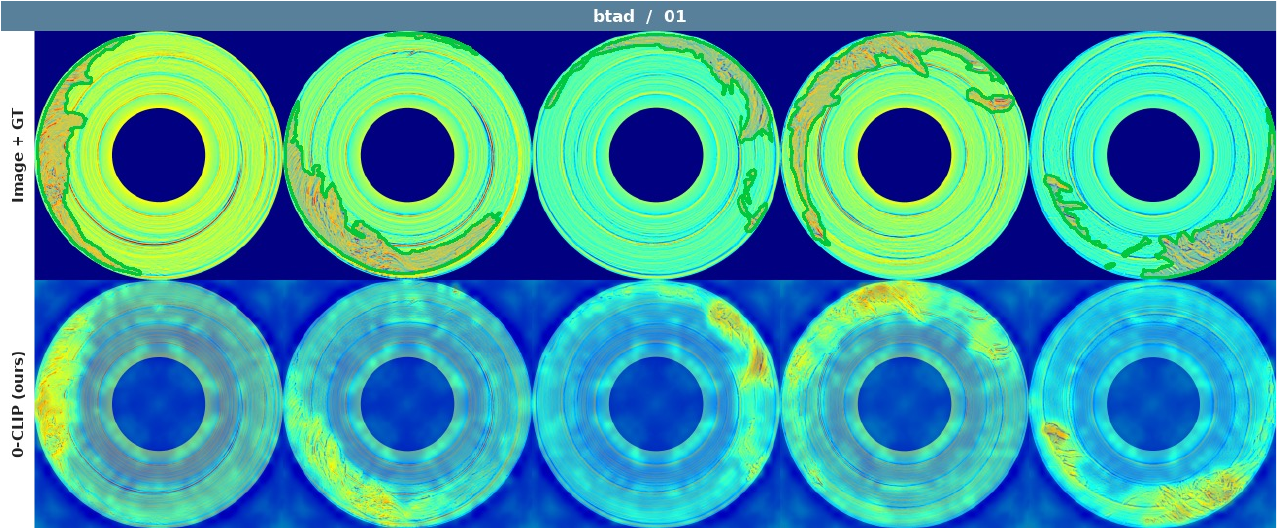}{BTAD / 01}\hfill
\qualpanel{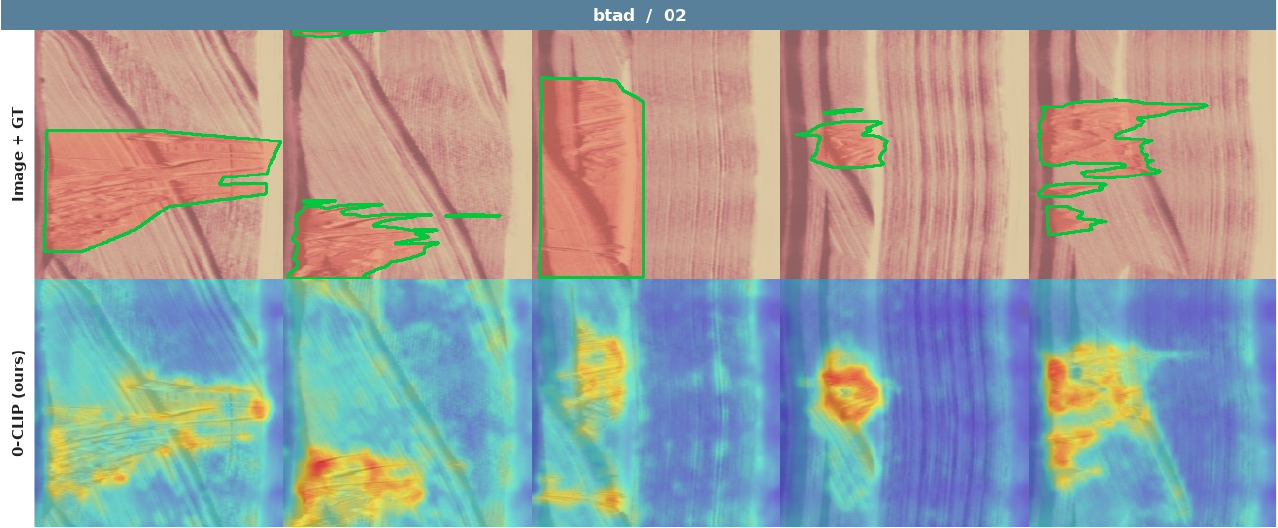}{BTAD / 02}\\[3pt]
\qualpanel{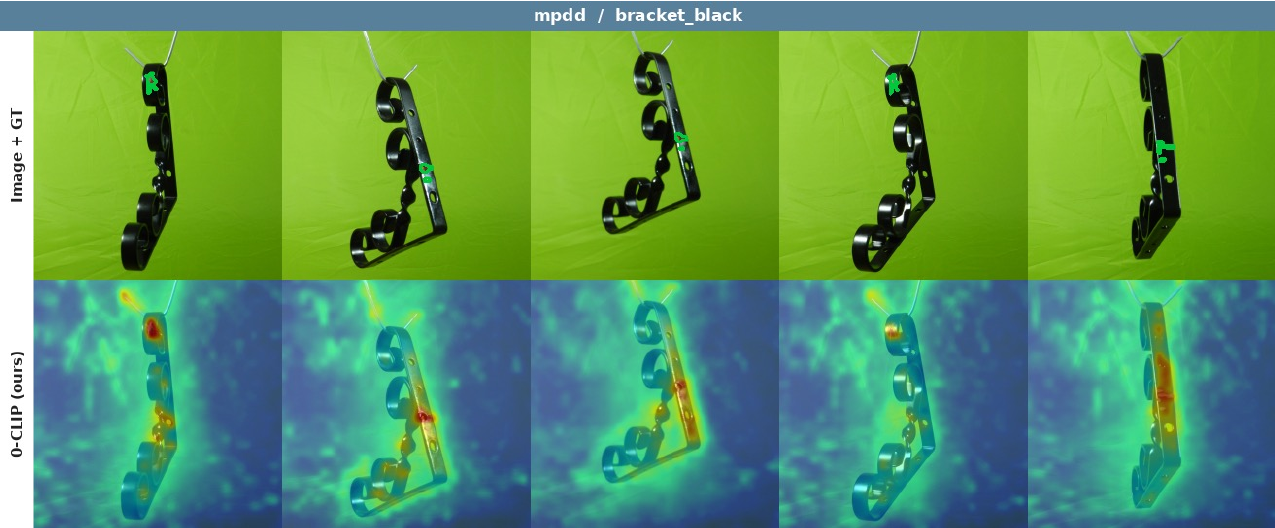}{MPDD / Bracket\_black}\hfill
\qualpanel{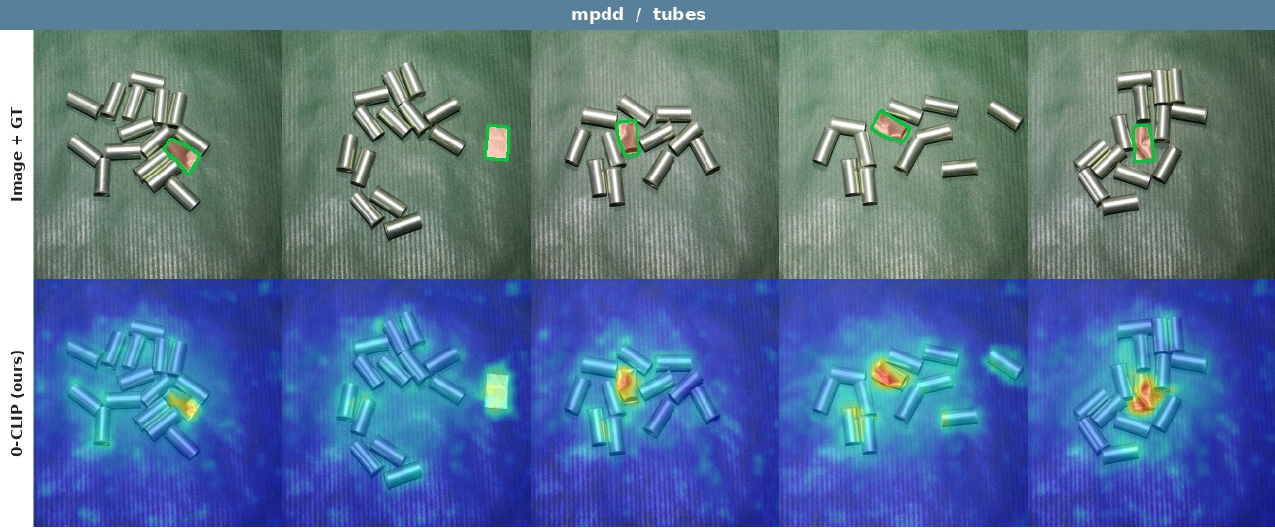}{MPDD / Tubes}\\[3pt]
\qualpanel{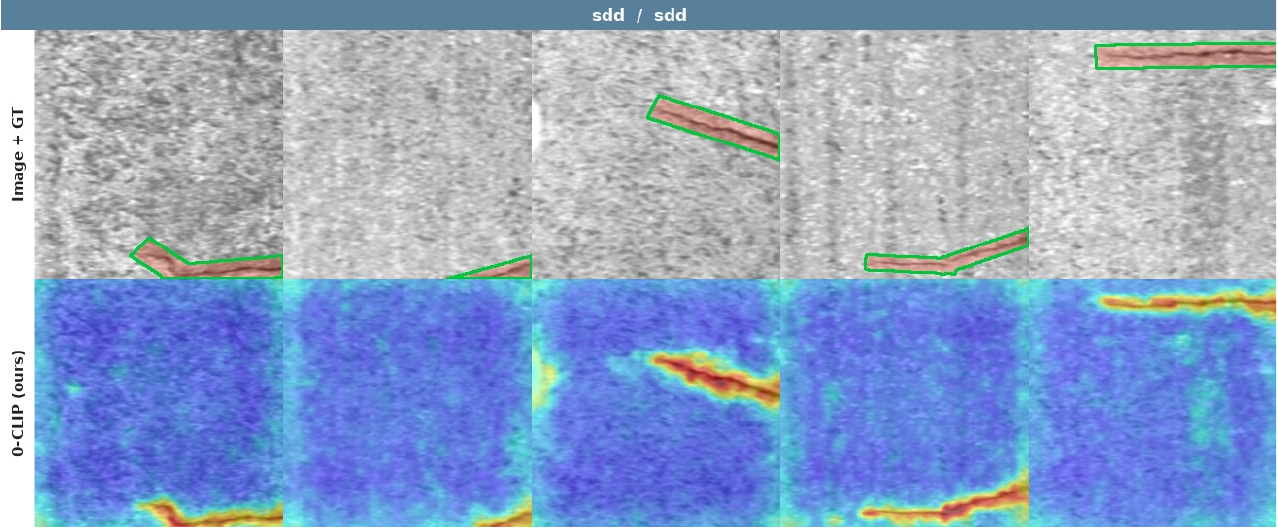}{SDD}\hfill
\qualpanel{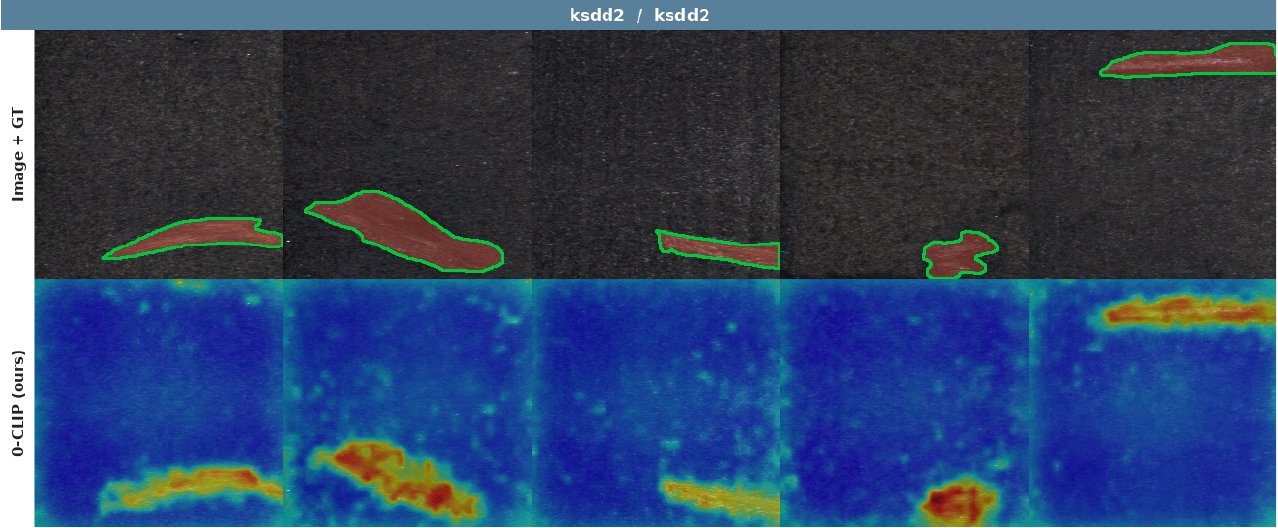}{KSDD2}
\caption{\textbf{Per-category anomaly maps on the remaining industrial
datasets.} Panels as in Figure~\ref{fig:qual_mvtec_visa}, covering
DTD-Synthetic, DAGM, BTAD, MPDD, SDD and KSDD2. SDD and KSDD2 are
single-category datasets, so their panels carry no category name. On DAGM the
maps also respond to the radial background texture away from the defect, and
on SDD they brighten along the image borders.}
\label{fig:qual_industrial}
\end{figure}

\begin{figure}[p]
\centering
\captionsetup[subfigure]{font=small,skip=2pt}
\qualpanel{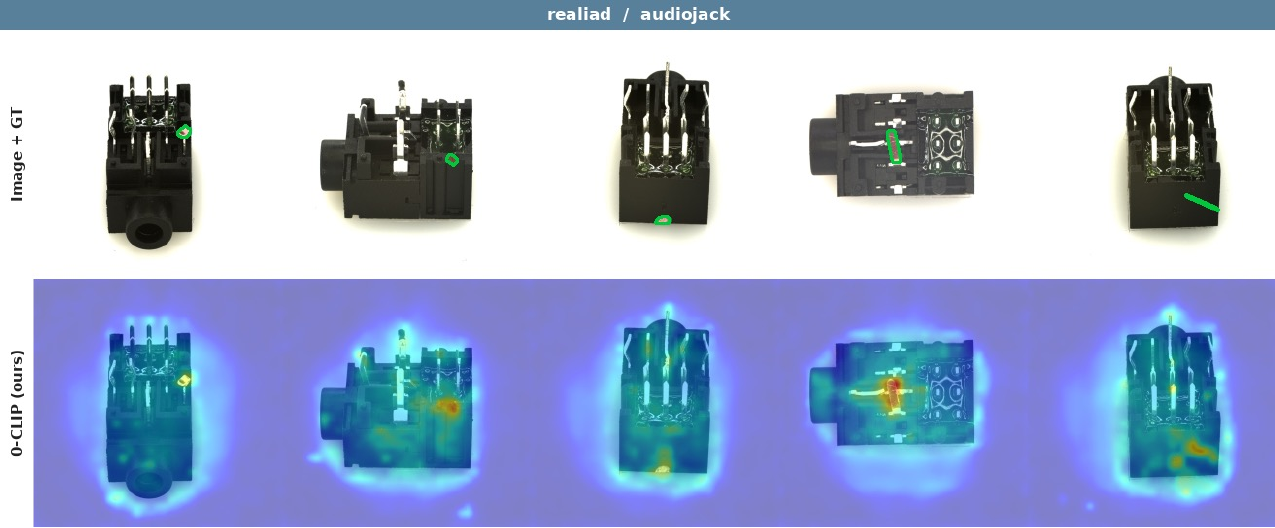}{Real-IAD / Audiojack}\hfill
\qualpanel{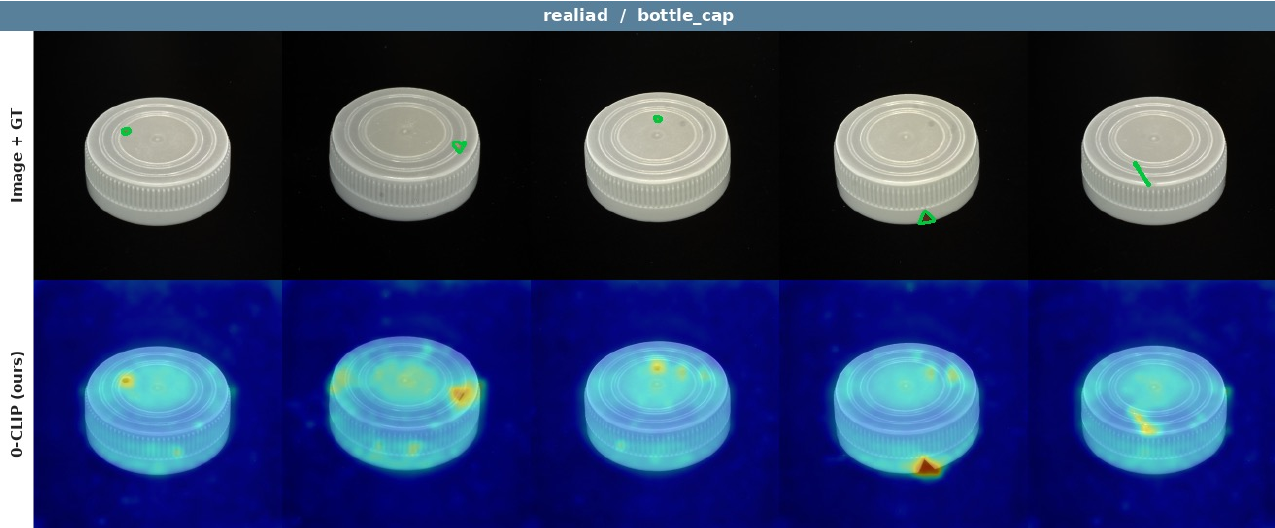}{Real-IAD / Bottle\_cap}\\[3pt]
\qualpanel{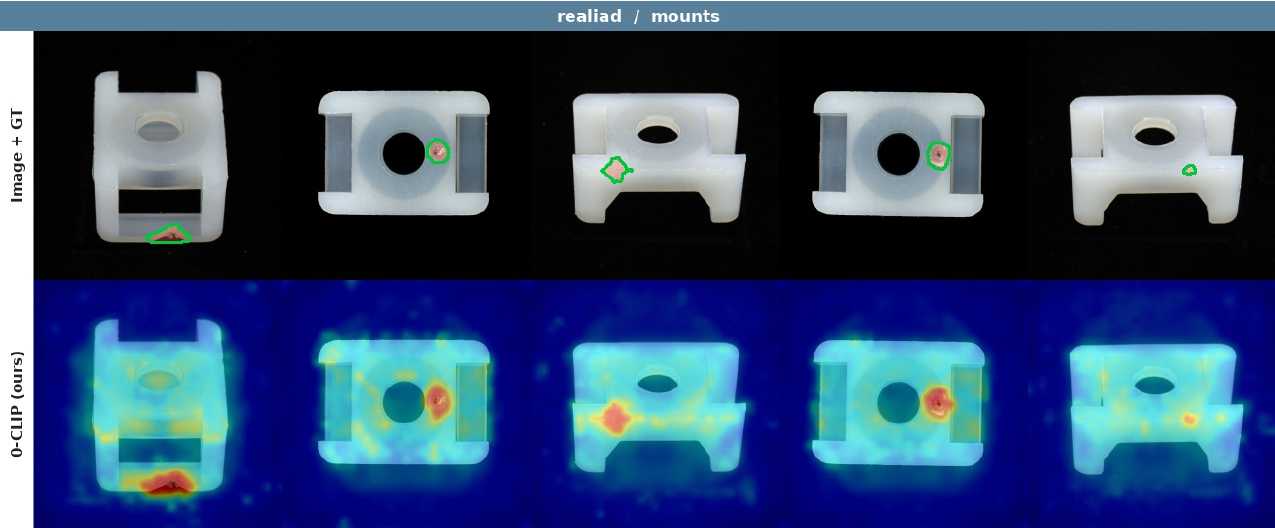}{Real-IAD / Mounts}\hfill
\qualpanel{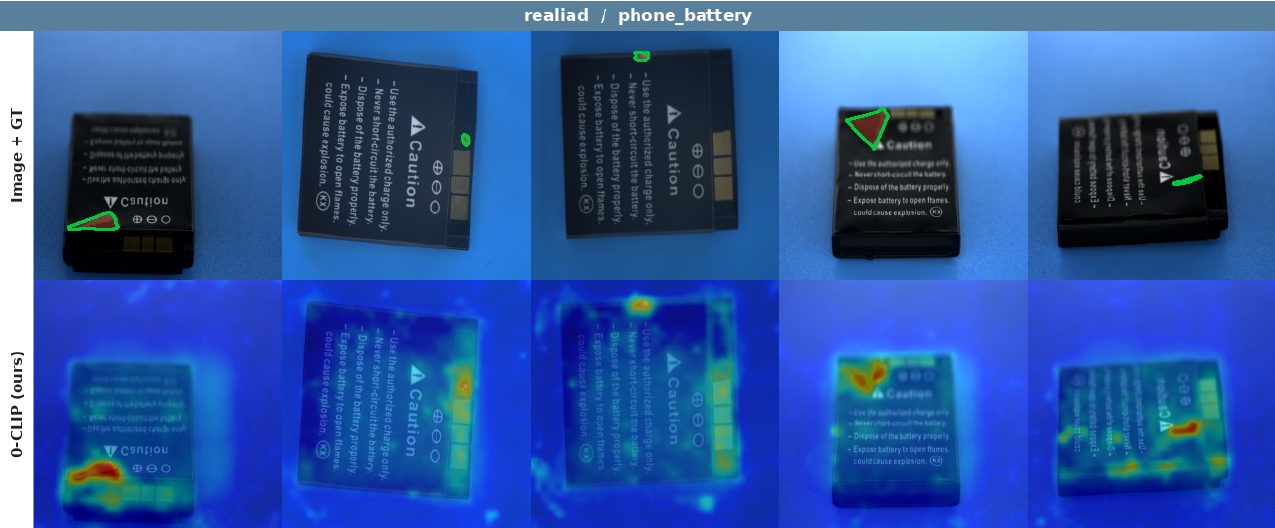}{Real-IAD / Phone\_battery}\\[3pt]
\qualpanel{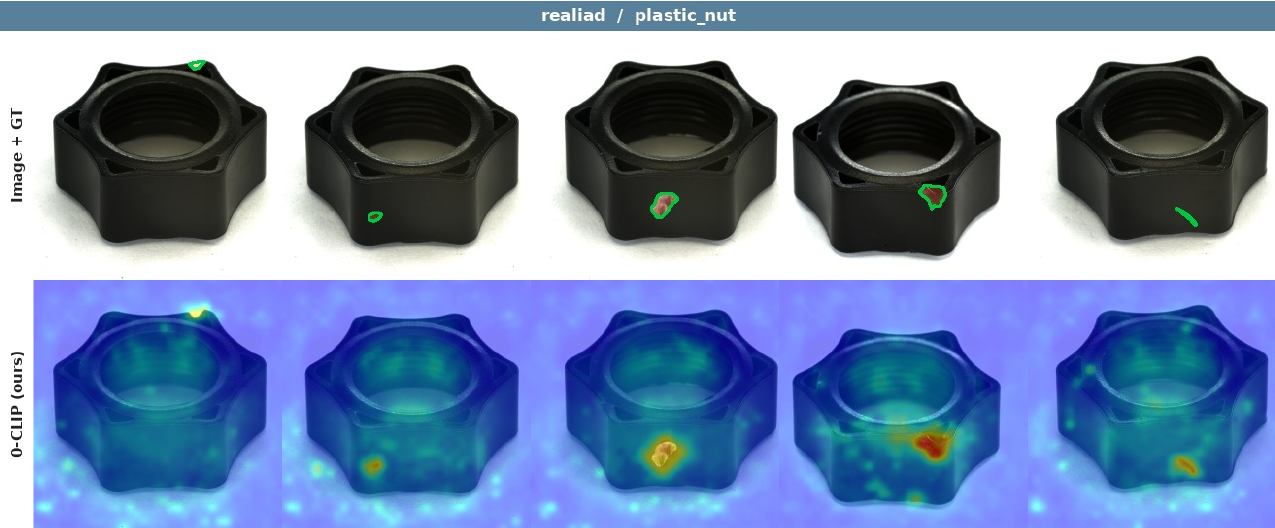}{Real-IAD / Plastic\_nut}\hfill
\qualpanel{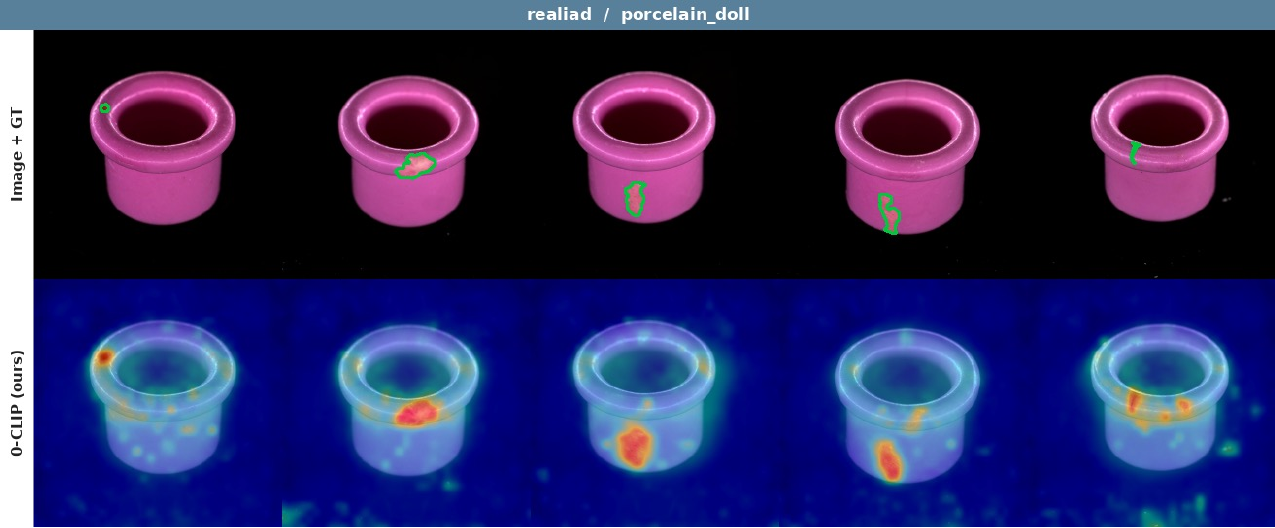}{Real-IAD / Porcelain\_doll}\\[3pt]
\qualpanel{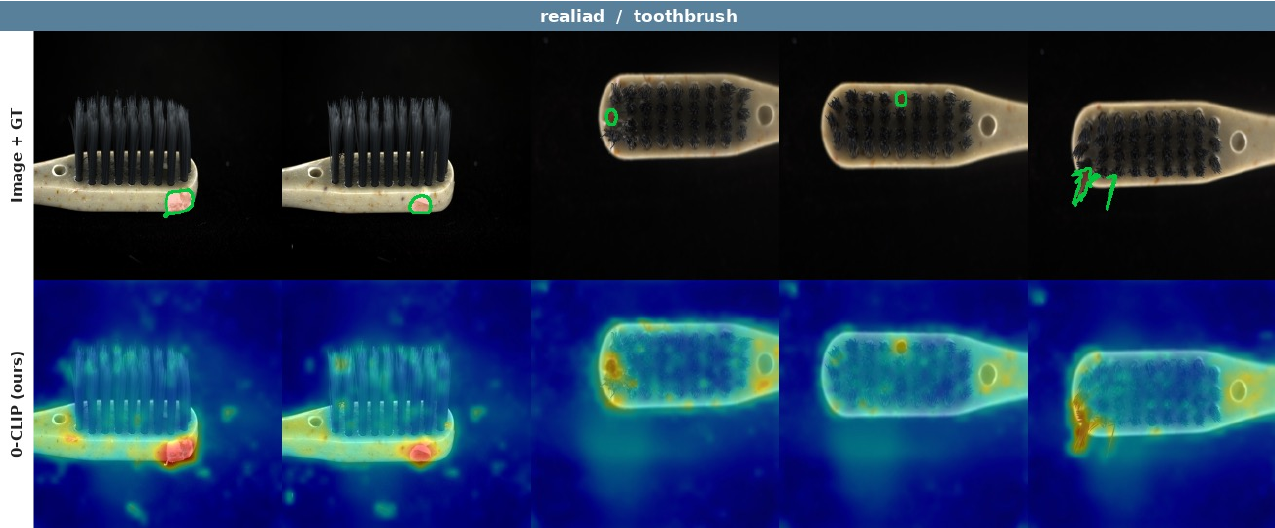}{Real-IAD / Toothbrush}\hfill
\qualpanel{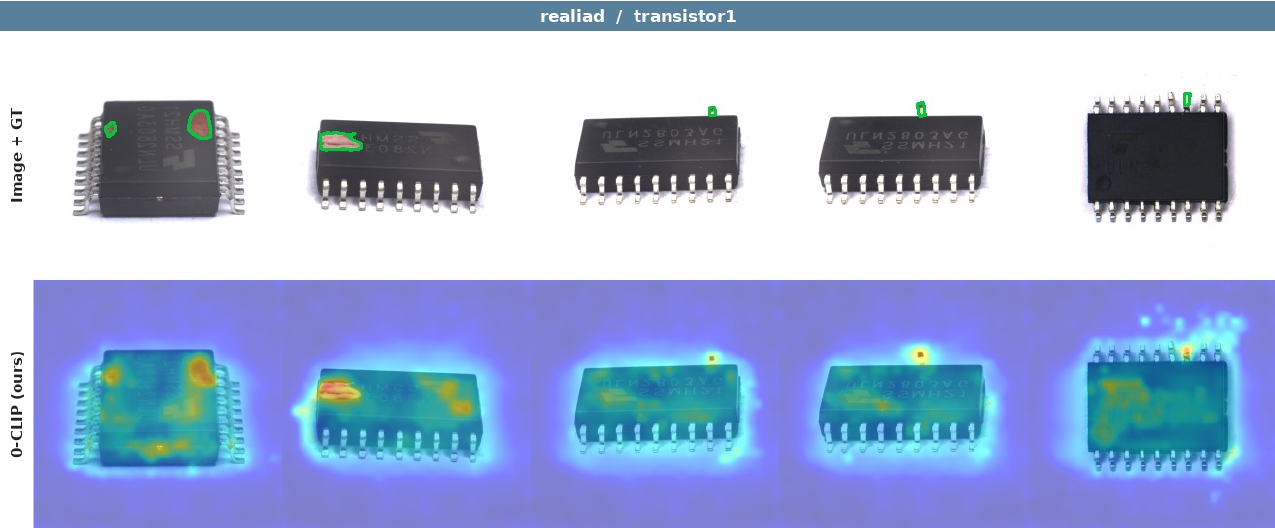}{Real-IAD / Transistor}\\[3pt]
\qualpanel{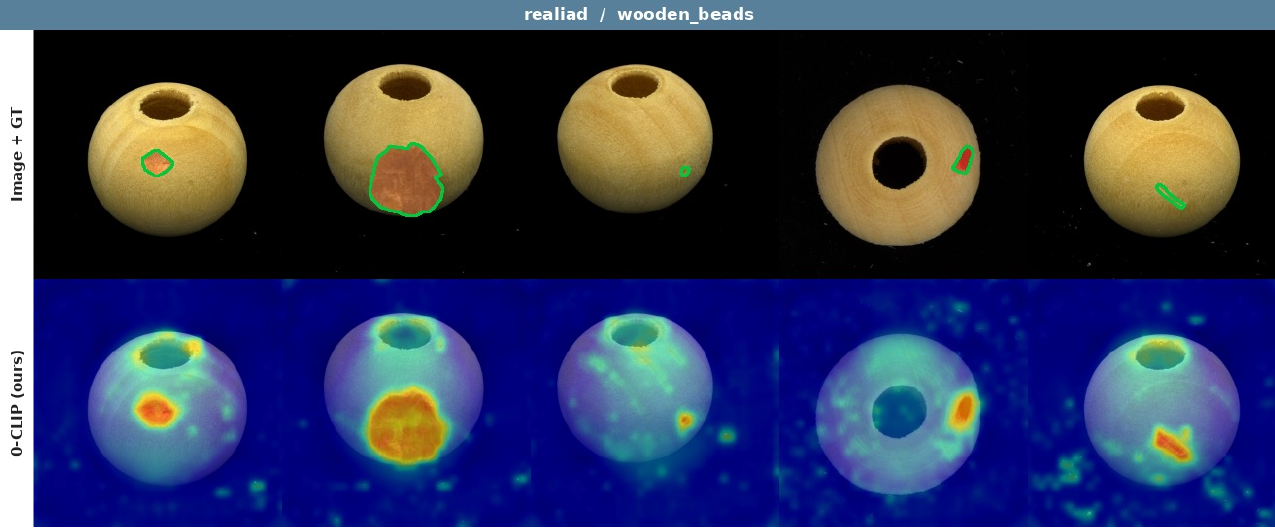}{Real-IAD / Wooden\_beads}\hfill
\qualpanel{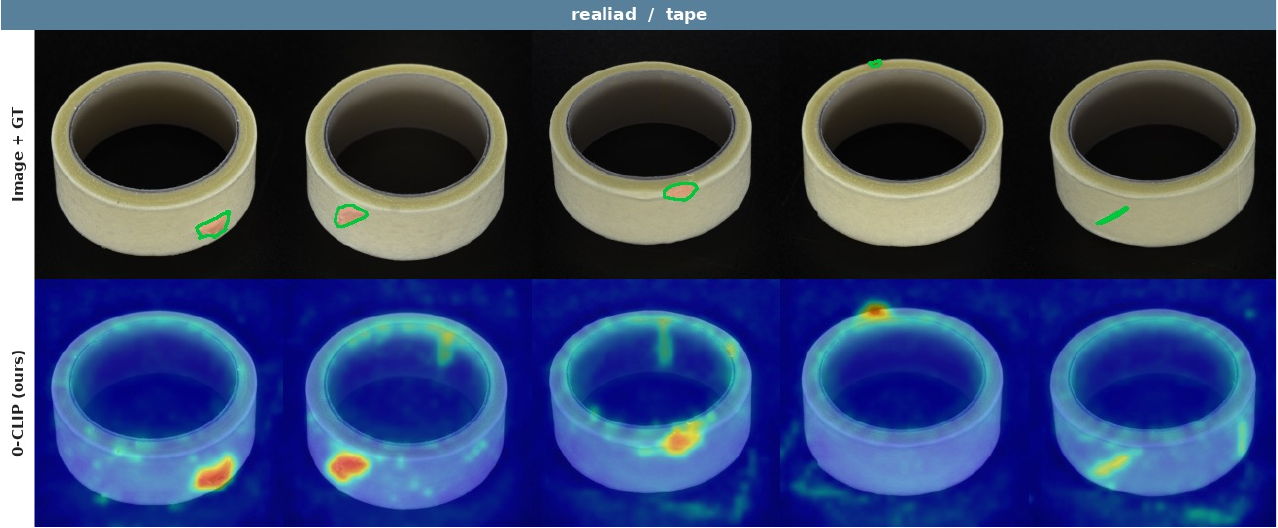}{Real-IAD / Tape}
\caption{\textbf{Per-category anomaly maps on Real-IAD.}
Panels as in Figure~\ref{fig:qual_mvtec_visa}. The defects of Real-IAD are
small relative to the object, and the maps spread over nearby object structure
instead of tracking the mask boundary.}
\label{fig:qual_realiad}
\end{figure}

\begin{figure}[tb]
\centering
\captionsetup[subfigure]{font=small,skip=2pt}
\qualpanel{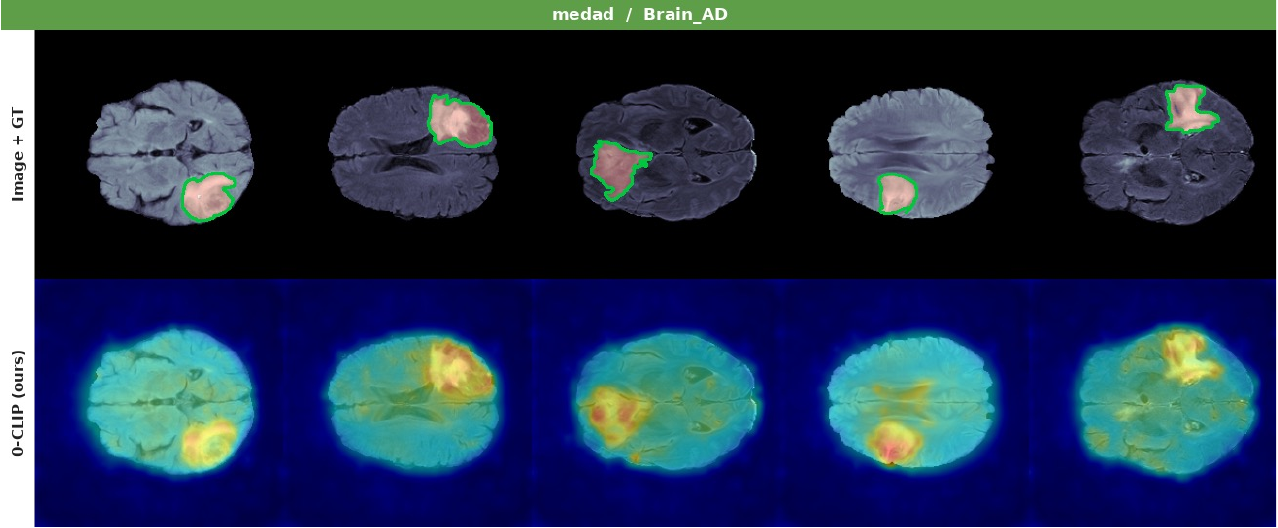}{Brain MRI (BMAD)}\hfill
\qualpanel{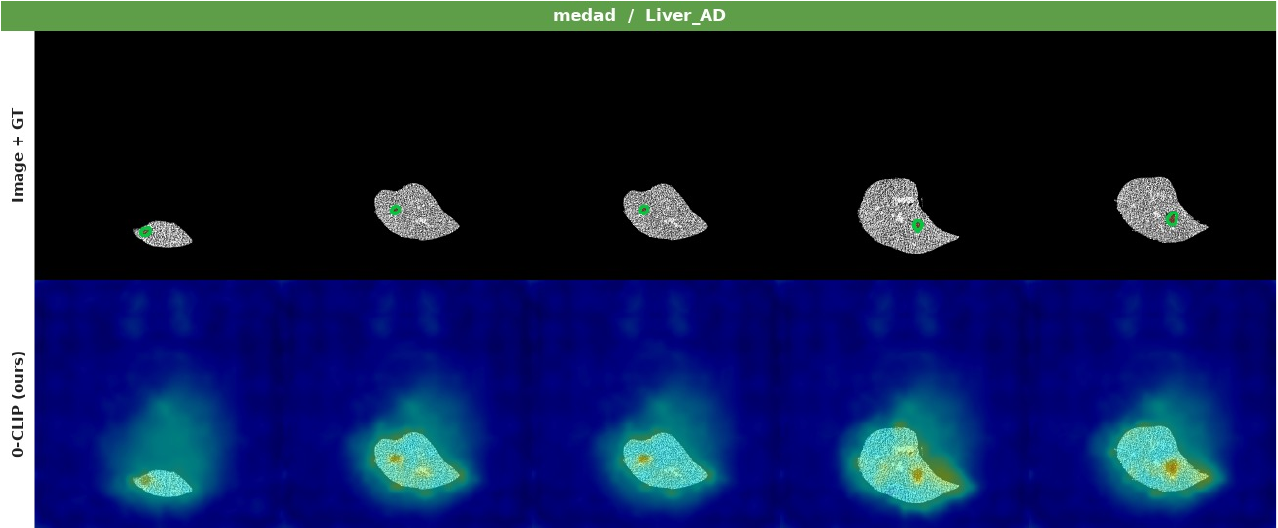}{Liver CT (BMAD)}\\[3pt]
\qualpanel{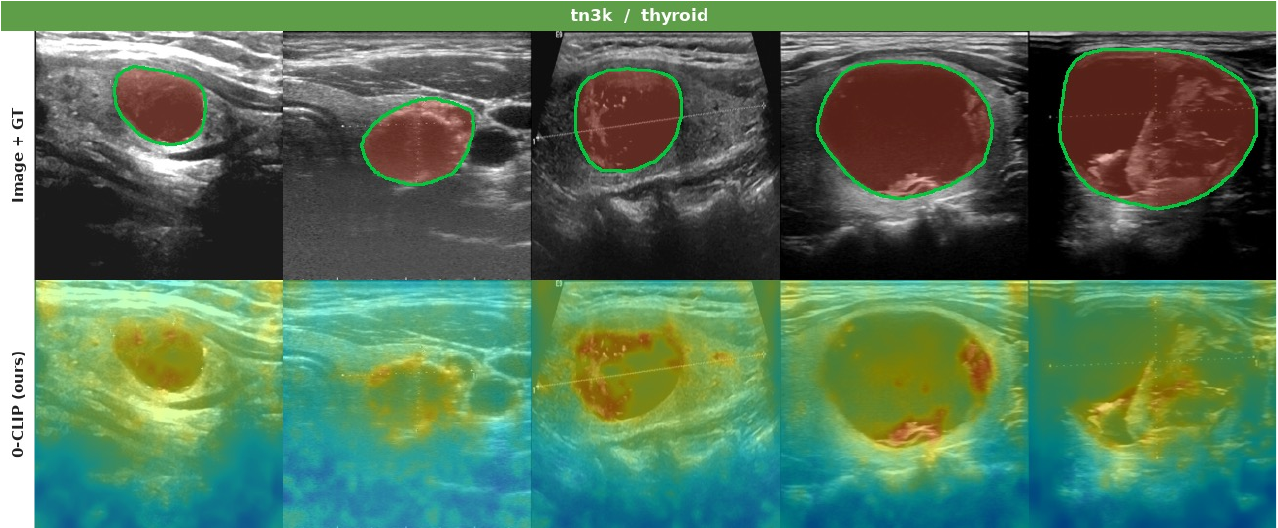}{TN3K / Thyroid}\hfill
\hspace*{0.48\textwidth}
\caption{\textbf{Per-category anomaly maps on the medical datasets.}
Panels as in Figure~\ref{fig:qual_mvtec_visa}. On Brain MRI the response
spreads over nearby brain structure instead of tracking the mask boundary. On
Liver CT it covers the organ broadly and peaks at the annotated lesion. On
TN3K the nodules are large and low in contrast against the surrounding tissue,
and the map responds over much of the field rather than resolving the nodule
boundary.}
\label{fig:qual_medical}
\end{figure}

\subsection{Where Online Inference Declines}
\label{app:online_declines}

On three datasets the online variant ranks images worse than the offline one
(Table~\ref{tab:image}): MPDD (73.3 versus 76.8 I-AUROC), Brain MRI (74.0 versus
80.4) and Br35H (89.5 versus 96.1). Yet on MPDD and Brain MRI, the two with masks,
localization still improves (97.5 versus 96.2 and 96.9 versus 93.7 P-AUROC).
Looking at the misranked images, we found the same pattern each time: the rarity
branch picks up something other than the defect.

On MPDD, nearly all of the drop comes from \texttt{bracket\_white}. Its defects
are small scratches and coating damage, but its normal parts vary a lot in pose,
reflection and visible surfaces. The rarity branch follows that variation, so a
normal bracket can light up along a whole edge while a scratched one stays dim.
\texttt{metal\_plate}, whose defects are large corroded areas, benefits from the
same branch.

On Brain MRI, much of the test split is anomalous and several slices come from
the same patient (Table~\ref{tab:dataset_stats}). Slices from different positions
of one brain always look different, whereas a small lesion often resembles ones
already seen and stops being rare as the stream grows. Large lesions score about
as well as offline, and online P-AUROC and PRO are both higher
(Table~\ref{tab:std}). The stream helps locate a lesion but makes it harder to
tell whether one is there.

On Br35H, images differ in contrast, cropping, orientation and watermarks. Among
the misranked images, tumour-free ones with an unusual acquisition style score
high, while ones with a clearly visible tumour score low.

The common cause is that rarity is measured by what recurs in the stream, and
recurrence follows appearance, not labels. On most datasets this works in favour
of the online variant. It works against it when normal images vary more than the
anomalies do, or when anomalous appearance repeats.

\clearpage

\clearpage

\section{Dataset Statistics}
\label{app:dataset_stats}

Table~\ref{tab:dataset_stats} summarizes the evaluation datasets reported in
Tables~\ref{tab:pixel} and~\ref{tab:image}, including the number of sub-categories, per-image
normal/anomaly counts of the test split, data type/modality, and the
availability of pixel-level masks and image-level labels.

\providecommand{\cmark}{\textcolor{teal!80!black}{\faCheck}}
\providecommand{\xmark}{\textcolor{red!70!black}{\faTimes}}

\begin{table}[t]
\centering
\caption{\textbf{The 15 evaluation datasets}, industrial (\texttwemoji{2699}) or
medical (\texttwemoji{1f3e5}). \emph{Normal} and \emph{Anomaly} count the test
images used here. \emph{Mask} and \emph{Labels} mark the available ground truth,
the latter being undefined on all-anomaly sets.}
\label{tab:dataset_stats}
\setlength{\tabcolsep}{4pt}
\renewcommand{\arraystretch}{1.2}
\resizebox{\textwidth}{!}{%
\begin{tabular}{l !{\vrule} c c c c c c}
\hline
\multirow{2}{*}{Dataset}
& \multirow{2}{*}{Classes}
& \makecell{Normal\\Samples}
& \makecell{Anomaly\\Samples}
& \makecell{Data\\type}
& \multirow{2}{*}{Mask}
& \multirow{2}{*}{Labels} \\
& & & & & & \\
\hline
\multicolumn{7}{l}{\textit{\texttwemoji{2699}~Industrial}} \\
\hline
MVTec-AD       & 15 & 467   & 1258  & Obj.\,+\,Tex. & \cmark & \cmark \\
VisA           & 12 & 962   & 1200  & Object        & \cmark & \cmark \\
BTAD           & 3  & 451   & 290   & Obj.\,+\,Tex. & \cmark & \cmark \\
MPDD           & 6  & 176   & 282   & Object        & \cmark & \cmark \\
DAGM           & 10 & 6996  & 1054  & Texture       & \cmark & \cmark \\
DTD-Synthetic  & 12 & 357   & 947   & Texture       & \cmark & \cmark \\
SDD            & 1  & 181   & 74    & Texture       & \cmark & \cmark \\
KSDD2          & 1  & 894   & 110   & Texture       & \cmark & \cmark \\
Real-IAD       & 30 & 63256 & 51329 & Object        & \cmark & \cmark \\
\hline
\multicolumn{7}{l}{\textit{\texttwemoji{1f3e5}~Medical}} \\
\hline
Brain MRI (BMAD)      & 1 & 640  & 3075 & Brain MRI          & \cmark & \cmark \\
Liver CT (BMAD)       & 1 & 833  & 660  & Liver CT           & \cmark & \cmark \\
Retina RESC (BMAD)    & 1 & 1041 & 764  & Retina OCT         & \cmark & \cmark \\
Retina OCT (BMAD)     & 1 & 242  & 726  & Retina OCT         & \xmark & \cmark \\
Br35H                 & 1 & 1500 & 1500 & Brain MRI          & \xmark & \cmark \\
TN3K                  & 1 & 0    & 614  & Thyroid ultrasound & \cmark & \xmark \\
\hline
\end{tabular}%
}
\end{table}

\end{document}